\pdfoutput=1
\documentclass[10pt,twocolumn,letterpaper]{article}

\usepackage[pagenumbers]{cvpr}
\usepackage[T1]{fontenc}

\usepackage{graphicx}
\usepackage{amsmath}
\usepackage{amssymb}
\usepackage{amsfonts}
\usepackage{booktabs}
\usepackage{multirow}
\usepackage{pifont}
\usepackage{placeins}

\definecolor{cmarkgreen}{RGB}{22, 130, 58}
\definecolor{xmarkred}{RGB}{175, 65, 65}
\newcommand{\cmark}{\textcolor{cmarkgreen}{\ding{51}}}
\newcommand{\xmark}{\textcolor{xmarkred}{\ding{55}}}

\usepackage{microtype}

\renewcommand{\paragraph}[1]{\par\addvspace{3.5pt plus 1pt minus 0.5pt}\noindent\textbf{#1.}\hspace{0.35em}}

\definecolor{citeblue}{rgb}{0.21,0.49,0.74}
\usepackage[pagebackref,breaklinks,colorlinks,allcolors=citeblue]{hyperref}

\renewcommand{\topfraction}{0.92}
\renewcommand{\textfraction}{0.06}

\title{Reading Behavior from Frozen Video Tokens via Structured Slot Readouts}

\author{
Yiwen Zhu$^{1}$ \quad
Shuo Liu$^{1}$ \quad
Jinyi Liu$^{2}$ \quad
Haonan Ye$^{1}$ \quad
Shuang Liu$^{1}$ \quad
Jing-Wen Yang$^{1\dagger}$ \\[4pt]
$^{1}$Tencent Games GIGA Team \qquad $^{2}$Tianjin University \\[2pt]
{\tt\small \{yiwenzhu, seokliu, harrisonye, yoghurtsliu, jingwenyang\}@tencent.com, \enspace jyliu@tju.edu.cn}
}

\begin{document}
\maketitle
\begingroup
\renewcommand\thefootnote{}%
\footnotetext{$^{\dagger}$Corresponding author.}%
\endgroup

\begin{abstract}
How should a supervised readout aggregate frozen video tokens to recognize the same behavior when the manipulated object changes? Standard frozen-token readouts either pool spatial patches before temporal modeling or mix verb and noun supervision in one vector, weakening cross-noun retrieval---ranking same-verb clips after excluding candidates sharing the query object (CN-mAP). We propose Structured Slot Readouts (SSR) over frozen video tokens without backbone fine-tuning, modularly combining: (C3) single-pass overlapping spatial slots that preserve hand--object interaction regions and align across frames before differencing; (C1) detached static object and context streams ($z_o, z_c$) with stop-gradient compatibility gates; and (C2) antisymmetric forward--reverse differences paired with symmetric trajectory summaries. Controlled $2^3$ holdout factorials clarify when each module is needed: for pure cross-noun retrieval, C3 spatial slots alone (\texttt{001}) suffice, lifting CN-mAP by $+6.22$ points on SSv2 ($+9.52$ on $2{,}048$ unpooled tokens) and $+1.75$ on Assembly101 over global pooling, with zero-cost identity indexing matching Sinkhorn alignment at short horizons. Adding C1 and C2 (\textbf{Full SSR}, \texttt{111}) targets multi-task and clutter-heavy settings: C1 enables joint verb--noun recognition ($+8.36$ / $+6.81$ Top-1) and offloads heavy object interference on multi-part Assembly101 ($+2.16$ CN-mAP, vs.\ $-0.85$ on single-object SSv2), while C2 enables 65-way zero-shot time reversal ($29.99\%$--$32.83\%$ vs.\ $14.79\%$--$14.99\%$ symmetric slots) and $+4.54$ Assembly101 linear-probe accuracy without hurting SSv2 holdout retrieval ($-1.02$, CI spanning zero). Across four benchmarks and three frozen backbones, SSR variants---including \textbf{SSR-Static} ($+2.12$ closed-world harmonic mean on Sth-com)---outperform slot-free, ported, and all-token baselines (cutting $2{,}048$-token peak memory by $2.6{\times}$ and training time by $2.8{\times}$--$3.1{\times}$ vs.\ multi-stream all-token attention) while surpassing matched competitive slots on SSv2 retrieval ($+1.42$ to $+3.64$ CN-mAP) and Full SSR Assembly101 probing ($+2.17$).
\end{abstract}

\section{Introduction}
\label{sec:intro}

Recognizing the same behavior when the manipulated object changes is central to compositional video understanding~\cite{goyal2017something,materzynska2020something,sener2022assembly101}. Frozen video encoders supply dense spatiotemporal tokens~\cite{wang2024internvideo2,tong2022videomae,bardes2024revisiting}, yet downstream readouts often discard local motion or absorb static object shortcuts. This motivates a focused readout question: given identical frozen tokens and labels, which readout best aligns same-verb clips from a pure behavior vector $z_b$ once candidates sharing the query noun are excluded (Cross-Noun Retrieval mAP, \textbf{CN-mAP}), and when are additional branches needed for joint verb--object recognition?

\begin{figure*}[t]
\centering
\includegraphics[width=0.85\textwidth]{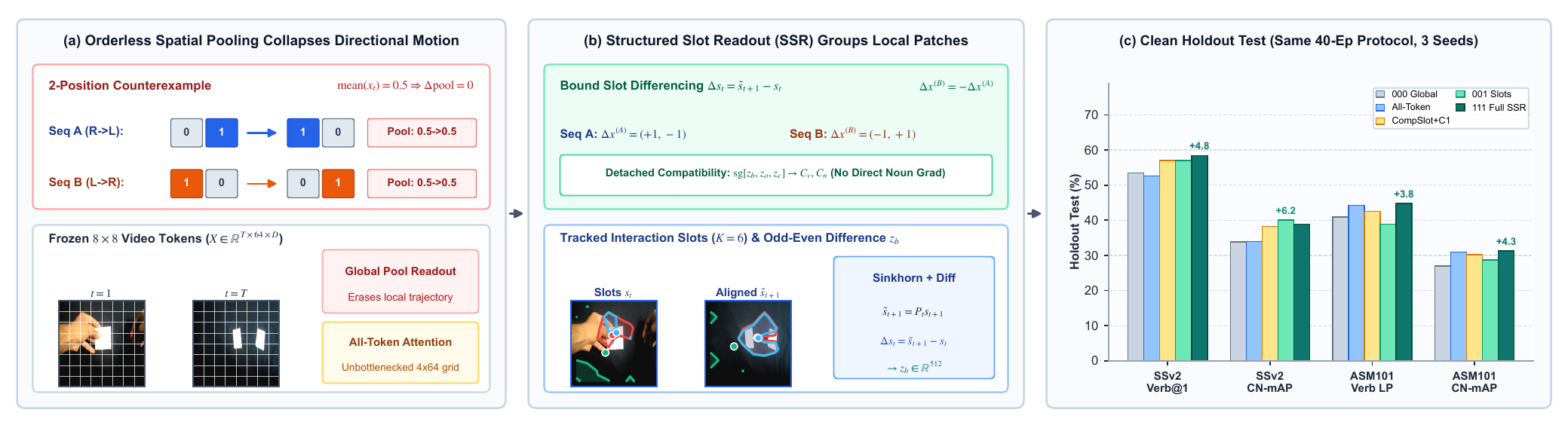}\vspace{-5pt}
\caption{\textbf{Motivation and controlled readout comparison on frozen video tokens.} \textbf{(a)} Spatial pooling collapses opposite 2-position trajectories to identical summaries ($\Delta\mathrm{pool}=0$), while all-token attention mixes all $8\times 8$ patches without spatial grouping. \textbf{(b)} \textbf{Structured Slot Readout (SSR)} groups $K=6$ overlapping spatial slots (\textbf{C3}) and aligns them across frames before odd--even differencing (\textbf{C2}, $\Delta s_t = \tilde{s}_{t+1} - s_t$), optionally coupling $z_b$ with detached noun/scene streams via stop-gradient gates (\textbf{C1}, $\mathrm{sg}[z_b, z_o, z_c]$). \textbf{(c)} On duplicate-quarantined 40-epoch holdout test splits (3 seeds, \cref{tab:rep_baselines}), spatial-slot readouts (\texttt{001} C3-only, \texttt{CompSlot+C1}, \texttt{111} Full SSR) outperform matched \texttt{000} Global Pool and \texttt{All-Token} readouts (callouts mark pure-slot \texttt{001-000} on single-object SSv2 CN-mAP and multi-stream \texttt{111-000} elsewhere).}
\label{fig:toy_example}
\vspace{-6pt}
\end{figure*}

\paragraph{What pooling can discard}
\Cref{fig:toy_example} illustrates a basic aggregation tension with two spatial positions: reversing $(0,1)\rightarrow(1,0)$ flips local displacement from $(+1,-1)$ to $(-1,+1)$, yet frame-wise mean ($0.5$) and max ($1.0$) pooling give identical summaries ($\Delta\mathrm{pool}=0$). Compressing spatial structure before temporal comparison risks discarding local motion direction, whereas ungrouped attention over all $T{\times}P$ patches mixes actors with background; we test both against slot-based readouts.

\paragraph{Structured slot readout and variant selection}
\textbf{SSR} modularly combines three mechanisms across an 8-arm $2^3$ factorial (\texttt{000}--\texttt{111}): \textbf{(C1) Detached static role separation}, where object ($z_o$) and context ($z_c$) branches couple to $z_b$ via stop-gradient gates ($\operatorname{sg}[z_b, z_o, z_c]$), blocking direct noun-head gradients into $B(X)$; \textbf{(C2) Directional + even decomposition}, pairing antisymmetric forward--reverse differences with symmetric summaries; and \textbf{(C3) Overlapping spatial slots}, grouping patches into $K{=}6$ single-pass gated slots (preserving shared hand--object regions, unlike 3-iteration competitive ownership in \texttt{CompSlot}~\cite{qian2024rethinking}) with Sinkhorn soft reordering that simplifies to zero-cost identity indexing when shared queries stabilize slot order. Each tier targets a distinct regime: C3-only (\textbf{\texttt{001}}) for pure cross-noun retrieval, single-vector \textbf{SSR-Lite} (\texttt{SlotDiff-1Vec}, C2+C3; $512$-D \texttt{011}) for directional retrieval, \textbf{SSR-Static} for closed-world calibration, and \textbf{Full SSR (\texttt{111})} for joint recognition and cluttered scenes.

\paragraph{Empirical findings}
Across $2^3$ and $3{\times}2$ controls (\cref{sec:experiments,sec:ablations}), learned spatial grouping drives SSv2 CN-mAP and complements C1/C2 on Assembly101, while C1/C2 track dataset structure: on single-object SSv2, multi-task C1 and strict $T{=}4$ antisymmetric C2 slightly compress non-reversible deformation cues, whereas on multi-part Assembly101 C1 offloads object shortcuts and C2 sharpens verb probing and reversal. Vs.\ multi-stream all-token attention, Full SSR saves $20.5\%$ training time and $1.84\text{ GiB}$ at $256$ tokens ($T{=}4, 8{\times}8$), widening to $2.8{\times}$--$3.1{\times}$ faster and $2.6{\times}$ leaner at $2{,}048$ tokens ($T{=}8, 16{\times}16$).

\paragraph{Contributions}
\begin{itemize}
    \item We propose modular \textbf{Structured Slot Readouts} (\texttt{001}, \textbf{SSR-Lite}, \textbf{SSR-Static}, \textbf{Full SSR}) combining single-pass overlapping spatial slots (\textbf{C3}), detached static streams (\textbf{C1}), and antisymmetric transitions (\textbf{C2}) on frozen video tokens.
    \item Complete $2^3$ holdout/dev factorials, $3{\times}2$ alignment controls, branch probes, and stop-gradient toggles show that gains come from learned spatial grouping (identity matching Sinkhorn at $T{=}4/8$) and explain C1/C2 task regimes across $40/80/160$ epochs.
    \item Across SSv2, multi-view Assembly101, Sth-com, unseen-verb EK100 transfer, and three frozen backbones, SSR beats slot-free, all-token, and ported baselines while surpassing matched competitive slots~\cite{qian2024rethinking} on SSv2 retrieval ($+1.42$ to $+3.64$ CN-mAP) and Full SSR Assembly101 probing/retrieval ($+2.17$/$+1.01$).
\end{itemize}

\section{Related work}
\label{sec:related}

\paragraph{Compositional action recognition}
Something-Else~\cite{materzynska2020something} and compositional action recognition methods such as C2C~\cite{li2022c2c}, LogicCAR~\cite{logiccar2024}, and RCORE~\cite{rcore2025} study generalization to unseen verb--object combinations, while EPIC-KITCHENS-100~\cite{damen2022rescaling} evaluates egocentric action anticipation and recognition. Alongside standard closed-world harmonic mean (CW-HM) and AUC on Sth-com, we evaluate Cross-Noun Retrieval mAP (CN-mAP), which measures whether a behavior vector ranks clips of the same verb above other verbs when candidates sharing the query noun are excluded.

\paragraph{Object-centric video representation and adaptation}
Slot Attention~\cite{locatello2020object}, SAVi~\cite{kipf2022conditional}, and VideoSAUR~\cite{zadaianchuk2023videosaur} decompose scenes into structured latent slots, and Qian et al.~\cite{qian2024rethinking} apply competitive object-centric slot tokens and temporal interactions over frozen visual features for video adaptation. Building on this direction without adapting the backbone, we systematically compare readout structures over a shared frozen video token cache---including parameter-matched competitive-slot readouts (\texttt{CompSlot}~\cite{qian2024rethinking})---to characterize how spatial slot grouping, static branch detachment, and directional transitions affect cross-noun retrieval vs.\ joint recognition.

\paragraph{Latent world models and forward--inverse dynamics}
Predictive latent models include V-JEPA~\cite{bardes2024revisiting}, forward/inverse interaction models~\cite{pathak2017curiosity,agrawal2016learning}, and slot rollout models such as SlotFormer~\cite{wu2023slotformer} and PlaySlot~\cite{playslot2025}. Inspired by latent transition modeling, we test whether explicit slot-level state differencing suffices for behavior readout or requires auxiliary forward-prediction losses (\cref{tab:paradigm_diff,sec:ablations}).

\begin{figure*}[t]
\centering
\includegraphics[width=0.69\textwidth]{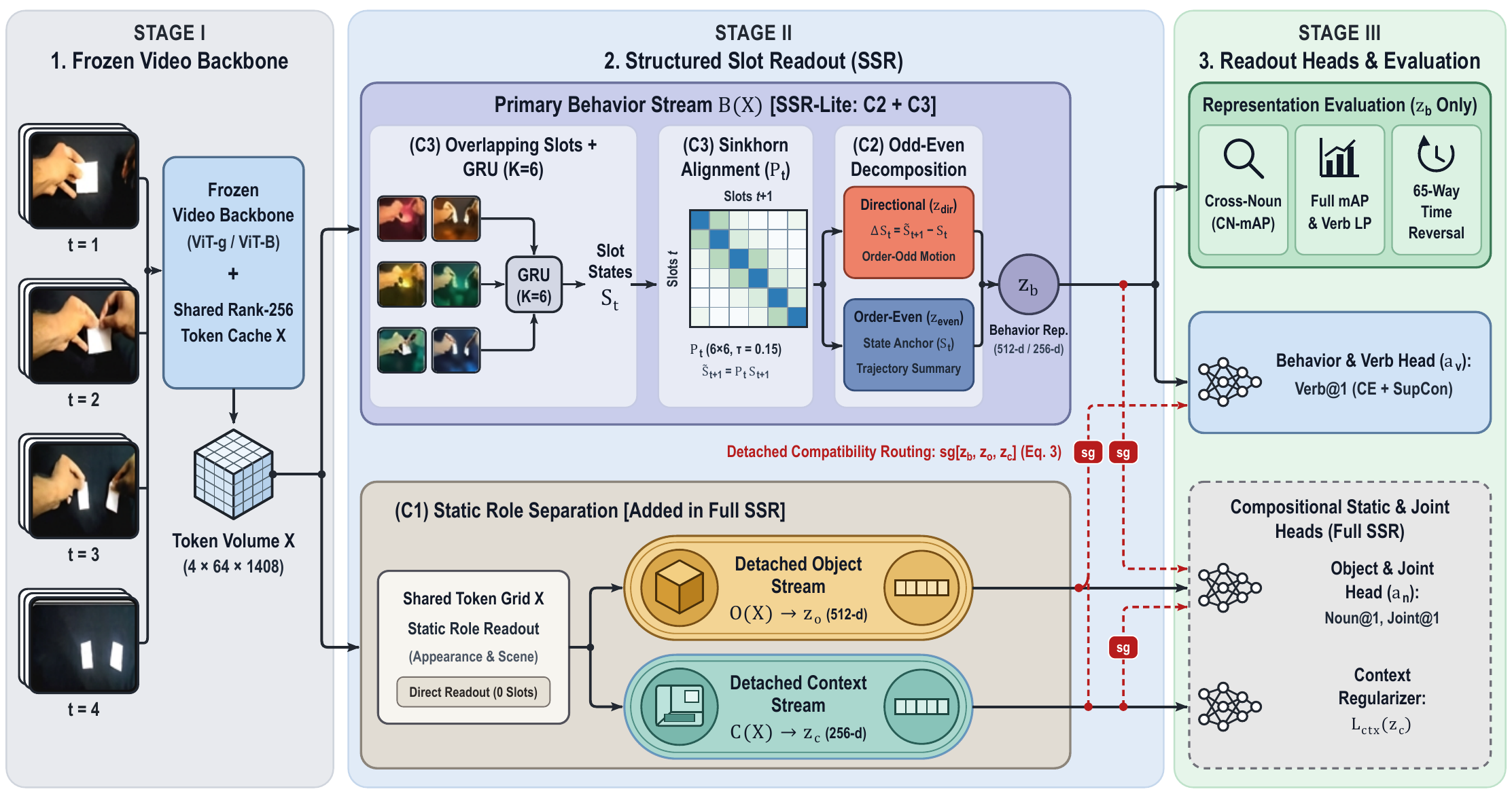}\vspace{-5pt}
\caption{\textbf{Overview of our Structured Slot Readout (SSR) architecture.} \textbf{(1)} Frozen video tokens ($X \in \mathbb{R}^{4\times 64\times 1408}$ from the shared rank-256 cache) feed three parallel streams. \textbf{(2)} The behavior stream $B(X)$ extracts $K=6$ overlapping spatial slots (\textbf{C3}), aligns adjacent frames via Sinkhorn transport $P_t$, and combines antisymmetric forward--reverse differences with order-even trajectory summaries (\textbf{C2}) into $z_b \in \mathbb{R}^{512}$; detached $O(X)$ and $C(X)$ streams (\textbf{C1}) summarize static appearance from $X$ without sharing slots. \textbf{(3)} Stop-gradient ($\mathrm{sg}$) gates block direct cross-branch head gradients; representation metrics (Verb LP, Full mAP, CN-mAP, Rev@1) evaluate $z_b$ alone, whereas classification heads evaluate $(a_v, a_n)$.}
\label{fig:ctf_pipeline}
\vspace{-6pt}
\end{figure*}

\section{Structured slot readout}
\label{sec:method}

Given a frozen token grid $X\in\mathbb{R}^{T\times P\times D_{\mathrm{in}}}$ ($T{=}4$, $P{=}8{\times}8$, $D_{\mathrm{in}}{=}1408$, reconstructed as $XQ_{\mathrm{orth}}Q_{\mathrm{orth}}^{\mathsf T}$ from a fixed data-independent QR-orthonormal basis $Q_{\mathrm{orth}}\in\mathbb{R}^{1408\times 256}$), Full SSR (\cref{fig:ctf_pipeline}) trains $B(X)=z_b\in\mathbb{R}^{512}$ alongside detached $O(X)=z_o\in\mathbb{R}^{512}$ and $C(X)=z_c\in\mathbb{R}^{256}$. Single-vector \textbf{SSR-Lite (SlotDiff-1Vec)} instantiates only $z_b\in\mathbb{R}^{256}$ (pure odd differences); \textbf{SSR-Static} pairs $z_b$ with pooled static $z_0$ via an object MLP to score $(v,o)$ as $\log p(v)+0.85\log p(o)+b\cdot\mathbb{I}[(v,o)\in\mathcal{Y}_{\mathrm{unseen}}]$.

\subsection{Spatial assignment and temporal binding}
The behavior path projects tokens to width $D=192$ and adds 2D sinusoidal spatial coordinates. Six learned slot queries ($K{=}6$, matching the $K{=}6$ baseline query count; sensitivity in \cref{tab:val_slot_count}) are clip-conditioned as $q_{t,k}=\operatorname{norm}(q_{\mathrm{basis},k}+0.15\psi(\bar{h}))$. For $\ell_2$-normalized queries $q_{t,k}$ and patch keys $h_{t,p}$, the spatial assignment weight is a temperature-scaled sigmoid--softmax product:
\begin{equation}
\begin{aligned}
\ell_{t,k,p}&=9q_{t,k}^{\mathsf T}h_{t,p},\;
A_{t,k,p}=u_{t,k,p}/\textstyle\sum_{p'}u_{t,k,p'},\\
u_{t,k,p}&=\sigma(\ell_{t,k,p})\operatorname{softmax}_{p}(0.6\ell_{t,k,p}) .
\end{aligned}
\end{equation}

\begin{table}[t]
\centering
\caption{\textbf{Architectural taxonomy of baseline readouts vs.\ our SSR family (C1--C3).} Baselines omit combinations of C1 (detached $z_o, z_c$), C2 (directional/even transitions), and C3 (overlapping spatial slots). SSR-Lite (SlotDiff-1Vec, $256$-D pure odd; \texttt{011} is its $512$-D odd+even factorial counterpart) uses a single behavior vector (\textbf{C1} = \xmark); Full SSR (\texttt{111}) combines C1--C3.}
\label{tab:paradigm_diff}
\scriptsize
\renewcommand{\arraystretch}{0.94}
\setlength{\tabcolsep}{0pt}
\begin{tabular*}{\columnwidth}{@{\extracolsep{\fill}}lccccc}
\toprule
\textbf{Method} & \textbf{C3: Slots} & \textbf{Bind} & \textbf{C2: Diff} & \textbf{C1} & \textbf{Aux} \\
\midrule
Global Pool (Pure) & \xmark & \xmark & \xmark & \xmark & \xmark \\
Pure All-Token & \xmark & Self-Attn & \xmark & \xmark & \xmark \\
MultiQuery-Attn ($K{=}6$) & Pool $K$ & \xmark & \xmark & \xmark & \xmark \\
Slot Attention~\cite{locatello2020object} & Softmax & Comp. & \xmark\ (Sym) & \xmark & \xmark \\
CompSlot / +C1~\cite{qian2024rethinking} & Iter.\ Soft. & Slot-Attn & Ord.\ MLP & \xmark/\cmark & \xmark \\
C2C-Style Port~\cite{li2022c2c} & \xmark & \xmark & \xmark & Shared & \xmark \\
Token-JEPA-Style~\cite{bardes2024revisiting} & \xmark & Pred. & \xmark & Shared & Pred \\
\midrule
SSR w/o Slots (\texttt{110}) & \xmark & \xmark & \cmark\,Odd+Ev & \cmark\,$z_o, z_c$ & \xmark \\
SSR w/o Diff (\texttt{101}) & \cmark\,($K{=}6$) & Ovlp+Sink & \xmark\ (Fwd) & \cmark\,$z_o, z_c$ & \xmark \\
\textbf{SSR-Lite (SlotDiff-1Vec)} & \cmark\,\textbf{($K{=}6$)} & \textbf{Ovlp+Sink} & \cmark\,\textbf{Odd} & \xmark & \xmark \\
\textbf{Full SSR (\texttt{111}: C1--C3)} & \cmark\,\textbf{($K{=}6$)} & \textbf{Ovlp+Sink} & \cmark\,\textbf{Odd+Ev} & \cmark\,\textbf{$z_o, z_c$} & \xmark \\
\bottomrule
\end{tabular*}
\vspace{-4pt}
\end{table}

\begin{table*}[!t]
\centering
\caption{\textbf{Protocol-separated comparison across holdout test splits, single-vector suites, and three frozen backbones} (3 seeds, sample SD; unbracketed entries: archived 3-seed means; `--`: undefined under suite; bold: best \emph{within protocol block}; split provenance in \cref{tab:provenance_audit}). \textbf{Panel~A1:} Same-protocol $512$-D holdout test on quarantined caches (40-ep \texttt{fit}, final checkpoint; full 12-arm + CIs in \cref{tab:holdout_full,tab:t8_unpooled}). \textbf{Panel~A2:} Single-vector ($192$-D / $256$-D) test baselines separated into archived ports (Full mAP, \cref{tab:factorial}) and clean shared-$z$ (CN-mAP, \cref{tab:shared}). \textbf{Panel~B:} EK100 unseen-verb split, ASM101 zero-shot ego transfer, and quarantined Sth-com (\cref{tab:legacy}; $T{=}16$ end-to-end refs: CompCos~\cite{mancini2021open} $30.2$, C2C~\cite{li2022c2c} $44.5$, LogicCAR~\cite{logiccar2024} $45.2$, RCORE~\cite{rcore2025} $46.1$ [enhance, closed-world test-tuned]; 18-ep 3-stream cached EK100 val in \cref{sec:rep_baselines}). \textbf{Panel~C:} VideoMAE-Base and CLIP-ViT-B/16.}
\label{tab:rep_baselines}
{\fontsize{6.3pt}{7.4pt}\selectfont
\renewcommand{\arraystretch}{0.88}
\setlength{\tabcolsep}{0pt}
\begin{tabular*}{\textwidth}{@{\extracolsep{\fill}}lcccccccccc}
\toprule
\multicolumn{11}{l}{\textbf{Panel A1: Same-Protocol Independent Holdout Test Split ($512$-D, 40-Epoch \texttt{fit} $\to$ Sealed \texttt{test}, Duplicate-Quarantined; \cref{tab:holdout_full})}} \\
\midrule
\textbf{Holdout Test Readout Arm} & \multicolumn{5}{c}{\textbf{SSv2 Unseen-Comp Holdout Test}} & \multicolumn{5}{c}{\textbf{Assembly101 Static Holdout Test}} \\
\cmidrule(lr){2-6} \cmidrule(lr){7-11}
 & \textbf{Params} & \textbf{Verb@1} & \textbf{Verb LP} & \textbf{CN-mAP} & \textbf{Joint@1} & \textbf{Params} & \textbf{Verb@1} & \textbf{Verb LP} & \textbf{CN-mAP} & \textbf{Joint@1} \\
\midrule
\texttt{000} Global Readout (No Slots) & 3.53M & $53.53{\pm}0.70$ & $54.01{\pm}0.64$ & $33.85{\pm}0.55$ & $0.65{\pm}0.16$ & 2.27M & $41.35{\pm}0.85$ & $40.96{\pm}0.56$ & $26.95{\pm}0.28$ & $0.69{\pm}0.13$ \\
\texttt{001} Spatial Slots ($K{=}6$, Fwd Pool) & 3.56M & $57.04{\pm}0.44$ & $57.97{\pm}0.28$ & $\mathbf{40.07{\pm}0.75}$ & $0.61{\pm}0.20$ & 2.30M & $42.82{\pm}0.72$ & $38.93{\pm}0.25$ & $28.70{\pm}0.08$ & $0.21{\pm}0.05$ \\
\texttt{011} Spatial Slots + C2 ($512$-D, No C1) & 3.56M & $58.10{\pm}0.70$ & $57.72{\pm}0.86$ & $39.77{\pm}0.46$ & $0.51{\pm}0.23$ & 2.30M & $\mathbf{43.77{\pm}0.16}$ & $42.51{\pm}0.12$ & $29.08{\pm}0.05$ & $0.38{\pm}0.03$ \\
CompSlot-Ord~\cite{qian2024rethinking} ($K{=}6$, Ord.) & 3.54M & $55.44{\pm}1.19$ & $57.09{\pm}0.84$ & $38.65{\pm}0.32$ & $0.27{\pm}0.10$ & 2.28M & $43.19{\pm}0.30$ & $40.43{\pm}0.78$ & $28.99{\pm}0.33$ & $0.42{\pm}0.05$ \\
All-Token w/ C1+C2 ($T{\times}P$) & 6.19M & $52.62{\pm}1.31$ & $54.14{\pm}1.43$ & $33.90{\pm}1.44$ & $8.49{\pm}1.00$ & 4.31M & $42.58{\pm}0.38$ & $44.19{\pm}0.59$ & $30.97{\pm}0.48$ & $6.86{\pm}0.05$ \\
CompSlot+C1~\cite{qian2024rethinking} ($K{=}6$, +C1) & 6.15M & $57.02{\pm}0.30$ & $57.99{\pm}0.46$ & $38.22{\pm}0.25$ & $9.18{\pm}0.19$ & 4.26M & $43.28{\pm}0.75$ & $42.57{\pm}0.82$ & $30.24{\pm}0.60$ & $\mathbf{7.72{\pm}0.55}$ \\
\texttt{101} Spatial Slots + C1 (No C2) & 6.17M & $57.78{\pm}0.79$ & $57.86{\pm}0.35$ & $39.93{\pm}0.53$ & $\mathbf{9.20{\pm}0.51}$ & 4.28M & $40.93{\pm}0.46$ & $40.19{\pm}0.53$ & $29.26{\pm}0.18$ & $5.13{\pm}0.27$ \\
\textbf{\texttt{111} Full SSR (C1+C2+C3, $K{=}6$)} & \textbf{6.17M} & $\mathbf{58.37{\pm}0.66}$ & $\mathbf{58.26{\pm}1.04}$ & $38.92{\pm}0.72$ & $8.87{\pm}0.60$ & \textbf{4.28M} & $43.47{\pm}0.47$ & $\mathbf{44.74{\pm}0.23}$ & $\mathbf{31.24{\pm}0.38}$ & $7.19{\pm}0.45$ \\
\bottomrule
\end{tabular*}
\vspace{0.5pt}

\begin{tabular*}{\textwidth}{@{\extracolsep{\fill}}lcccccccccc}
\toprule
\multicolumn{11}{l}{\textbf{Panel A2: Single-Vector Test Baselines ($192$-D / $256$-D; Top: Archived Port Suite, \cref{tab:factorial}; Bottom: Quarantined Clean Shared-$z$, \cref{tab:shared})}} \\
\midrule
\textbf{Single-Vector Readout ($192$/$256$-D)} & \textbf{Params} & \textbf{Verb@1} & \textbf{Verb LP} & \textbf{Full mAP} & \textbf{CN-mAP} & \textbf{Params} & \textbf{Verb@1} & \textbf{Verb LP} & \textbf{Full mAP} & \textbf{CN-mAP} \\
\midrule
Standard Global Pool ($192$-D) & 9.14M & $44.02{\pm}0.98$ & $45.18{\pm}0.85$ & $54.02{\pm}0.99$ & -- & 7.88M & $20.07{\pm}0.79$ & $18.83{\pm}0.93$ & $29.87{\pm}0.80$ & -- \\
MultiQuery-AttnPool ($K{=}6$) & 7.00M & $43.27{\pm}0.64$ & $43.15{\pm}1.21$ & $49.99{\pm}1.33$ & -- & 5.70M & $22.52{\pm}0.66$ & $23.38{\pm}1.40$ & $31.19{\pm}0.34$ & -- \\
SlotDiff-1Vec (Symmetric Pool) & 6.29M & $42.61{\pm}1.31$ & $42.80{\pm}1.78$ & $47.67{\pm}1.46$ & -- & 4.95M & $35.61{\pm}1.37$ & $33.72{\pm}0.47$ & $36.84{\pm}0.90$ & -- \\
Token-JEPA-Style Port~\cite{bardes2024revisiting} & 6.59M & $49.61{\pm}0.75$ & $51.38{\pm}0.88$ & $58.17{\pm}0.39$ & -- & 5.34M & $29.44{\pm}3.88$ & $37.26{\pm}4.91$ & $26.41{\pm}5.39$ & -- \\
C2C-Style Multi-Branch~\cite{li2022c2c} & 10.01M & $53.73{\pm}0.34$ & $53.55{\pm}0.55$ & $59.88{\pm}0.38$ & -- & 7.49M & $38.01{\pm}1.39$ & $40.39{\pm}1.08$ & $47.49{\pm}0.90$ & -- \\
\textbf{SSR-Lite (SlotDiff-1Vec, Init.)} & \textbf{6.29M} & $\mathbf{55.32{\pm}0.49}$ & $\mathbf{55.34{\pm}0.95}$ & $\mathbf{60.98{\pm}0.58}$ & -- & \textbf{4.95M} & $\mathbf{41.89{\pm}0.65}$ & $\mathbf{42.52{\pm}1.16}$ & $\mathbf{48.07{\pm}1.74}$ & -- \\
\cmidrule(lr){1-11}
All-Token (2-Layer, Clean) & 7.00M & $49.42{\pm}0.86$ & $50.31{\pm}1.02$ & -- & $33.86{\pm}0.23$ & 5.74M & $40.01{\pm}1.96$ & $39.34{\pm}2.18$ & $33.69{\pm}0.66$ & $26.95{\pm}0.66$ \\
CompSlot-Ord ($K{=}6$, Clean) & 3.94M & $\mathbf{55.09{\pm}0.95}$ & $\mathbf{56.14{\pm}0.54}$ & -- & $\mathbf{37.63{\pm}0.91}$ & 2.69M & $42.63{\pm}1.78$ & $41.83{\pm}2.16$ & -- & $28.94{\pm}1.58$ \\
\textbf{SSR-Lite (SlotDiff-1Vec, Clean)} & 5.15M & $54.71{\pm}2.08$ & $55.15{\pm}2.08$ & -- & $36.70{\pm}2.68$ & 3.89M & $\mathbf{43.43{\pm}1.56}$ & $\mathbf{42.60{\pm}1.74}$ & $\mathbf{35.75{\pm}0.52}$ & $\mathbf{29.33{\pm}0.39}$ \\
\bottomrule
\end{tabular*}
\vspace{0.5pt}

\begin{tabular*}{\textwidth}{@{\extracolsep{\fill}}lcccccc}
\toprule
\multicolumn{7}{l}{\textbf{Panel B: EK100 Unseen-Verb Split, Assembly101 Zero-Shot Egocentric Transfer, and Closed-World Sth-com (3 Seeds; Full Suite in \cref{tab:legacy})}} \\
\midrule
\textbf{Method / Readout Variant} & \textbf{EK100 Seen@1 / Unseen LP} & \textbf{EK100 R@1 / mAP} & \textbf{ASM101 Ego (Verb / LP)} & \textbf{Sth-com CW-Val HM} & \textbf{Sth-com AUC} & \textbf{Sth-com CN-mAP} \\
\midrule
No-Slot Global Pool (+Stat on Sth-com) & $71.00$ / $51.62$ & $30.97$ / $25.93$ & $39.11$ / $38.51$ & $40.99\pm0.59$ & $22.78\pm0.49$ & $30.92\pm0.70$ \\
Token-JEPA-Style Port~\cite{bardes2024revisiting} (+Stat) & $69.35$ / $49.03$ & $27.37$ / $23.96$ & $29.57$ / $38.75$ & $38.21\pm3.17$ & $20.03\pm3.06$ & $27.52\pm4.91$ \\
C2C-Style Multi-Branch~\cite{li2022c2c} (+Stat) & $72.22$ / $51.48$ & $\mathbf{34.40}$ / $25.54$ & $34.72$ / $37.45$ & $38.25\pm0.28$ & $19.68\pm0.43$ & $28.39\pm0.57$ \\
\textbf{SSR-Lite (SlotDiff-1Vec: C2+C3)} & $\mathbf{73.07}$ / $\mathbf{55.08}$ & $34.10$ / $\mathbf{27.66}$ & $\mathbf{42.90}$ / $\mathbf{44.01}$ & $42.31\pm0.09$ & $24.00\pm0.21$ & $\mathbf{33.65\pm0.70}$ \\
\textbf{SSR-Static (SlotDiff-1Vec + Static $z_o$)} & -- & -- & -- & $\mathbf{43.11\pm1.11}$ & $\mathbf{24.96\pm1.06}$ & $33.35\pm1.65$ \\
\bottomrule
\end{tabular*}
\vspace{0.5pt}

\begin{tabular*}{\textwidth}{@{\extracolsep{\fill}}lcccccccc}
\toprule
\multicolumn{9}{l}{\textbf{Panel C: Independent Frozen Backbones on SSv2 Unseen-Comp ($T{=}4, 8{\times}8$ Tokens; Top 3: Single-Vec Test Full mAP; Bottom: Dev Val CN-mAP)}} \\
\midrule
\textbf{Method / Readout Family} & \multicolumn{4}{c}{\textbf{VideoMAE-Base ($8{\times}8$ Frozen Tokens)}} & \multicolumn{4}{c}{\textbf{CLIP-ViT-B/16 ($8{\times}8$ Frozen Tokens)}} \\
\cmidrule(lr){2-5} \cmidrule(lr){6-9}
 & \textbf{Verb Top-1} & \textbf{Verb LP} & \textbf{CN-R@1} & \textbf{Prot.\ mAP} & \textbf{Verb Top-1} & \textbf{Verb LP} & \textbf{CN-R@1} & \textbf{Prot.\ mAP} \\
\midrule
No-Slot Global Pool (Single-Vec Test) & $17.23$ & $17.93$ & $16.75\pm1.58$ & $16.72\pm2.51$ & $9.24$ & $10.52$ & $9.51\pm1.56$ & $9.24\pm1.82$ \\
Token-JEPA-Style Port~\cite{bardes2024revisiting} (Single-Vec Test) & $15.70$ & $17.45$ & $15.04\pm0.32$ & $13.42\pm1.00$ & $5.14$ & $6.35$ & $4.64\pm1.37$ & $3.80\pm0.98$ \\
\textbf{SSR-Lite (SlotDiff-1Vec, Single-Vec Test)} & $\mathbf{32.71}$ & $\mathbf{31.85}$ & $\mathbf{32.24\pm0.73}$ & $\mathbf{33.92\pm0.42}$ & $\mathbf{22.44}$ & $\mathbf{23.47}$ & $\mathbf{20.88\pm1.28}$ & $\mathbf{18.20\pm1.95}$ \\
\cmidrule(lr){1-9}
\textbf{Full SSR (\texttt{111}: Multi-Stream Dev Val, CN-mAP)} & $35.42$ & $36.72$ & $26.62\pm0.84$ & $17.79\pm0.20$ & $24.28$ & $26.32$ & $15.12\pm2.48$ & $8.46\pm1.36$ \\
\bottomrule
\end{tabular*}}
\vspace{-4pt}
\end{table*}

Each slot aggregates patch values $m_{t,k}=\sum_p A_{t,k,p}v_{t,p}$, computes 4D spatial coordinates $[\mathbf{p}_{t,k},\boldsymbol{\sigma}_{t,k}]$ with centroid $\mathbf{p}_{t,k} = \sum_p A_{t,k,p}\mathbf{g}_p \in [-1,1]^2$ and spread $\boldsymbol{\sigma}_{t,k}$, and refines $s_{t,k}=\operatorname{norm}(\operatorname{GRUCell}(m_{t,k}, q_{t,k}))\in\mathbb{R}^{D}$ per frame before cross-frame binding. Normalizing over patches $p$ per slot $k$ allows overlapping coverage rather than strict pixel competition.

To align slot states across adjacent frames $t$ and $t{+}1$, we form transport cost $C_{t,k,j}$ combining cosine feature distance, 4D spatial displacement, and constant-velocity extrapolated displacement ($\mathbf{v}_{1,k}{=}\mathbf{0}$ at $t{=}1$) with weights $(1.0, 0.45, 0.25)$. Starting from $L^{(0)} = -C_t / \tau$ ($\tau{=}0.15$), $4$ differentiable log-Sinkhorn steps alternate column and row log-sum-exp normalization ($L'_{k,j} = L^{(r-1)}_{k,j} - \operatorname{LSE}_{k'}(L^{(r-1)}_{k',j})$, $L^{(r)}_{k,j} = L'_{k,j} - \operatorname{LSE}_{j'}(L'_{k,j'})$), followed by row normalization $P_{t,k,j}=\exp(L^{(4)}_{k,j})/\sum_{j'}\exp(L^{(4)}_{k,j'})$ ($\sum_j P_{t,k,j}{=}1$) so $\tilde{s}_{t+1,k} = \sum_j P_{t,k,j}s_{t+1,j}$ (providing a general soft-reordering safeguard, though shared queries $q_{t,k}$ allow zero-cost identity indexing $P_t{=}I$ to match at $T{=}4/8$, \cref{sec:ablations}). Each slot predicts a transition gate $w_{t,k}^{\mathrm{tr}}\in(0,1)$ from its state and assignment statistics (max logit, mean activation, spatial entropy).

\subsection{Directional and even features}
Running slot binding on forward tokens $X_{1:T}$ and reversed tokens $X^{\mathrm{rev}}_{1:T}=(X_T,\dots,X_1)$ produces trajectory tuples $(u_{\mathrm{fwd}}, \bar{\Delta}_{\mathrm{fwd}})$ and $(u_{\mathrm{bwd}}, \bar{\Delta}_{\mathrm{bwd}})$. On each pass, $e_{\mathrm{start}} = 0.65 s_1 + 0.35 \tilde{s}_2$ and $e_{\mathrm{end}} = 0.35 \tilde{s}_{T-1} + 0.65 \tilde{s}_T$ denote weighted endpoints, $\bar{\Delta}_s$ and $\bar{\Delta}_p$ denote $w_{t,k}^{\mathrm{tr}}$-weighted mean slot state and centroid steps ($\Delta s_{t,k} = \tilde{s}_{t+1,k} - s_{t,k}$), and $u = f_{\mathrm{traj}}([e_{\mathrm{start}}, e_{\mathrm{end}}, e_{\mathrm{end}}{-}e_{\mathrm{start}}, \bar{\Delta}_s, \bar{\Delta}_p])$. With bias-free linear layers $W_{\mathrm{dir}}, W_{\Delta}$, we form $u_{\mathrm{odd}}=\frac{1}{2}(u_{\mathrm{fwd}}-u_{\mathrm{bwd}})$ and $\bar{\Delta}_{\mathrm{odd}}=\frac{1}{2}(\bar{\Delta}_{\mathrm{fwd}}-\bar{\Delta}_{\mathrm{bwd}})$ so $z_{\mathrm{dir}} = \operatorname{norm}(W_{\mathrm{dir}}u_{\mathrm{odd}} + 0.35\,W_{\Delta}\bar{\Delta}_{\mathrm{odd}})$, while $z_{\mathrm{even}}$ pools $\frac{1}{2}(u_{\mathrm{fwd}}+u_{\mathrm{bwd}})$ and symmetric state summaries:
\begin{equation}
z_b=\operatorname{norm}(0.55z_{\mathrm{dir}}+0.45z_{\mathrm{even}}).
\label{eq:behavior_mix}
\end{equation}
Under cached token reversal $X^{\mathrm{rev}}_{1:T}$, the forward and backward passes swap, so $z_{\mathrm{dir}}(X^{\mathrm{rev}}) = -z_{\mathrm{dir}}(X)$ and $z_{\mathrm{even}}(X^{\mathrm{rev}}) = +z_{\mathrm{even}}(X)$ hold identically. Single-vector \textbf{SSR-Lite (SlotDiff-1Vec)} pools odd slot differences $\tilde{s}_{t+1,k}-s_{t,k}$ into $z_b\in\mathbb{R}^{256}$.

\subsection{Independent static streams and supervision}
\begin{figure*}[!t]
\centering
\includegraphics[width=0.76\textwidth]{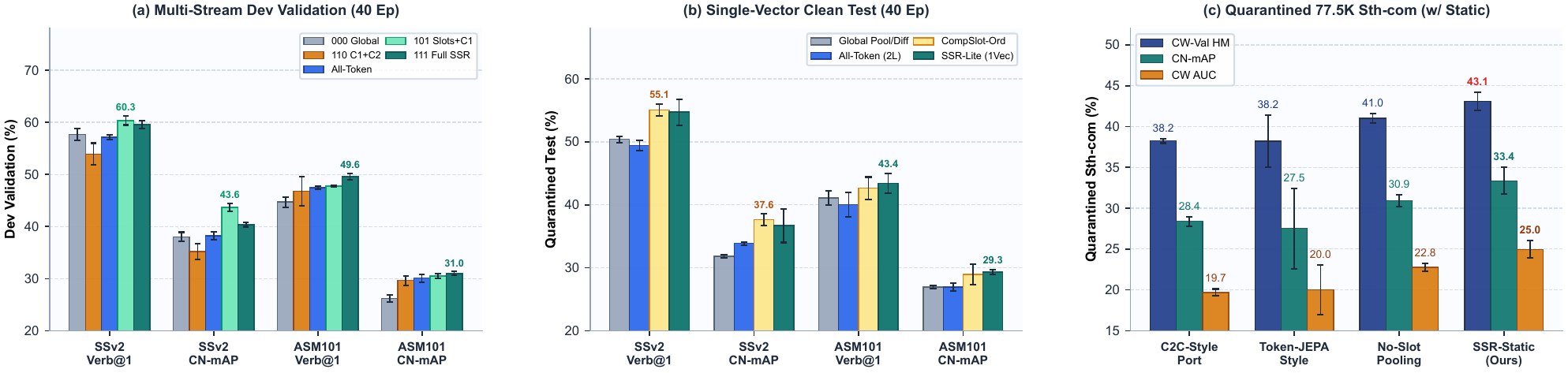}\vspace{-5pt}
\caption{\textbf{Protocol-separated visual comparison across benchmarks (3 seeds, sample SD).} \textbf{(a)} Development validation $2^3$ multi-stream comparison on SSv2 and Assembly101 (\cref{tab:main_readout}). \textbf{(b)} Post-quarantine clean single-vector shared-$z$ test comparison (\cref{tab:rep_baselines} Panel~A2, \cref{tab:shared}). \textbf{(c)} Quarantined Sth-com closed-world compositional evaluation with a shared static branch (\cref{tab:rep_baselines} Panel~B, \cref{tab:legacy}).}
\label{fig:method_advantage}
\vspace{-6pt}
\end{figure*}

\begin{figure*}[!t]
\centering
\includegraphics[width=0.73\textwidth]{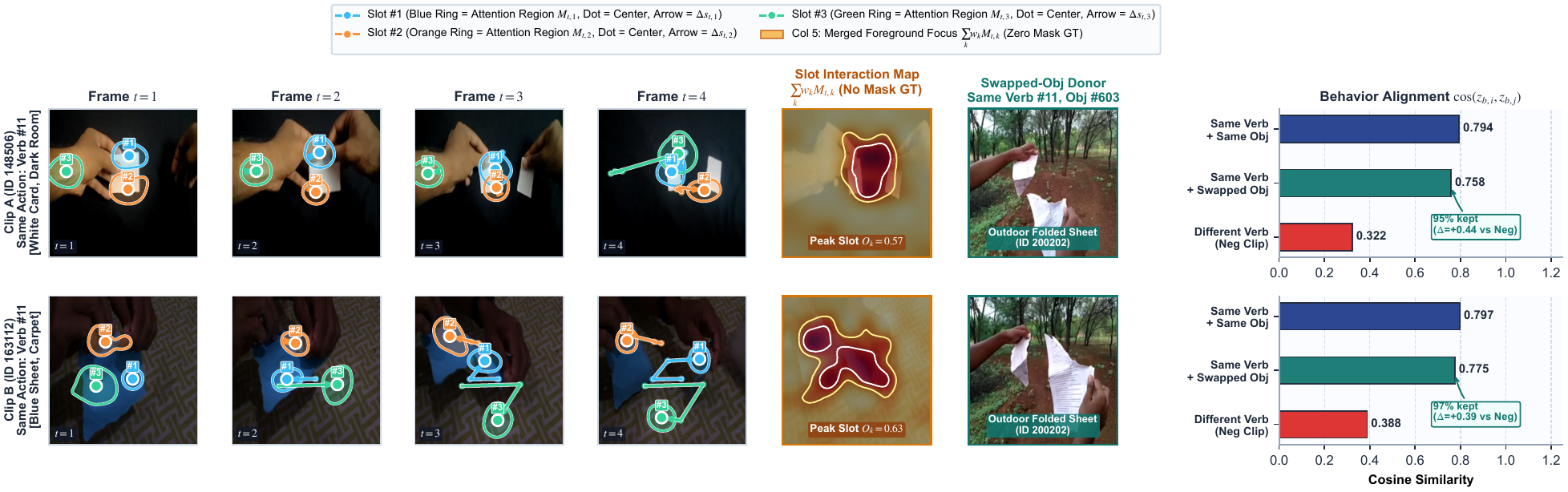}\vspace{-5pt}
\caption{\textbf{Qualitative visualization of bound spatial slot trajectories and cross-object behavior alignment on SSv2 clips.} Columns 1--4 ($T{=}4$ frames sharing Verb \#11) render post-processed top-3 slot overlays $M_{t,k}$ on upsampled $8{\times}8$ $A_{t,k}$ (blending center/brightness/temporal priors, inter-slot suppression, Gaussian contours, and region-centroid arrows; SSR itself consumes raw $8{\times}8$ $A_{t,k}$). Column 5 shows $\sum_k w_k M_{t,k}$, Column 6 shows a natural cross-noun clip (Obj \#603), and Column 7 reports unmodified $z_b$ cosines ($95\%/97\%$ denote cross-/same-object ratios $0.758/0.794$ and $0.775/0.797$, not branch removal).}
\label{fig:rgb_trajectories}
\vspace{-6pt}
\end{figure*}

In Full SSR (\textbf{C1}), the object encoder $O(X)$ projects $X$ through an independent linear layer and pools mean, max, and endpoint token summaries into $z_o\in\mathbb{R}^{512}$, while the context encoder $C(X)$ produces $z_c\in\mathbb{R}^{256}$ from endpoint-weighted tokens.

Let $\operatorname{sg}[\cdot]$ denote the stop-gradient operator. The verb and noun classification logits are
\begin{equation}
\begin{aligned}
a_v&=W_vz_b+0.2C_v(\operatorname{sg}[z_b,z_o,z_c]),\\
a_n&=W_nz_o+0.2C_n(\operatorname{sg}[z_o,z_b,z_c]).
\end{aligned}
\label{eq:compat_heads}
\end{equation}
Because $C_v$ and $C_n$ read detached features ($\operatorname{sg}[z_b, z_o, z_c]$), direct cross-branch head gradients into $B(X)$ and $O(X)$ are blocked; indirect coupling via $(a_v, a_n)$ is tested with standalone $\operatorname{sg}$ toggles in \cref{sec:ablations} (when $\mathrm{C1}{=}0$, linear heads $W_v, W_n$ read $z_b$ directly without $z_o, z_c$; \textbf{Pure Joint@1} omits $0.2C_{v/n}$). Representation metrics evaluate $\ell_2$-normalized $z_b$ alone; classification metrics evaluate $(a_v, a_n)$. Training minimizes $\mathcal{L}_{\mathrm{CE}}^{\mathrm{verb}}(a_v) + 0.45\,\mathcal{L}_{\mathrm{CE}}^{\mathrm{noun}}(a_n) + 0.55\,\mathcal{L}_{\mathrm{SupCon}}^{\mathrm{verb}}(z_b) + 0.10\,\mathcal{L}_{\mathrm{ctx}}(z_c)$, where $\mathcal{L}_{\mathrm{SupCon}}^{\mathrm{verb}}$ ($\tau{=}0.1$) masks out same-video/sequence pairs and $\mathcal{L}_{\mathrm{ctx}}$ penalizes endpoint drift plus $\tau{=}0.1$ InfoNCE (\cref{app:hyperparams}).

\section{Main experiments and baseline comparisons}
\label{sec:experiments}

\subsection{Benchmarks, protocols, and baselines}
\paragraph{Datasets and evaluation protocols}
We evaluate all readouts on frozen $T{=}4, P{=}8{\times}8$ token caches ($D_{\mathrm{in}}{=}1408$ InternVideo2-1B~\cite{wang2024internvideo2}, VideoMAE-Base~\cite{tong2022videomae}, CLIP ViT-B/16~\cite{radford2021learning}; full provenance, source repositories, and duplicate-quarantine audits in \cref{tab:provenance_audit,app:hyperparams}):
\begin{itemize}[leftmargin=11pt,itemsep=1pt,topsep=2pt]
    \item \textbf{Multi-stream validation and holdout suites (\cref{sec:rep_baselines,sec:ablations}):} We evaluate unseen compositions on duplicate-quarantined Something-Something-v2 (SSv2~\cite{goyal2017something}) and multi-view Assembly101~\cite{sener2022assembly101} (grouping synchronized static views per action segment into \texttt{fit}, \texttt{val}, and sealed \texttt{test}, plus cross-view zero-shot egocentric transfer from static-\texttt{fit} heads/probes without ego labels). All $512$-D multi-stream arms train on \texttt{fit} with SupCon+CE for $40$ epochs ($18$ on a kitchen-disjoint cached EK100 split) and evaluate final-epoch checkpoints across $3$ seeds ($3{,}000$ paired bootstrap draws).
    \item \textbf{Single-vector and compositional suites (\cref{sec:rep_baselines,app:single_vec}):} Single-vector readouts evaluate on SSv2 (archived port and quarantined shared-$z$ protocols in \cref{tab:shared,tab:factorial}), Assembly101, an EPIC-KITCHENS-100~\cite{damen2022rescaling} unseen-verb split (evaluating both seen-verb classification and unseen-verb probing/retrieval), and Closed-/Open-World Sth-com~\cite{li2022c2c} (quarantined and full splits in \cref{tab:legacy}). $192$-D CE \textbf{Standard Global Pool} (Panel~A2) and $512$-D SupCon \textbf{\texttt{000}} (Panel~A1) differ only in width and loss.
\end{itemize}

\paragraph{Metrics}
Classification metrics (\textbf{Verb@1}, \textbf{Noun@1}, \textbf{Joint@1}) score $(a_v, a_n)$. Representation metrics score $\ell_2$-normalized $z_b$: \textbf{Verb/Noun LP} fit an $\ell_2$ ridge probe ($\alpha{=}1.0$) on \texttt{fit}/train; \textbf{CN-mAP} ranks $\mathcal{G}_i = \{j \neq i : y_n(j) \neq y_n(i)\}$ over queries with $\ge 1$ valid cross-noun positive (\cref{tab:provenance_audit}), while \textbf{Full mAP} ranks all $j \neq i$; \textbf{Rev@1} reverses cached tokens $X^{\mathrm{rev}}_{1:T}=(X_T,\dots,X_1)$ (\cref{tab:rgb_reversal} tests raw-RGB reversal). Tables report 3-seed sample SD ($\mathrm{ddof}{=}1$).

\begin{table*}[!t]
\centering
\caption{\textbf{8-arm $2^3$ $\mathrm{C1}{\times}\mathrm{C2}{\times}\mathrm{C3}$ factorial ablation (\texttt{000}--\texttt{111}) and reference arms on the development validation splits} (3 seeds, 40 epochs, sample SD; split details in \cref{tab:provenance_audit}). Adding C3 spatial slots lifts global-readout validation CN-mAP on both datasets (\texttt{001} vs.\ \texttt{000}: $+5.87$ / $+5.21$ pt; holdout contrasts in \cref{tab:holdout_full}), whereas C1 (\texttt{111} vs.\ \texttt{011}) trades $-1.10$ SSv2 CN-mAP for $+11.06$ / $+12.43$ Joint@1, and C2 (\texttt{111} vs.\ \texttt{101}) trades $-3.28$ SSv2 CN-mAP for $+3.24$ ASM101 Verb LP and zero-shot reversal (\cref{tab:reversal}).}
\label{tab:main_readout}
{\fontsize{6.3pt}{7.3pt}\selectfont
\renewcommand{\arraystretch}{0.82}
\setlength{\tabcolsep}{0pt}
\begin{tabular*}{\textwidth}{@{\extracolsep{\fill}}llccccccccc}
\toprule
Dataset & $2^3$ Factorial Arm (\texttt{C1 C2 C3}) & C1 & C2 & C3 & Params & Verb@1 & Noun@1 & Joint@1 & CN-mAP & Verb LP \\
\midrule
\multirow{11}{*}{\textbf{SSv2}}
 & \texttt{000} Matched Global Base (512-D, multi-loss) & \xmark & \xmark & \xmark & 3.53M & $57.71 \pm 1.11$ & $6.96 \pm 0.28$ & $5.55 \pm 0.38$ & $38.01 \pm 0.90$ & $57.34 \pm 1.22$ \\
 & \texttt{100} C1-Only: Static Streams on Global & \cmark & \xmark & \xmark & 6.14M & $56.64 \pm 1.29$ & $23.31 \pm 0.29$ & $15.32 \pm 0.33$ & $37.77 \pm 1.17$ & $57.79 \pm 0.79$ \\
 & \texttt{010} C2-Only: Odd/Even Diff on Global & \xmark & \cmark & \xmark & 3.53M & $55.53 \pm 1.52$ & $6.66 \pm 0.22$ & $4.96 \pm 0.23$ & $35.45 \pm 0.88$ & $55.16 \pm 1.83$ \\
 & \texttt{001} C3-Only: Spatial Slots (Fwd Pool, No Diff) & \xmark & \xmark & \cmark\ ($K{=}6$) & 3.56M & $\mathbf{60.34 \pm 0.39}$ & $6.55 \pm 0.22$ & $5.36 \pm 0.23$ & $\mathbf{43.88 \pm 0.83}$ & $60.38 \pm 0.51$ \\
 & \texttt{110} C1+C2: SSR w/o Spatial Slots & \cmark & \cmark & \xmark & 6.14M & $53.90 \pm 2.10$ & $23.20 \pm 0.59$ & $14.21 \pm 0.87$ & $35.19 \pm 1.54$ & $54.68 \pm 2.72$ \\
 & \texttt{101} C1+C3: SSR w/o Odd/Even Diff & \cmark & \xmark & \cmark\ ($K{=}6$) & 6.17M & $\mathbf{60.34 \pm 0.86}$ & $\mathbf{23.75 \pm 0.33}$ & $\mathbf{16.46 \pm 0.85}$ & $43.65 \pm 0.78$ & $60.08 \pm 0.72$ \\
 & \texttt{011} C2+C3: SSR-Lite (w/o Static Streams) & \xmark & \cmark & \cmark\ ($K{=}6$) & 3.56M & $59.34 \pm 1.58$ & $6.84 \pm 0.34$ & $5.14 \pm 0.26$ & $41.47 \pm 0.51$ & $59.08 \pm 0.86$ \\
 & \textbf{\texttt{111} Full SSR (Ours: C1+C2+C3)} & \cmark & \cmark & \cmark\ \textbf{($K{=}6$)} & \textbf{6.17M} & $59.56 \pm 0.79$ & $22.79 \pm 0.23$ & $16.20 \pm 0.55$ & $40.37 \pm 0.40$ & $60.34 \pm 0.28$ \\
\cmidrule(lr){2-11}
 & Ref: All-Token w/ C1+C2 (w/o Slot Bottleneck) & \cmark & \cmark & \xmark\ ($T{\times}P$) & 6.19M & $57.12 \pm 0.45$ & $23.42 \pm 1.06$ & $15.32 \pm 1.17$ & $38.23 \pm 0.76$ & $58.08 \pm 1.78$ \\
 & Ref: CompSlot+C1~\cite{qian2024rethinking} (Iter.\ Comp.\ + Ord.) & \cmark & Ord. & Comp.\ ($K{=}6$) & 6.15M & $60.19 \pm 0.63$ & $23.27 \pm 0.34$ & $16.39 \pm 0.46$ & $42.07 \pm 0.62$ & $\mathbf{60.86 \pm 1.12}$ \\
 & Ref: Full SSR + Slot Regularizer (+Aux.\ loss) & \cmark & \cmark & \cmark\ ($K{=}6$) & 6.17M & $59.08 \pm 0.64$ & $23.01 \pm 0.51$ & $16.13 \pm 0.45$ & $39.52 \pm 0.75$ & $59.01 \pm 0.17$ \\
\midrule
\multirow{11}{*}{\textbf{ASM101}}
 & \texttt{000} Matched Global Base (512-D, multi-loss) & \xmark & \xmark & \xmark & 2.27M & $44.71 \pm 0.98$ & $24.63 \pm 0.22$ & $13.70 \pm 0.59$ & $26.22 \pm 0.70$ & $43.71 \pm 1.01$ \\
 & \texttt{100} C1-Only: Static Streams on Global & \cmark & \xmark & \xmark & 4.25M & $47.11 \pm 0.89$ & $47.90 \pm 1.17$ & $25.12 \pm 1.67$ & $29.29 \pm 0.44$ & $46.86 \pm 0.42$ \\
 & \texttt{010} C2-Only: Odd/Even Diff on Global & \xmark & \cmark & \xmark & 2.27M & $44.61 \pm 0.74$ & $24.28 \pm 0.82$ & $13.62 \pm 0.76$ & $26.59 \pm 0.44$ & $43.79 \pm 1.35$ \\
 & \texttt{001} C3-Only: Spatial Slots (Fwd Pool, No Diff) & \xmark & \xmark & \cmark\ ($K{=}6$) & 2.30M & $\mathbf{50.47 \pm 1.05}$ & $23.18 \pm 0.50$ & $14.10 \pm 0.28$ & $31.44 \pm 0.26$ & $48.48 \pm 0.46$ \\
 & \texttt{110} C1+C2: SSR w/o Spatial Slots & \cmark & \cmark & \xmark & 4.25M & $46.78 \pm 2.84$ & $47.85 \pm 1.05$ & $24.68 \pm 1.95$ & $29.63 \pm 0.93$ & $47.50 \pm 3.07$ \\
 & \texttt{101} C1+C3: SSR w/o Odd/Even Diff & \cmark & \xmark & \cmark\ ($K{=}6$) & 4.28M & $47.78 \pm 0.16$ & $48.20 \pm 0.39$ & $26.30 \pm 0.95$ & $30.51 \pm 0.50$ & $46.66 \pm 0.16$ \\
 & \texttt{011} C2+C3: SSR-Lite (w/o Static Streams) & \xmark & \cmark & \cmark\ ($K{=}6$) & 2.30M & $50.15 \pm 0.52$ & $23.20 \pm 0.86$ & $14.57 \pm 0.26$ & $30.64 \pm 1.20$ & $49.03 \pm 1.24$ \\
 & \textbf{\texttt{111} Full SSR (Ours: C1+C2+C3)} & \cmark & \cmark & \cmark\ \textbf{($K{=}6$)} & \textbf{4.28M} & $49.58 \pm 0.64$ & $47.48 \pm 0.93$ & $\mathbf{27.00 \pm 1.15}$ & $30.98 \pm 0.37$ & $49.90 \pm 1.32$ \\
\cmidrule(lr){2-11}
 & Ref: All-Token w/ C1+C2 (w/o Slot Bottleneck) & \cmark & \cmark & \xmark\ ($T{\times}P$) & 4.31M & $47.43 \pm 0.28$ & $47.75 \pm 0.30$ & $24.50 \pm 0.69$ & $30.08 \pm 0.75$ & $47.23 \pm 0.78$ \\
 & Ref: CompSlot+C1~\cite{qian2024rethinking} (Iter.\ Comp.\ + Ord.) & \cmark & Ord. & Comp.\ ($K{=}6$) & 4.26M & $49.95 \pm 0.64$ & $\mathbf{48.50 \pm 0.52}$ & $26.52 \pm 0.53$ & $\mathbf{31.63 \pm 0.66}$ & $48.98 \pm 1.12$ \\
 & Ref: Full SSR + Slot Regularizer (+Aux.\ loss) & \cmark & \cmark & \cmark\ ($K{=}6$) & 4.28M & $50.25 \pm 0.11$ & $47.93 \pm 0.67$ & $26.42 \pm 1.06$ & $31.33 \pm 0.12$ & $\mathbf{50.50 \pm 0.23}$ \\
\bottomrule
\end{tabular*}}
\vspace{-4pt}
\end{table*}

\begin{table*}[!t]
\centering
\caption{Paired bootstrap contrasts isolating conditional effects and interactions of C1, C2, and C3 across the $2^3$ development factorial (3 seeds, 3,000 draws, mean [95\% CI] percentage points; bold indicates $95\%$ CI excludes zero; balanced $2^3$ main effects on holdout test in \cref{tab:holdout_full}).}
\label{tab:main_contrasts}
{\fontsize{6.3pt}{7.3pt}\selectfont
\renewcommand{\arraystretch}{0.80}
\setlength{\tabcolsep}{0pt}
\begin{tabular*}{\textwidth}{@{\extracolsep{\fill}}llrrrr@{}}
\toprule
Dataset & Paired component contrast (3,000-draw paired bootstrap) & $\Delta$Verb@1 & $\Delta$CN-mAP & $\Delta$Noun@1 & $\Delta$Joint@1 \\
\midrule
\multirow{9}{*}{\textbf{SSv2}}
 & Effect of C1 (on Global, \texttt{100 - 000}) & $-1.07\;[-3.70,+1.59]$ & $-0.23\;[-1.70,+1.45]$ & $\mathbf{+16.35\;[+13.80,+18.98]}$ & $\mathbf{+9.77\;[+7.77,+11.88]}$ \\
 & Effect of C1 (given C2+C3, \texttt{111 - 011}) & $+0.22\;[-1.66,+2.22]$ & $\mathbf{-1.10\;[-1.91,-0.27]}$ & $\mathbf{+15.95\;[+13.54,+18.50]}$ & $\mathbf{+11.06\;[+9.10,+13.13]}$ \\
 & Effect of C2 (on Global, \texttt{010 - 000}) & $-2.18\;[-4.51,+0.11]$ & $\mathbf{-2.56\;[-3.56,-1.54]}$ & $-0.30\;[-1.18,+0.67]$ & $-0.59\;[-1.55,+0.33]$ \\
 & Effect of C2 (given C3, \texttt{011 - 001}) & $-1.00\;[-3.81,+1.78]$ & $\mathbf{-2.41\;[-3.53,-1.31]}$ & $+0.30\;[-0.67,+1.26]$ & $-0.22\;[-1.11,+0.67]$ \\
 & Effect of C2 (given C1+C3, \texttt{111 - 101}) & $-0.78\;[-3.26,+1.52]$ & $\mathbf{-3.28\;[-4.69,-1.94]}$ & $-0.96\;[-2.15,+0.18]$ & $-0.26\;[-1.63,+1.04]$ \\
 & Effect of C3 (on Global, \texttt{001 - 000}) & $+2.63\;[-0.22,+5.55]$ & $\mathbf{+5.87\;[+4.50,+7.23]}$ & $-0.41\;[-1.22,+0.44]$ & $-0.18\;[-1.04,+0.70]$ \\
 & Effect of C3 (given C2, \texttt{011 - 010}) & $\mathbf{+3.81\;[+1.33,+6.33]}$ & $\mathbf{+6.03\;[+4.77,+7.22]}$ & $+0.18\;[-0.74,+1.11]$ & $+0.18\;[-0.78,+1.11]$ \\
 & Effect of C3 (given C1+C2, \texttt{111 - 110}) & $\mathbf{+5.66\;[+2.74,+8.62]}$ & $\mathbf{+5.18\;[+3.09,+7.05]}$ & $-0.41\;[-1.66,+0.81]$ & $\mathbf{+2.00\;[+0.30,+3.66]}$ \\
 & Interaction $\mathrm{C2}{\times}\mathrm{C3}\mid\mathrm{C1}{=}1$: \texttt{(111-101)-(110-100)} & $+1.96\;[-1.81,+5.77]$ & $-0.70\;[-2.96,+1.62]$ & $-0.85\;[-2.40,+0.67]$ & $+0.85\;[-1.07,+2.77]$ \\
\midrule
\multirow{9}{*}{\textbf{ASM101}}
 & Effect of C1 (on Global, \texttt{100 - 000}) & $+2.40\;[-0.30,+5.09]$ & $\mathbf{+3.07\;[+1.99,+4.16]}$ & $\mathbf{+23.28\;[+19.01,+27.69]}$ & $\mathbf{+11.43\;[+7.93,+15.04]}$ \\
 & Effect of C1 (given C2+C3, \texttt{111 - 011}) & $-0.57\;[-2.32,+1.30]$ & $+0.35\;[-0.95,+1.77]$ & $\mathbf{+24.28\;[+19.54,+29.02]}$ & $\mathbf{+12.43\;[+8.83,+16.02]}$ \\
 & Effect of C2 (on Global, \texttt{010 - 000}) & $-0.10\;[-2.25,+2.02]$ & $+0.36\;[-0.45,+1.18]$ & $-0.35\;[-1.65,+0.97]$ & $-0.07\;[-1.42,+1.35]$ \\
 & Effect of C2 (given C3, \texttt{011 - 001}) & $-0.32\;[-2.67,+2.15]$ & $-0.80\;[-2.22,+0.45]$ & $+0.02\;[-1.40,+1.45]$ & $+0.47\;[-0.87,+1.87]$ \\
 & Effect of C2 (given C1+C3, \texttt{111 - 101}; LP $\mathbf{+3.24}$) & $+1.80\;[-0.37,+3.97]$ & $+0.48\;[-0.36,+1.34]$ & $-0.72\;[-2.35,+0.87]$ & $+0.70\;[-1.05,+2.32]$ \\
 & Effect of C3 (on Global, \texttt{001 - 000}) & $\mathbf{+5.76\;[+3.14,+8.38]}$ & $\mathbf{+5.21\;[+4.03,+6.42]}$ & $\mathbf{-1.45\;[-2.84,-0.07]}$ & $+0.40\;[-1.05,+1.87]$ \\
 & Effect of C3 (given C2, \texttt{011 - 010}) & $\mathbf{+5.54\;[+2.87,+8.13]}$ & $\mathbf{+4.05\;[+2.89,+5.15]}$ & $-1.07\;[-2.82,+0.60]$ & $+0.95\;[-0.57,+2.52]$ \\
 & Effect of C3 (given C1+C2, \texttt{111 - 110}) & $+2.79\;[-1.05,+6.84]$ & $\mathbf{+1.35\;[+0.31,+2.37]}$ & $-0.37\;[-2.40,+1.70]$ & $\mathbf{+2.32\;[+0.07,+4.49]}$ \\
 & Interaction $\mathrm{C2}{\times}\mathrm{C3}\mid\mathrm{C1}{=}1$: \texttt{(111-101)-(110-100)} & $+2.12\;[-1.45,+6.11]$ & $+0.13\;[-0.79,+1.14]$ & $-0.67\;[-2.94,+1.72]$ & $+1.15\;[-1.42,+3.57]$ \\
\bottomrule
\end{tabular*}}
\vspace{-4pt}
\end{table*}

\subsection{Comparison against representative baselines}
\label{sec:rep_baselines}
\Cref{tab:rep_baselines,fig:method_advantage} compare SSR variants against slot-free, all-token, competitive-slot, and ported baselines strictly within matched protocols (\cref{tab:holdout_full,tab:t8_unpooled,tab:shared,tab:legacy}; slot overlays in \cref{fig:rgb_trajectories}). Token-JEPA-Style and C2C-Style denote ports on the shared $T{=}4, 8{\times}8$ cache rather than end-to-end $T{=}16$ models.

\paragraph{Holdout test and single-vector suites on SSv2 and Assembly101 (Panels~A1--A2)}
On the quarantined holdout test split under a unified 40-epoch protocol (Panel~A1; full 12-arm CIs in \cref{tab:holdout_full}), adding spatial slots alone (\texttt{001 - 000}) lifts CN-mAP by $+6.22$ pt on SSv2 ($33.85\%\to 40.07\%$, CI $[+5.30, +7.14]$) and $+1.75$ pt on Assembly101 ($26.95\%\to 28.70\%$, $[+1.15, +2.37]$), while raising SSv2 Verb@1 by $+3.52$ and Verb LP by $+3.96$ pt. Parameter-matched competitive slots (\texttt{CompSlot-Ord}~\cite{qian2024rethinking}) also beat \texttt{000} by $+4.80$ / $+2.04$ CN-mAP; single-pass \texttt{001} and \texttt{101} edge \texttt{CompSlot-Ord} and \texttt{CompSlot+C1} on SSv2 CN-mAP by $+1.42$ ($[+0.38, +2.51]$) and $+1.71$ pt ($[+0.63, +2.75]$), whereas on Assembly101 \texttt{CompSlot+C1} attains higher Joint@1 ($7.72\%$ vs.\ $7.19\%$) while Full SSR (\texttt{111}) attains higher Verb LP ($44.74\%$ vs.\ $42.57\%$, $\Delta{=}{+}2.17$ $[+0.23, +4.03]$) and CN-mAP ($31.24\%$ vs.\ $30.24\%$, $\Delta{=}{+}1.01$ $[+0.08, +2.10]$). Vs.\ All-Token w/ C1+C2, \texttt{111} gains $+5.75$ Verb@1 ($[+3.43, +8.23]$) and $+5.01$ CN-mAP ($[+3.28, +6.93]$) on SSv2 test, with Assembly101 CIs spanning zero ($+0.89$ Verb@1, $+0.28$ CN-mAP). In Panel~A2, odd differencing lifts \texttt{SSR-Lite} over symmetric slots ($42.61\%\to 55.32\%$ SSv2 Verb@1; $35.61\%\to 41.89\%$ ASM101), and on quarantined shared-$z$ SSv2, \texttt{SSR-Lite} ($54.71\%$ Verb@1, $36.70\%$ CN-mAP; $55.30\%$ at 160 ep) and \texttt{CompSlot-Ord} ($55.09\%$, $37.63\%$) exceed 2-layer \texttt{All-Token} ($49.42\%$, $33.86\%$).

\begin{figure*}[!t]
\centering
\includegraphics[width=0.76\textwidth]{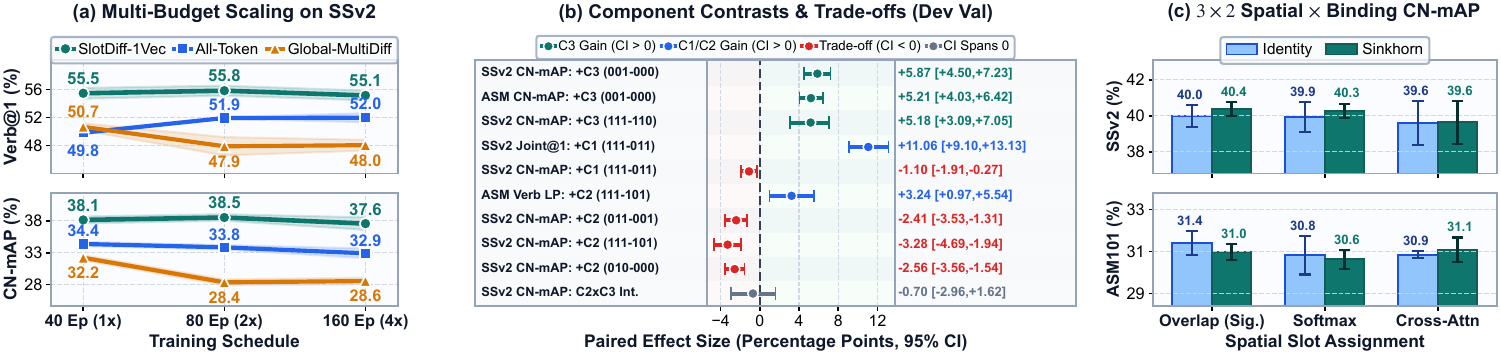}\vspace{-5pt}
\caption{\textbf{Multi-budget scaling curves, development $2^3$ contrasts, and $3\times 2$ spatial$\times$binding controls.} \textbf{(a)} SSv2 scaling across 40-, 80-, and 160-epoch schedules for Verb Top-1 and CN-mAP (3 seeds, sample SD, \cref{tab:budgetcontrols}). \textbf{(b)} Paired $3{,}000$-draw bootstrap $95\%$ CIs on development splits (\cref{tab:main_contrasts}), showing positive C3/C1/C2 task gains alongside negative SSv2 CN-mAP trade-offs of C1 ($-1.10$ pt) and C2 ($-3.28$ pt). \textbf{(c)} $3\times 2$ spatial assignment $\times$ temporal binding CN-mAP controls (\cref{tab:val_spatial_arms}).}
\label{fig:validation_summary}
\vspace{-6pt}
\end{figure*}

\paragraph{Egocentric, Sth-com, and cross-backbone transfer (Panels~B--C)}
On the EK100 unseen-verb split, \texttt{SSR-Lite} reaches $55.08\%$ Unseen LP ($27.66\%$ Full mAP), improving over No-Slot ($+3.46$ pt), C2C-Style ($+3.60$ pt, which edges R@1 at $34.40\%$ vs.\ $34.10\%$), and Token-JEPA-Style ($+6.05$ pt), and reaches $42.90\%$ Verb@1 ($44.01\%$ LP) on Assembly101 zero-shot ego transfer (vs.\ $39.11\%$ equal-param No-Slot and $34.72\%$ C2C-Style); under the separate 18-epoch kitchen-disjoint 3-stream cached protocol, Full SSR reaches $71.82\pm 0.52\%$ Verb LP / $58.09\pm 0.49\%$ CN-mAP on EK100. On Closed-World Sth-com (\cref{tab:legacy}), \texttt{SSR-Static} reaches $43.11\%$ CW-Val HM ($24.96$ AUC; $45.56\%$ on the full unquarantined split), exceeding frozen-token No-Slot+Stat ($40.99\%$) and JEPA+Stat ($38.21\%$). On VideoMAE-Base and CLIP-ViT-B/16 (Panel~C), single-vector \texttt{SSR-Lite} lifts test Full mAP from $16.72\%$ to $33.92\%$ and from $9.24\%$ to $18.20\%$, while multi-stream \texttt{111} reaches $35.42\%$ and $24.28\%$ dev-val Verb@1 ($17.79\%$ and $8.46\%$ CN-mAP).

\section{Ablation studies and mechanism diagnostics}
\label{sec:ablations}

We next examine how individual mechanisms shape retrieval and classification across five controlled studies covering the $2^3$ factorial, spatial/temporal operators, training budgets, cross-branch probes and stop-gradient routing, and compute efficiency (\cref{app:controls,app:validation,app:single_vec}).

\subsection{Factorial \texorpdfstring{$2^3$}{2x2x2} ablation of C1, C2, and C3}
\label{sec:deconfounded_readout}
Under a shared 40-epoch schedule ($512$-D $z_b$ with SupCon), \cref{tab:main_readout,tab:main_contrasts} (extended arms in \cref{tab:val_behavior_arms,tab:val_behavior_contrasts}) evaluate the 8-arm $2^3$ $\mathrm{C1}{\times}\mathrm{C2}{\times}\mathrm{C3}$ factorial (\texttt{000}--\texttt{111}):

\par\smallskip\noindent\textbf{(1) C3 spatial slots drive cross-noun retrieval on SSv2 and complement C1/C2 on Assembly101.}
Adding C3 spatial slots alone to the global base (\texttt{001 - 000}) raises validation CN-mAP by $+5.87$ pt ($38.01\%\to 43.88\%$, CI $[+4.50, +7.23]$) on SSv2 and by $+5.21$ pt ($26.22\%\to 31.44\%$, $[+4.03, +6.42]$; $+5.76$ Verb@1) on Assembly101. On holdout test (\cref{tab:holdout_full}), all four C3 conditional contrasts are positive on SSv2 ($+5.54$ to $+8.52$ pt, $\mathrm{ME}(\mathrm{C3}){=}{+}6.86$), whereas on object-heavy Assembly101 C3 dips atop C1 without C2 (\texttt{101 - 100}: $-0.87$ $[-1.39, -0.34]$) before recovering under C1+C2 (\texttt{111 - 110}: $+0.75$; $\mathrm{ME}(\mathrm{C3}){=}{+}0.89$ alongside $\mathrm{ME}(\mathrm{C1}){=}{+}2.31$); validation \texttt{011 - 010} ($+6.03$ / $+4.05$), \texttt{111 - 110} ($+5.18$ / $+1.35$), and \texttt{CompSlot+C1} ($42.07\%$ / $31.63\%$) follow the same pattern.

\par\smallskip\noindent\textbf{(2) C1 static branches trade modest SSv2 retrieval loss for noun, joint, and multi-object retrieval.}
Adding C1 atop C2+C3 (\texttt{111 - 011}) raises validation Noun@1 by $+15.95$ / $+24.28$ pt and Joint@1 by $+11.06$ / $+12.43$ pt on SSv2 / Assembly101 ($+8.36$ / $+6.81$ Joint@1 on holdout test). On single-object SSv2, multi-task supervision slightly lowers CN-mAP ($-1.10$ pt val, $[-1.91, -0.27]$; $-0.85$ pt test, $[-1.36, -0.31]$) relative to verb-focused \texttt{011}, whereas on multi-part Assembly101 offloading strong object shortcuts lifts holdout CN-mAP by $+2.16$ pt ($+0.35$ val).

\par\smallskip\noindent\textbf{(3) C2 directional differencing trades $T{=}4$ SSv2 deformation cues for Assembly101 probing and reversal.}
Adding C2 reduces SSv2 validation CN-mAP on global pooling (\texttt{010 - 000}: $-2.56$ pt, $[-3.56, -1.54]$), unsplit slots (\texttt{011 - 001}: $-2.41$ pt, $[-3.53, -1.31]$), and C1+C3 slots (\texttt{111 - 101}: $-3.28$ pt, $[-4.69, -1.94]$; interaction $-0.70$ $[-2.96, +1.62]$), as strict $T{=}4$ antisymmetry compresses non-reversible contact/deformation verbs (narrowing on holdout test \texttt{111 - 101} to $-1.02$ pt $[-2.28, +0.21]$). Conversely, on Assembly101 \texttt{111 - 101} raises validation Verb LP by $+3.24$ pt ($46.66\%\to 49.90\%$, $[+0.97, +5.54]$) and holdout Verb@1 ($+2.54$), Verb LP ($+4.54$), CN-mAP ($+1.98$), and Joint@1 ($+2.06$, \cref{tab:holdout_full}), while enabling cached-token reversal (\cref{tab:reversal}). Heuristic slot regularizers lower SSv2 CN-mAP by $-0.85$ pt, so \texttt{111} uses unregularized slots.

\subsection{Spatial assignment and temporal operators}
We decompose the slot readout along two axes: (1) a $3\times 2$ validation factorial crossing spatial assignment (Softmax vs.\ Overlap sigmoid vs.\ Query attention) with cross-frame alignment (identity vs.\ Sinkhorn) under a locked temporal suffix (\cref{fig:validation_summary}(c); \cref{tab:val_spatial_arms,tab:val_spatial_contrasts}); and (2) the 12-row single-vector suite in \cref{app:single_vec} (\cref{tab:reversal,tab:factorial}), crossing spatial grouping (No-Slot, SlotDiff-Id-1Vec, SlotDiff-1Vec) with Symmetric $\frac{1}{2}(\tilde{s}_{t+1}+s_t)$, Ordered Concat $[s_t;\tilde{s}_{t+1}]$, and Odd Difference $\tilde{s}_{t+1}-s_t$.

\paragraph{Spatial slots $\times$ odd-symmetric differencing on zero-shot reversal}
Under cached-token reversal $X^{\mathrm{rev}}_{1:T}=(X_T,\dots,X_1)$ without re-encoding RGB frames (reversible SSv2 clips scored against 65 forward verb prototypes, \cref{tab:reversal}), any odd-difference readout obeys $\cos(z(X^{\mathrm{rev}}), -z(X)) = 1$, yet No-Slot/Odd reaches $17.53\%$ Top-1 and Global-MultiDiff reaches $11.55\%$, whereas pairing learned slots with odd differencing reaches $32.83\%$ (SlotDiff-Id-1Vec) and $29.99\%$ (SlotDiff-1Vec, vs.\ $14.79\%$--$14.99\%$ under symmetric slot averaging and $9.32\%$ Pure No-Slot). Reversing raw RGB frames before InternVideo2-1B encoding (\cref{tab:rgb_reversal}) alters backbone tokens ($\cos(X_{\mathrm{rgb\text{-}rev}}, X_{\mathrm{fwd}}){=}0.412$ vs.\ $\cos(X_{\mathrm{rgb\text{-}rev}}, X_{\mathrm{tok\text{-}rev}}){=}0.638$); under raw-RGB reversal, \texttt{111} lowers unchanged top-1 verb predictions from $23.67\%$ (\texttt{000}) and $26.83\%$ (\texttt{101}) to $16.33\%$ and maintains positive sign flip ($\cos{=}{+}0.206\pm 0.025$ vs.\ $-0.558$ and $-0.520$).

\paragraph{Implicit shared-query alignment vs.\ explicit Sinkhorn and fixed spatial pooling}
In the $3\times 2$ factorial (\cref{fig:validation_summary}(c), \cref{tab:val_spatial_arms}), Softmax, Overlap, and Query slots span $39.61\%$--$40.37\%$ CN-mAP on SSv2 and $30.63\%$--$31.41\%$ on Assembly101 (holdout \texttt{111 - Softmax-Id}: $+0.01$ / $-0.21$, \cref{tab:holdout_full}). Sinkhorn vs.\ identity CIs span zero on SSv2 and differ by $-0.43$ pt on Assembly101 ($[-0.80, -0.07]$; \cref{tab:val_spatial_contrasts}), indicating that explicit Sinkhorn matching gives no consistent gain over identity indexing at $T{=}4$ and gains come from learned spatial slots. Fixed $K{=}6$ partitions (\cref{tab:c3_pooling_controls}) drop CN-mAP by $-5.60$ / $-2.99$ ($3{\times}2$ \texttt{grid6\_identity}) and $-8.35$ / $-3.60$ pt (\texttt{rand6\_identity}).

\paragraph{Slot-count capacity ($K$)}
We set $K{=}6$ matching the 6-query baselines (\texttt{MultiQuery-AttnPool}, \texttt{CompSlot}). Across $K \in \{2, 4, 6, 8, 12\}$ (\cref{tab:val_slot_count}), every $K \ge 2$ beats $K{=}1$ (\texttt{110}) by $+5.03$ to $+5.34$ SSv2 CN-mAP and $+1.35$ to $+1.88$ Assembly101 CN-mAP; $K{=}4$ / $K{=}2$ reach slightly higher point estimates on several metrics, $K{=}6 - \text{All-Token}$ CIs span zero on SSv2 Verb@1 and ASM101 CN-mAP, and internal adjacent contrasts ($K{=}6{-}4$, $K{=}6{-}8$) span zero.

\subsection{Training horizon and learning-rate scaling}
To test sensitivity to schedule length and learning rate, we evaluate Global-MultiDiff ($6.38\text{M}$ / $5.13\text{M}$), All-Token ($7.00\text{M}$ / $5.74\text{M}$), and SlotDiff-1Vec ($5.15\text{M}$ / $3.89\text{M}$) across $40$, $80$, and $160$ epochs and $\mathrm{lr}\in\{10^{-4}, 3{\times}10^{-4}, 10^{-3}\}$ (\cref{fig:validation_summary}(a); \cref{tab:budgetcontrols,tab:budgetintervals,tab:valbudget}). Across all horizons on SSv2, SlotDiff-1Vec ($55.14\%$--$55.82\%$ Verb@1, $37.56\%$--$38.52\%$ CN-mAP) beats All-Token ($49.81\%$--$51.96\%$; $32.90\%$--$34.37\%$) and Global-MultiDiff ($47.88\%$--$50.66\%$; $28.35\%$--$32.21\%$) with positive paired $95\%$ CIs (\cref{tab:budgetintervals}), including clean 160-ep SSv2 ($55.30\%$ / $37.47\%$ vs.\ $51.51\%$ / $31.68\%$). On Assembly101, SlotDiff-1Vec beats All-Token at every horizon ($27.46\%$ vs.\ $25.15\%$ CN-mAP at 160 ep) and leads at 40/80 ep, while at $160$ ep ($\mathrm{lr}{=}10^{-3}$) Global-MultiDiff reaches $42.33\pm 2.00\%$ Verb@1 and $27.89\pm 1.60\%$ CN-mAP vs.\ $41.46\pm 0.76\%$ and $27.46\pm 0.39\%$ (\cref{tab:valbudget}).

\begin{table}[t]
\centering
\caption{Cached-head training and inference costs for the 40-epoch validation suite on an RTX 4060 GPU (3 seeds, sample SD; batch 128 train / 32 CUDA-synchronized eval on resident cached tokens, excluding frozen-backbone extraction; $z_b$-only vs.\ 3-stream latency).}
\label{tab:head_costs}
{\fontsize{6.3pt}{7.4pt}\selectfont
\renewcommand{\arraystretch}{0.86}
\setlength{\tabcolsep}{0pt}
\begin{tabular*}{\columnwidth}{@{\extracolsep{\fill}}lrrrr@{}}
\toprule
Dataset / Readout variant & Params & Train (s) & Peak (GiB) & Infer (ms) \\
\midrule
SSv2: \texttt{110} SSR w/o Slots & 6.14M & $21.99{\pm}0.20$ & 4.20 & 0.11 / 0.17 \\
SSv2: \texttt{011} SSR-Lite ($z_b$ only) & 3.56M & $34.42{\pm}0.38$ & 4.28 & 0.19 / --- \\
SSv2: All-Token w/ C1+C2 & 6.19M & $57.39{\pm}0.94$ & 6.23 & 0.28 / 0.35 \\
\textbf{SSv2: \texttt{111} Full SSR (Ours)} & 6.17M & $45.61{\pm}1.48$ & 4.39 & 0.19 / 0.26 \\
\midrule
ASM101: \texttt{110} SSR w/o Slots & 4.25M & $27.74{\pm}0.40$ & 5.63 & 0.11 / 0.17 \\
ASM101: \texttt{011} SSR-Lite ($z_b$ only) & 2.30M & $48.10{\pm}0.42$ & 5.69 & 0.19 / --- \\
ASM101: All-Token w/ C1+C2 & 4.31M & $82.05{\pm}0.07$ & 7.67 & 0.28 / 0.35 \\
\textbf{ASM101: \texttt{111} Full SSR (Ours)} & 4.28M & $64.84{\pm}0.21$ & 5.81 & 0.19 / 0.26 \\
\bottomrule
\end{tabular*}}
\vspace{-4pt}
\end{table}

\subsection{Static routing and auxiliary target controls}
Full SSR uses detached raw-token projections with global static pooling for $z_o, z_c$ (\cref{sec:method}). We test complementary slot-mask weighting $(1-w_{t,k}^{\mathrm{tr}})\odot A_{t,k}$, auxiliary static-displacement targets (\cref{tab:val_routing_arms,tab:val_routing_contrasts}), and $(z_b, z_o, z_c)\times(\text{Verb}, \text{Noun})$ linear probes with $\operatorname{sg}$ toggles (\cref{tab:probe_matrix,tab:sg_ablation}):
\begin{itemize}[leftmargin=11pt,itemsep=1pt,topsep=2pt]
    \item \textbf{Static slot-mask weighting and auxiliary targets:} Static slot-mask vs.\ global static pooling (\cref{tab:val_routing_contrasts}) spans zero ($\Delta\text{CN-mAP} = -0.05$ $[-0.11, +0.01]$ SSv2; $-0.04$ $[-0.45, +0.36]$ ASM101), and true static-displacement targets give no gain over State/Shuffled controls ($\Delta\text{Verb@1} = +0.67$ $[-0.70, +2.11]$, $-0.15$ $[-1.41, +1.15]$ SSv2; $-0.64$ CN-mAP ASM101).
    \item \textbf{Within-model branch decodability vs.\ stop-gradient ($\operatorname{sg}$) toggle:} Across $\mathrm{C1}{=}1$ models (\cref{tab:probe_matrix}), verbs decode more linearly from $z_b$ than $z_o$ (\texttt{111} test $\Delta\text{Verb LP}(z_b{-}z_o) = +42.91$ / $+25.14$ pt) while nouns decode more linearly from $z_o$ ($\Delta\text{Noun LP}(z_o{-}z_b) = +13.52$ / $+17.51$ pt), reflecting branch supervision. Toggling $\operatorname{sg}[\cdot]$ in \cref{eq:compat_heads} (\cref{tab:probe_matrix,tab:sg_ablation}) isolates detachment: \texttt{sg\_off\_noun} spans zero, whereas \texttt{sg\_off\_both} leaks verb gradients into $z_o$ ($+10.95$ / $+5.46$ \texttt{Verb LP($z_o$)}) and drops SSv2 Noun@1 ($-2.70$), Joint@1 ($-2.15$), Noun LP($z_o$) ($-1.78$), and CN-mAP ($-0.97$).
\end{itemize}

\subsection{Compute efficiency and boundary conditions}
\paragraph{Compute efficiency}
\Cref{tab:head_costs} reports 40-epoch cached-head runtime, resident-cache peak memory, and synchronized latency excluding backbone extraction (\cref{tab:budgetcost,tab:cost,tab:t8_unpooled}). Slot-free \texttt{110} is fastest ($21.99\text{s}$, $0.11/0.17\text{ ms}$) and 2-layer \texttt{All-Token} has lower batch-32 single-vector latency ($0.086\text{ ms}$ vs.\ $0.264\text{ ms}$ for \texttt{SlotDiff-1Vec}, \cref{tab:cost}); relative to matched multi-stream \texttt{All-Token w/ C1+C2}, Full SSR saves $1.84\text{ GiB}$ and $20.5\%$ training time on SSv2 ($45.61\text{s}$ vs.\ $57.39\text{s}$) and $1.86\text{ GiB}$ and $21.0\%$ on Assembly101 ($64.84\text{s}$ vs.\ $82.05\text{s}$; $0.19/0.26\text{ ms}$ vs.\ $0.28/0.35\text{ ms}$).

\paragraph{Limitations and boundary conditions}
\textbf{(1) Supervised readout scope:} SSR requires verb/noun labels and is not evaluated on unsupervised object discovery.
\textbf{(2) Fine-grained assembly reversal:} Assembly101 24-way cached-token reversal remains near $6.68\%$--$7.07\%$ (odd slots; symmetric $17.72\%$--$19.24\%$, $4.17\%$ chance; \cref{tab:reversal}), and stays at $4.19\pm 1.80\%$ on unpooled $16{\times}16$ tokens ($42.68\pm 1.13\%$ Verb@1 vs.\ $37.76\pm 0.89\%$ No-Slot), which may partly reflect asymmetric assembly labels.
\textbf{(3) Comparison with end-to-end references:} On Closed-World Sth-com, frozen-token \textbf{SSR-Static} ($43.11\%$ quarantined / $45.56\%$ full CW-Val HM, \cref{tab:legacy}) exceeds frozen-token baselines ($38.21\%$--$40.99\%$) while trailing end-to-end RCORE ($46.10\%$~\cite{rcore2025}, enhance, closed-world test-tuned).

\section{Conclusion}
\label{sec:conclusion}

We studied how downstream readout structure shapes cross-object behavior recognition on frozen video tokens via Structured Slot Readouts. Complete $2^3$ factorials yield a clear selection guide: lightweight C3-only spatial slots (\texttt{001}, where zero-cost identity indexing matches Sinkhorn) suffice for pure cross-noun verb retrieval, \textbf{SSR-Static} calibrates closed-world pairs, and \textbf{Full SSR} (\texttt{111}, adding detached static streams C1 and antisymmetric transitions C2) serves joint verb--noun recognition, zero-shot reversal, and object-cluttered assembly scenes. Across four benchmarks and three frozen backbones, SSR outperforms slot-free, ported, and all-token baselines (saving $20.5\%$--$68\%$ cached-head training time and up to $2.6{\times}$ memory vs.\ multi-stream all-token attention) while surpassing matched competitive slots on SSv2 retrieval and Full SSR Assembly101 probing.

{
    \small
    \bibliographystyle{ieeenat_fullname}
    \bibliography{main}
}

\clearpage
\onecolumn
\normalsize
\iftoggle{cvprfinal}{}{\nolinenumbers}
\appendix
\renewcommand{\topfraction}{0.95}
\renewcommand{\bottomfraction}{0.95}
\renewcommand{\textfraction}{0.05}
\renewcommand{\floatpagefraction}{0.85}
\setcounter{topnumber}{5}
\setcounter{bottomnumber}{5}
\setcounter{totalnumber}{10}
\setlength{\abovecaptionskip}{3pt}
\setlength{\belowcaptionskip}{2pt}
\setlength{\textfloatsep}{6pt plus 2pt minus 2pt}
\setlength{\floatsep}{5pt plus 2pt minus 1pt}
\setlength{\intextsep}{6pt plus 2pt minus 2pt}
\makeatletter
\setlength{\@fptop}{0pt}
\setlength{\@fpsep}{8pt plus 2pt minus 2pt}
\setlength{\@fpbot}{0pt plus 1fil}
\makeatother
\section*{Appendix}

\section{Overview of appendix}
This appendix provides the provenance and duplicate-quarantine audit, extended compute and multi-budget controls, complete holdout and development mechanism ablation tables, single-vector slot baselines, and implementation details supporting the main paper:
\begin{itemize}[leftmargin=12pt,itemsep=2pt,topsep=3pt]
    \item \textbf{\Cref{app:controls} (Provenance audit, compute budget, and multi-budget controls, \cref{tab:provenance_audit,tab:budgetcost,tab:budgetcontrols,tab:budgetintervals,tab:budgetcurves,tab:valbudget}):} Pre- and post-quarantine clip counts across benchmarks, verification of 40-epoch logs and \texttt{float64} AP tie handling, head parameter counts, GPU memory, and latency, and $40/80/160$-epoch scaling matrices.
    \item \textbf{\Cref{app:validation} (Holdout test and mechanism ablation suite, \cref{tab:holdout_full,tab:t8_unpooled,tab:probe_matrix,tab:val_behavior_arms,tab:val_behavior_contrasts,tab:val_routing_arms,tab:val_routing_contrasts,tab:val_spatial_arms,tab:val_spatial_contrasts,tab:val_slot_count,tab:c3_pooling_controls,tab:sg_ablation,tab:rgb_reversal}):} Complete 12-arm holdout test suite and paired CIs, $3{\times}2$ branch $\times$ task linear probe matrix and causal stop-gradient contrasts, 8-arm $2^3$ validation factorial, static-mask routing and forward-target controls, $3{\times}2$ spatial $\times$ binding factorial, slot-count $K \in \{2, 4, 6, 8, 12\}$ sensitivity, fixed spatial partitions, and raw-RGB temporal reversal.
    \item \textbf{\Cref{app:single_vec} (Single-vector slot baselines and Sth-com protocols, \cref{tab:shared,tab:paired,tab:legacy,tab:reversal,tab:factorial,tab:cost}):} Pre- and post-quarantine single-vector shared-$z$ baselines, 12-row spatial $\times$ temporal operator factorial, cached-token zero-shot reversal diagnostics, and quarantined 77.5K / full 79.5K Sth-com Closed-World / Open-World calibration protocols.
    \item \textbf{\Cref{app:hyperparams} (Implementation hyperparameters and reproducibility details):} Exact per-backbone patch geometry, loss weights, checkpoint selection, ridge probe, and bootstrap settings across all suites.
\end{itemize}

\section{Provenance audit, compute budget, and control matrices}
\label{app:controls}
\Cref{tab:provenance_audit} summarizes the split manifests, perceptual-hash duplicate audits, 40-epoch training-log checks, and \texttt{float64} AP tie-handling checks across all benchmarks. To test sensitivity to parameter count, epoch horizon, and learning rate, we also evaluate single-vector and multi-stream models across $40, 80, 160$ epochs and $\mathrm{lr} \in \{10^{-4}, 3{\times}10^{-4}, 10^{-3}\}$:
\begin{itemize}[leftmargin=12pt,itemsep=1pt,topsep=2pt]
    \item \textbf{Compute and memory efficiency (\cref{tab:head_costs,tab:budgetcost,tab:cost}):} Across all three training horizons in \cref{tab:budgetcost}, single-vector SSR-Lite / SlotDiff-1Vec ($5.15$M trainable parameters on SSv2, $3.89$M on Assembly101) uses fewer trainable parameters than Global-MultiDiff ($6.38$M / $5.13$M) and All-Token ($7.00$M / $5.74$M) with $5.27$--$7.06$ GiB resident-cache GPU memory and $0.25$--$0.27$ ms/clip batch-32 latency (vs.\ $0.084$--$0.086$ ms/clip for 2-layer All-Token in \cref{tab:cost} due to gated slot + 4-step Sinkhorn overhead), while multi-stream Full SSR (\cref{tab:head_costs}) uses $6.17$M / $4.28$M parameters and saves $20.5\%$--$21.0\%$ cached-head training time and $1.84$--$1.86$ GiB GPU memory relative to matched multi-stream All-Token w/ C1+C2 (slot-free \texttt{110} is fastest at $21.99$s / $0.11$ ms).
    \item \textbf{Scaling across epoch budgets and learning rates (\cref{tab:budgetcontrols,tab:budgetintervals,tab:budgetcurves,tab:valbudget}):} On SSv2, SlotDiff-1Vec leads Global-MultiDiff and All-Token at $40$, $80$, and $160$ epochs with positive $5{,}000$-draw paired bootstrap $95\%$ CIs (\cref{tab:budgetintervals}). On Assembly101, SlotDiff-1Vec beats All-Token at all three budgets and leads at $40$ and $80$ epochs, while Global-MultiDiff matches or slightly exceeds SlotDiff-1Vec at $160$ epochs ($\mathrm{lr}{=}10^{-3}$, \cref{tab:valbudget}).
\end{itemize}

\begin{table}[!htbp]
\centering
\caption{\textbf{Dataset provenance, duplicate-quarantine audit, and training-log verification summary.}}
\label{tab:provenance_audit}
{\fontsize{6.6pt}{7.6pt}\selectfont
\setlength{\tabcolsep}{3.5pt}
\renewcommand{\arraystretch}{0.94}
\begin{tabular*}{\textwidth}{@{\extracolsep{\fill}}llp{9.4cm}@{}}
\toprule
\textbf{Benchmark / Audit Item} & \textbf{Verified Count / Budget} & \textbf{Audit Finding \& Handling in Manuscript} \\
\midrule
SSv2 Unseen-Comp (Initial Archive) & $6{,}175$ clips ($3{,}642$ / $917$ / $1{,}616$) & Constructed from official 20BN-SSv2~\cite{goyal2017something} (\texttt{train/validation.json}): zero-object-overlap $65$-verb subset (\texttt{iv2\_ssv2\_6k.npz}); RGB hashing flagged $121$ duplicates in $56$ components ($14$ cross-split: $13$ fit/val, $1$ fit/test \texttt{9946}; archived $51$-verb port split in \cref{tab:factorial}: $4{,}471$ / $1{,}464$). \\
SSv2 Unseen-Comp (Quarantined v3) & $6{,}054$ clips ($3{,}570$ / $901$ / $1{,}583$) & Quarantines all $121$ duplicate clips ($-72 / -16 / -33$; $901/901$ val and $1{,}583/1{,}583$ test valid CN-mAP queries). Used for \textbf{all} multi-stream runs (\cref{tab:rep_baselines} Panel~A1, \cref{tab:main_readout,tab:holdout_full,tab:probe_matrix,tab:t8_unpooled}) and clean single-vector runs (\cref{tab:shared}). \\
Assembly101 Multi-View Subset & $8{,}864$ static + $2{,}271$ ego & From official \texttt{assembly101-annotations}~\cite{sener2022assembly101} across $12$ shared 5-camera sequences ($24$ verbs, $53$ objects; 4 static + 1 HMC view for cross-view zero-shot ego transfer); static clips grouped by 4-view segment into $5{,}312$ \texttt{fit} ($1{,}328$), $1{,}336$ \texttt{val} ($334$; $1{,}292$ CN-mAP queries), and $2{,}216$ \texttt{test} ($554$; $2{,}200$ CN-mAP queries). \\
EPIC-KITCHENS-100 (Unseen-Verb) & $40{,}505$ / $22{,}392$ / $4{,}174$ & From official \texttt{epic-kitchens-100-annotations}~\cite{damen2022rescaling} (\texttt{EPIC\_100\_retrieval\_train}): $50$ seen verbs ($34{,}000$ train / $6{,}505$ seen eval), $13$ held-aside verbs, and $16$ unseen test verbs (\cref{tab:rep_baselines} Panel~B); separate 18-ep 3-stream cached EK100 splits kitchen IDs $2{:}1{:}1$. \\
Sth-com Quarantined / Full & $77{,}492$ / $79{,}465$ clips & Official Sth-com split from \texttt{ZSCAR\_C2C} / \texttt{RCORE}~\cite{li2022c2c,rcore2025} ($38{,}034 / 18{,}774 / 22{,}657$ full; quarantined $37{,}028 / 18{,}316 / 22{,}148$ removes all $1{,}973$ clips in $348$ cross-split duplicate groups); both re-run with saved per-clip logits and $3{,}000$-draw CIs (\cref{tab:legacy}). \\
Multi-Stream Epoch Verification & $40$ epochs ($120/120$ runs) & Direct inspection of \texttt{history.json} and \texttt{complete.json} across \texttt{behavior\_readout}, \texttt{c1c2\_factorial}, \texttt{spatial\_binding}, and \texttt{comp\_slot} confirms $40$-epoch training ($18$ on cached EK100). \\
Shared-$z$ AP Audit Resolution & $\max|\Delta\text{mAP}| = 0.0021$ pt & Recomputing $26$ runs in \texttt{float64} showed $\le 4.6{\times}10^{-5}$ pt difference on $24/26$ runs and $0.0021$ pt from a 2-clip cosine tie on $2/26$ runs ($0.00$ pt effect at 2 decimal places). \\
\bottomrule
\end{tabular*}}
\end{table}

\begin{table}[!htbp]
\centering
\caption{\textbf{Measured Cached-Input Compute and Memory Costs Across Multi-Budget Shared-$z$ Controls (40 / 80 / 160 Epochs).} Trainable and stored parameters (in millions) exclude the frozen video backbone; stored parameters include frozen legacy heads in SlotDiff-1Vec. Training wall-clock time (seconds, mean $\pm$ SD over 3 seeds) excludes hyperparameter search and linear probes; peak allocated GPU memory (GiB) includes the resident token cache.}
\label{tab:budgetcost}
{\fontsize{6.4pt}{7.6pt}\selectfont
\setlength{\tabcolsep}{0pt}
\renewcommand{\arraystretch}{0.88}
\begin{tabular*}{\textwidth}{@{\extracolsep{\fill}}ll l rrrrr@{}}
\toprule
\textbf{Dataset} & \textbf{Epochs} & \textbf{Readout Baseline / Method} & \textbf{Trainable (M)} & \textbf{Stored (M)} & \textbf{Train Time (s)} & \textbf{Peak Mem (GiB)} & \textbf{Latency (ms/clip)} \\
\midrule
\multirow{9}{*}{\textbf{SSv2 subset}}
 & \multirow{3}{*}{40}  & All-Token (2-Layer Transformer) & 6.997 & 6.997 & $60.21\pm0.01$ & $6.88\pm0.00$ & $0.086\pm0.000$ \\
 &                      & Global-MultiDiff (Multi-Step Diff) & 6.382 & 8.824 & $24.01\pm0.28$ & $5.32\pm0.00$ & $0.041\pm0.000$ \\
 &                      & SlotDiff-1Vec (Single-Vector Bound Slots) & 5.148 & 7.588 & $48.21\pm0.27$ & $5.27\pm0.00$ & $0.251\pm0.000$ \\
\cmidrule(lr){2-8}
 & \multirow{3}{*}{80}  & All-Token (2-Layer Transformer) & 6.997 & 6.997 & $123.14\pm6.30$ & $6.88\pm0.00$ & $0.086\pm0.000$ \\
 &                      & Global-MultiDiff (Multi-Step Diff) & 6.382 & 8.824 & $47.78\pm0.11$ & $5.32\pm0.00$ & $0.041\pm0.000$ \\
 &                      & SlotDiff-1Vec (Single-Vector Bound Slots) & 5.148 & 7.588 & $94.41\pm0.48$ & $5.27\pm0.00$ & $0.253\pm0.001$ \\
\cmidrule(lr){2-8}
 & \multirow{3}{*}{160} & All-Token (2-Layer Transformer) & 6.997 & 6.997 & $244.26\pm6.55$ & $6.88\pm0.00$ & $0.086\pm0.000$ \\
 &                      & Global-MultiDiff (Multi-Step Diff) & 6.382 & 8.824 & $97.82\pm2.81$ & $5.32\pm0.00$ & $0.042\pm0.000$ \\
 &                      & SlotDiff-1Vec (Single-Vector Bound Slots) & 5.148 & 7.588 & $188.08\pm0.19$ & $5.27\pm0.00$ & $0.252\pm0.002$ \\
\midrule
\multirow{9}{*}{\textbf{Assembly101 subset}}
 & \multirow{3}{*}{40}  & All-Token (2-Layer Transformer) & 5.740 & 5.740 & $84.97\pm4.25$ & $8.69\pm0.00$ & $0.085\pm0.000$ \\
 &                      & Global-MultiDiff (Multi-Step Diff) & 5.126 & 6.232 & $28.67\pm0.12$ & $7.12\pm0.00$ & $0.040\pm0.000$ \\
 &                      & SlotDiff-1Vec (Single-Vector Bound Slots) & 3.892 & 4.989 & $62.45\pm2.63$ & $7.06\pm0.00$ & $0.273\pm0.005$ \\
\cmidrule(lr){2-8}
 & \multirow{3}{*}{80}  & All-Token (2-Layer Transformer) & 5.740 & 5.740 & $167.58\pm3.30$ & $8.69\pm0.00$ & $0.085\pm0.000$ \\
 &                      & Global-MultiDiff (Multi-Step Diff) & 5.126 & 6.232 & $58.60\pm0.66$ & $7.12\pm0.00$ & $0.041\pm0.001$ \\
 &                      & SlotDiff-1Vec (Single-Vector Bound Slots) & 3.892 & 4.989 & $131.34\pm3.81$ & $7.06\pm0.00$ & $0.271\pm0.002$ \\
\cmidrule(lr){2-8}
 & \multirow{3}{*}{160} & All-Token (2-Layer Transformer) & 5.740 & 5.740 & $330.58\pm0.21$ & $8.69\pm0.00$ & $0.085\pm0.000$ \\
 &                      & Global-MultiDiff (Multi-Step Diff) & 5.126 & 6.232 & $112.90\pm2.72$ & $7.12\pm0.00$ & $0.041\pm0.000$ \\
 &                      & SlotDiff-1Vec (Single-Vector Bound Slots) & 3.892 & 4.989 & $257.68\pm4.38$ & $7.06\pm0.00$ & $0.258\pm0.004$ \\
\bottomrule
\end{tabular*}}
\end{table}

\begin{table}[!htbp]
\centering
\caption{\textbf{Fixed-Budget Shared-$z$ Controls Across Predeclared 40 / 80 / 160-Epoch Budgets} (3 seeds, sample SD; initial SSv2 archive $N{=}6{,}175$ and Assembly101 $N{=}8{,}864$; post-quarantine 160-ep SSv2 results in \cref{sec:ablations}, audit in \cref{tab:provenance_audit}). All models receive identical cached inputs and task supervision; learning-rate and checkpoint selection use internal validation. Full-gallery mAP evaluates all gallery candidates without top-$k$ truncation.}
\label{tab:budgetcontrols}
{\scriptsize
\setlength{\tabcolsep}{0pt}
\renewcommand{\arraystretch}{0.98}
\begin{tabular*}{\textwidth}{@{\extracolsep{\fill}}ll l rrrrr@{}}
\toprule
\textbf{Dataset} & \textbf{Epochs} & \textbf{Readout Baseline / Method} & \textbf{Verb Top-1} & \textbf{Frozen LP} & \textbf{Cosine kNN} & \textbf{FullPool mAP} & \textbf{CrossObj mAP} \\
\midrule
\multirow{9}{*}{\textbf{SSv2 subset}}
 & \multirow{3}{*}{40}  & All-Token (2-Layer Transformer) & $49.81\pm0.16$ & $51.11\pm0.49$ & $51.34\pm0.52$ & $36.51\pm0.35$ & $34.37\pm0.32$ \\
 &                      & Global-MultiDiff (Multi-Step Diff) & $50.66\pm0.52$ & $50.64\pm0.89$ & $51.18\pm0.96$ & $34.39\pm0.46$ & $32.21\pm0.41$ \\
 &                      & SlotDiff-1Vec (Single-Vector Bound Slots) & $\mathbf{55.45\pm0.77}$ & $\mathbf{55.45\pm0.80}$ & $\mathbf{56.50\pm0.22}$ & $\mathbf{40.23\pm0.71}$ & $\mathbf{38.14\pm0.55}$ \\
\cmidrule(lr){2-8}
 & \multirow{3}{*}{80}  & All-Token (2-Layer Transformer) & $51.92\pm0.12$ & $51.55\pm0.71$ & $52.17\pm0.21$ & $35.93\pm0.46$ & $33.84\pm0.35$ \\
 &                      & Global-MultiDiff (Multi-Step Diff) & $47.88\pm1.32$ & $48.06\pm1.02$ & $48.64\pm1.03$ & $30.63\pm0.40$ & $28.35\pm0.47$ \\
 &                      & SlotDiff-1Vec (Single-Vector Bound Slots) & $\mathbf{55.82\pm0.71}$ & $\mathbf{56.21\pm0.72}$ & $\mathbf{56.39\pm0.70}$ & $\mathbf{40.56\pm0.56}$ & $\mathbf{38.52\pm0.51}$ \\
\cmidrule(lr){2-8}
 & \multirow{3}{*}{160} & All-Token (2-Layer Transformer) & $51.96\pm0.64$ & $51.51\pm0.84$ & $52.31\pm0.54$ & $35.16\pm0.52$ & $32.90\pm0.76$ \\
 &                      & Global-MultiDiff (Multi-Step Diff) & $48.04\pm0.77$ & $48.06\pm0.61$ & $48.66\pm0.71$ & $30.83\pm0.47$ & $28.55\pm0.52$ \\
 &                      & SlotDiff-1Vec (Single-Vector Bound Slots) & $\mathbf{55.14\pm0.70}$ & $\mathbf{55.30\pm0.93}$ & $\mathbf{55.67\pm0.93}$ & $\mathbf{39.62\pm1.09}$ & $\mathbf{37.56\pm0.99}$ \\
\midrule
\multirow{9}{*}{\textbf{Assembly101 subset}}
 & \multirow{3}{*}{40}  & All-Token (2-Layer Transformer) & $40.36\pm1.26$ & $39.97\pm1.02$ & $39.23\pm1.25$ & $33.92\pm0.56$ & $27.21\pm0.55$ \\
 &                      & Global-MultiDiff (Multi-Step Diff) & $42.78\pm3.42$ & $\mathbf{42.61\pm3.60}$ & $\mathbf{41.80\pm2.83}$ & $33.90\pm1.83$ & $27.87\pm1.80$ \\
 &                      & SlotDiff-1Vec (Single-Vector Bound Slots) & $\mathbf{43.43\pm1.56}$ & $42.60\pm1.74$ & $40.57\pm1.73$ & $\mathbf{35.75\pm0.52}$ & $\mathbf{29.33\pm0.39}$ \\
\cmidrule(lr){2-8}
 & \multirow{3}{*}{80}  & All-Token (2-Layer Transformer) & $38.31\pm1.76$ & $38.46\pm2.06$ & $35.73\pm2.65$ & $33.02\pm0.31$ & $26.24\pm0.18$ \\
 &                      & Global-MultiDiff (Multi-Step Diff) & $41.76\pm0.62$ & $41.80\pm0.56$ & $41.50\pm0.52$ & $32.93\pm0.62$ & $26.54\pm0.56$ \\
 &                      & SlotDiff-1Vec (Single-Vector Bound Slots) & $\mathbf{42.27\pm0.92}$ & $\mathbf{42.58\pm1.04}$ & $\mathbf{42.28\pm0.92}$ & $\mathbf{34.95\pm0.78}$ & $\mathbf{28.15\pm0.70}$ \\
\cmidrule(lr){2-8}
 & \multirow{3}{*}{160} & All-Token (2-Layer Transformer) & $39.46\pm1.88$ & $39.70\pm1.50$ & $39.40\pm1.84$ & $32.44\pm1.25$ & $25.15\pm1.10$ \\
 &                      & Global-MultiDiff (Multi-Step Diff) & $\mathbf{42.33\pm2.00}$ & $\mathbf{42.46\pm1.98}$ & $\mathbf{41.89\pm1.55}$ & $34.13\pm1.44$ & $\mathbf{27.89\pm1.60}$ \\
 &                      & SlotDiff-1Vec (Single-Vector Bound Slots) & $41.46\pm0.76$ & $41.31\pm0.77$ & $41.10\pm1.11$ & $\mathbf{34.35\pm0.36}$ & $27.46\pm0.39$ \\
\bottomrule
\end{tabular*}}
\end{table}

\begin{table}[!htbp]
\centering
\caption{\textbf{Paired Bootstrap Differences for SlotDiff-1Vec at Each Fixed Epoch Budget (percentage points and $[95\%\text{ CI}]$).} Computed via paired seed/group bootstrap with $5{,}000$ resamples keeping the retrieval gallery fixed.}
\label{tab:budgetintervals}
\footnotesize
\setlength{\tabcolsep}{0pt}
\begin{tabular*}{\textwidth}{@{\extracolsep{\fill}}ll l rrr@{}}
\toprule
\textbf{Dataset} & \textbf{Epochs} & \textbf{Paired Comparison} & \textbf{Verb Top-1 $\Delta$ [95\% CI]} & \textbf{FullPool mAP $\Delta$ [95\% CI]} & \textbf{CrossObj mAP $\Delta$ [95\% CI]} \\
\midrule
\multirow{6}{*}{\textbf{SSv2 subset}}
 & \multirow{2}{*}{40}  & SlotDiff-1Vec $-$ All-Token & $+5.63\ [+3.30,+7.88]$ & $+3.72\ [+2.62,+4.77]$ & $+3.77\ [+2.72,+4.76]$ \\
 &                      & SlotDiff-1Vec $-$ Global-MultiDiff & $+4.79\ [+2.35,+7.20]$ & $+5.84\ [+4.49,+7.29]$ & $+5.92\ [+4.66,+7.24]$ \\
\cmidrule(lr){2-6}
 & \multirow{2}{*}{80}  & SlotDiff-1Vec $-$ All-Token & $+3.90\ [+1.59,+6.06]$ & $+4.63\ [+3.64,+5.59]$ & $+4.68\ [+3.67,+5.64]$ \\
 &                      & SlotDiff-1Vec $-$ Global-MultiDiff & $+7.94\ [+4.97,+10.71]$ & $+9.92\ [+8.65,+11.14]$ & $+10.17\ [+8.84,+11.44]$ \\
\cmidrule(lr){2-6}
 & \multirow{2}{*}{160} & SlotDiff-1Vec $-$ All-Token & $+3.18\ [+0.89,+5.47]$ & $+4.46\ [+2.72,+6.14]$ & $+4.66\ [+2.74,+6.43]$ \\
 &                      & SlotDiff-1Vec $-$ Global-MultiDiff & $+7.10\ [+4.93,+9.28]$ & $+8.79\ [+7.42,+10.19]$ & $+9.01\ [+7.66,+10.33]$ \\
\midrule
\multirow{6}{*}{\textbf{Assembly101 subset}}
 & \multirow{2}{*}{40}  & SlotDiff-1Vec $-$ All-Token & $+3.07\ [-0.11,+6.45]$ & $+1.83\ [+0.76,+3.01]$ & $+2.12\ [+1.24,+3.03]$ \\
 &                      & SlotDiff-1Vec $-$ Global-MultiDiff & $+0.65\ [-2.21,+3.40]$ & $+1.86\ [+0.42,+3.23]$ & $+1.46\ [+0.10,+2.90]$ \\
\cmidrule(lr){2-6}
 & \multirow{2}{*}{80}  & SlotDiff-1Vec $-$ All-Token & $+3.96\ [+0.86,+6.87]$ & $+1.93\ [+1.06,+2.83]$ & $+1.92\ [+1.01,+2.85]$ \\
 &                      & SlotDiff-1Vec $-$ Global-MultiDiff & $+0.51\ [-1.59,+2.68]$ & $+2.03\ [+0.91,+3.14]$ & $+1.62\ [+0.46,+2.75]$ \\
\cmidrule(lr){2-6}
 & \multirow{2}{*}{160} & SlotDiff-1Vec $-$ All-Token & $+2.00\ [-1.01,+5.22]$ & $+1.91\ [+0.46,+3.54]$ & $+2.32\ [+1.07,+3.78]$ \\
 &                      & SlotDiff-1Vec $-$ Global-MultiDiff & $-0.87\ [-4.18,+2.29]$ & $+0.22\ [-1.55,+1.93]$ & $-0.43\ [-2.23,+1.40]$ \\
\bottomrule
\end{tabular*}
\end{table}

\begin{table}[!htbp]
\centering
\caption{\textbf{Recorded Training and Validation Convergence Summaries Over Evaluation Seeds (0/1/2).} Best epochs denote earliest validation maxima; last fit Top-1 is recorded at the final epoch.}
\label{tab:budgetcurves}
{\scriptsize
\setlength{\tabcolsep}{0pt}
\setlength{\aboverulesep}{1.2pt}
\setlength{\belowrulesep}{1.2pt}
\renewcommand{\arraystretch}{0.86}
\begin{tabular*}{\textwidth}{@{\extracolsep{\fill}}ll l rrrr@{}}
\toprule
\textbf{Dataset} & \textbf{Epochs} & \textbf{Readout Baseline / Method} & \textbf{Best Epochs (s0,s1,s2)} & \textbf{Last Fit @1 (\%)} & \textbf{Best Val @1 (\%)} & \textbf{Last Val @1 (\%)} \\
\midrule
\multirow{9}{*}{\textbf{SSv2 subset}}
 & \multirow{3}{*}{40}  & All-Token (2-Layer Transformer) & 27, 35, 40 & 98.09 & 56.82 & 56.31 \\
 &                      & Global-MultiDiff (Multi-Step Diff) & 23, 30, 27 & 100.00 & 56.49 & 55.33 \\
 &                      & SlotDiff-1Vec (Single-Vector Bound Slots) & 31, 31, 32 & 100.00 & 59.21 & 58.34 \\
\cmidrule(lr){2-7}
 & \multirow{3}{*}{80}  & All-Token (2-Layer Transformer) & 46, 53, 67 & 100.00 & 59.25 & 57.14 \\
 &                      & Global-MultiDiff (Multi-Step Diff) & 43, 41, 53 & 100.00 & 54.09 & 53.25 \\
 &                      & SlotDiff-1Vec (Single-Vector Bound Slots) & 30, 32, 27 & 100.00 & 59.07 & 55.29 \\
\cmidrule(lr){2-7}
 & \multirow{3}{*}{160} & All-Token (2-Layer Transformer) & 43, 79, 75 & 100.00 & 59.21 & 57.54 \\
 &                      & Global-MultiDiff (Multi-Step Diff) & 38, 123, 51 & 100.00 & 54.63 & 53.07 \\
 &                      & SlotDiff-1Vec (Single-Vector Bound Slots) & 67, 28, 30 & 100.00 & 59.18 & 57.18 \\
\midrule
\multirow{9}{*}{\textbf{Assembly101 subset}}
 & \multirow{3}{*}{40}  & All-Token (2-Layer Transformer) & 27, 28, 40 & 91.36 & 47.53 & 46.46 \\
 &                      & Global-MultiDiff (Multi-Step Diff) & 19, 30, 27 & 98.50 & 48.03 & 46.33 \\
 &                      & SlotDiff-1Vec (Single-Vector Bound Slots) & 31, 20, 27 & 97.78 & 49.08 & 47.75 \\
\cmidrule(lr){2-7}
 & \multirow{3}{*}{80}  & All-Token (2-Layer Transformer) & 35, 40, 61 & 94.22 & 46.93 & 45.28 \\
 &                      & Global-MultiDiff (Multi-Step Diff) & 46, 43, 49 & 100.00 & 47.70 & 46.01 \\
 &                      & SlotDiff-1Vec (Single-Vector Bound Slots) & 40, 53, 35 & 100.00 & 50.35 & 49.38 \\
\cmidrule(lr){2-7}
 & \multirow{3}{*}{160} & All-Token (2-Layer Transformer) & 124, 92, 112 & 99.97 & 49.90 & 49.10 \\
 &                      & Global-MultiDiff (Multi-Step Diff) & 82, 46, 26 & 100.00 & 48.10 & 46.48 \\
 &                      & SlotDiff-1Vec (Single-Vector Bound Slots) & 59, 69, 95 & 100.00 & 50.87 & 49.93 \\
\bottomrule
\end{tabular*}}
\end{table}

\begin{table}[!htbp]
\centering
\caption{\textbf{Validation-Selected Epoch Budgets and Learning Rates Per Arm.} Selection uses search-seed internal validation only; all fixed budgets are reported in Table~\ref{tab:budgetcontrols}. Search time (seconds) includes all nine LR/budget fits per arm.}
\label{tab:valbudget}
\footnotesize
\setlength{\tabcolsep}{0pt}
\begin{tabular*}{\textwidth}{@{\extracolsep{\fill}}ll rrrrrr@{}}
\toprule
\textbf{Dataset} & \textbf{Readout Baseline / Method} & \textbf{Sel.\ Epochs} & \textbf{Sel.\ LR} & \textbf{Verb Top-1} & \textbf{Frozen LP} & \textbf{CrossObj mAP} & \textbf{Search Time (s)} \\
\midrule
\multirow{3}{*}{\textbf{SSv2 subset}}
 & All-Token (2-Layer Transformer) & 160 & $1\times10^{-3}$ & $51.96\pm0.64$ & $51.51\pm0.84$ & $32.90\pm0.76$ & 1311.8 \\
 & Global-MultiDiff (Multi-Step Diff) & 160 & $1\times10^{-4}$ & $48.04\pm0.77$ & $48.06\pm0.61$ & $28.55\pm0.52$ & 511.6 \\
 & SlotDiff-1Vec (Single-Vector Bound Slots) & 80 & $3\times10^{-4}$ & $\mathbf{55.82\pm0.71}$ & $\mathbf{56.21\pm0.72}$ & $\mathbf{38.52\pm0.51}$ & 990.5 \\
\midrule
\multirow{3}{*}{\textbf{Assembly101 subset}}
 & All-Token (2-Layer Transformer) & 160 & $3\times10^{-4}$ & $39.46\pm1.88$ & $39.70\pm1.50$ & $25.15\pm1.10$ & 1779.9 \\
 & Global-MultiDiff (Multi-Step Diff) & 160 & $1\times10^{-3}$ & $\mathbf{42.33\pm2.00}$ & $\mathbf{42.46\pm1.98}$ & $\mathbf{27.89\pm1.60}$ & 615.7 \\
 & SlotDiff-1Vec (Single-Vector Bound Slots) & 160 & $1\times10^{-3}$ & $41.46\pm0.76$ & $41.31\pm0.77$ & $27.46\pm0.39$ & 1361.0 \\
\bottomrule
\end{tabular*}
\end{table}

\FloatBarrier

\section{Holdout test and mechanism ablation suite}
\label{app:validation}
We first report the complete 12-arm same-protocol holdout test suite (\cref{tab:holdout_full}), the higher-frame $T{=}8$ and unpooled $16{\times}16$ ($2{,}048$-token) control suite (\cref{tab:t8_unpooled}), and the complete $(z_b, z_o, z_c)\times(\text{Verb}, \text{Noun})$ ridge linear probe matrix and causal stop-gradient contrasts (\cref{tab:probe_matrix}), followed by the development-split mechanism suites ($3{,}000$-draw paired bootstrap CIs):
\begin{itemize}[leftmargin=12pt,itemsep=1pt,topsep=2pt]
    \item \textbf{Part 1: 8-arm $2^3$ $\mathrm{C1}{\times}\mathrm{C2}{\times}\mathrm{C3}$ factorial and slot regularizer (\cref{tab:val_behavior_arms,tab:val_behavior_contrasts}):} Crossing C1 ($z_o,z_c$), C2 (odd/even suffix), and C3 ($K{=}6$ spatial slots) under a 40-epoch schedule shows that C3 drives CN-mAP (\texttt{001 - 000}: $+5.87$ SSv2, $+5.21$ Assembly101), C1 trades $-1.10$ SSv2 CN-mAP for $+11.06$ / $+12.43$ Joint@1 (\texttt{111 - 011}), and C2 reduces SSv2 CN-mAP across global pooling (\texttt{010 - 000}: $-2.56$), unsplit slots (\texttt{011 - 001}: $-2.41$), and C1+C3 slots (\texttt{111 - 101}: $-3.28$, CI $[-4.69, -1.94]$) while lifting Assembly101 Verb LP by $+3.24$ pt (\texttt{111 - 101}).
    \item \textbf{Part 2: Static slot-mask routing and auxiliary target controls (\cref{tab:val_routing_arms,tab:val_routing_contrasts}):} Weighting $O(X)$ by $(1-w_{t,k}^{\mathrm{tr}})\odot A_{t,k}$ matches global static pooling (CIs spanning zero), and True-target static-displacement prediction provides no gain over State or Shuffled controls ($-0.64$ pt CN-mAP vs.\ State on Assembly101, CI $[-1.23, -0.04]$).
    \item \textbf{Part 3: $3\times 2$ spatial decomposition $\times$ cross-frame binding factorial (\cref{tab:val_spatial_arms,tab:val_spatial_contrasts}):} Softmax, Overlap, and Query slots perform similarly across Identity and Sinkhorn alignment ($-0.43$ pt CN-mAP for Sinkhorn vs.\ Identity under Overlap on Assembly101, CI $[-0.80, -0.07]$), indicating that clip-conditioned slot queries capture the main spatial grouping benefit at $T{=}4$.
    \item \textbf{Part 4: Slot-count $K \in \{2, 4, 6, 8, 12\}$ sensitivity (\cref{tab:val_slot_count}):} Default $K{=}6$ matches the 6-query capacity of \texttt{MultiQuery-AttnPool} and \texttt{CompSlot}. Every $K \ge 2$ improves over $K{=}1$ (\texttt{110}: $+5.03$ to $+5.34$ SSv2 CN-mAP), while $K{=}4$ / $K{=}2$ reach slightly higher point estimates on several metrics, $K{=}6 - \text{All-Token}$ CIs span zero on SSv2 Verb@1 ($[-0.33, +5.14]$) and ASM101 CN-mAP ($[-0.28, +2.16]$), and internal adjacent contrasts ($K{=}6 - K{=}4$, $K{=}6 - K{=}8$) have $95\%$ CIs spanning zero across all metrics.
\end{itemize}
\begin{table}[!htbp]
\centering
\caption{\textbf{Complete Same-Protocol Independent Holdout Test Suite ($12$ Arms) and Paired Bootstrap Contrasts on Duplicate-Quarantined Caches.} Trained on \texttt{fit} for 40 epochs and evaluated once at the final-epoch checkpoint on sealed \texttt{test} (SSv2: $N{=}1{,}583$; Assembly101: $N{=}2{,}216$, $2{,}200$ valid CN-mAP queries; 3 seeds, sample SD; $3{,}000$-draw group-clustered paired bootstrap $95\%$ CIs).}
\label{tab:holdout_full}
{\fontsize{6.1pt}{7.0pt}\selectfont
\setlength{\tabcolsep}{0pt}
\renewcommand{\arraystretch}{0.81}
\begin{tabular*}{\textwidth}{@{\extracolsep{\fill}}ll ccc r rrrrr@{}}
\toprule
\textbf{Dataset} & \textbf{Holdout Test Readout Arm} & \textbf{C1} & \textbf{C2} & \textbf{C3} & \textbf{Params (M)} & \textbf{Verb@1} & \textbf{Verb LP} & \textbf{CN-mAP} & \textbf{Noun@1} & \textbf{Joint@1} \\
\midrule
\multirow{12}{*}{\textbf{SSv2}}
 & \texttt{000} Matched Global Base & \xmark & \xmark & \xmark & 3.53 & $53.53 \pm 0.70$ & $54.01 \pm 0.64$ & $33.85 \pm 0.55$ & $3.64 \pm 0.18$ & $0.65 \pm 0.16$ \\
 & \texttt{100} C1-Only (Static on Global) & \cmark & \xmark & \xmark & 6.14 & $53.11 \pm 1.40$ & $54.26 \pm 0.63$ & $34.39 \pm 0.29$ & $16.74 \pm 0.25$ & $8.28 \pm 0.60$ \\
 & \texttt{010} C2-Only (Odd/Ev.\ on Global) & \xmark & \cmark & \xmark & 3.53 & $50.12 \pm 0.36$ & $50.73 \pm 0.29$ & $31.25 \pm 0.25$ & $3.73 \pm 0.17$ & $0.61 \pm 0.13$ \\
 & \texttt{001} C3-Only (Spatial Slots, Fwd Pool) & \xmark & \xmark & \cmark & 3.56 & $57.04 \pm 0.44$ & $57.97 \pm 0.28$ & $\mathbf{40.07 \pm 0.75}$ & $3.16 \pm 0.28$ & $0.61 \pm 0.20$ \\
 & \texttt{110} C1+C2 (SSR w/o Slots) & \cmark & \cmark & \xmark & 6.14 & $50.52 \pm 1.56$ & $52.41 \pm 0.60$ & $31.74 \pm 1.08$ & $17.25 \pm 0.33$ & $8.06 \pm 0.07$ \\
 & \texttt{101} C1+C3 (Slots + Static, Fwd Pool) & \cmark & \xmark & \cmark & 6.17 & $57.78 \pm 0.79$ & $57.86 \pm 0.35$ & $39.93 \pm 0.53$ & $16.99 \pm 0.55$ & $\mathbf{9.20 \pm 0.51}$ \\
 & \texttt{011} C2+C3 (SSR-Lite, 512-D) & \xmark & \cmark & \cmark & 3.56 & $58.10 \pm 0.70$ & $57.72 \pm 0.86$ & $39.77 \pm 0.46$ & $3.20 \pm 0.42$ & $0.51 \pm 0.23$ \\
 & \textbf{\texttt{111} Full SSR (C1+C2+C3)} & \cmark & \cmark & \cmark & \textbf{6.17} & $\mathbf{58.37 \pm 0.66}$ & $58.26 \pm 1.04$ & $38.92 \pm 0.72$ & $16.64 \pm 0.38$ & $8.87 \pm 0.60$ \\
\cmidrule(lr){2-11}
 & Ref: All-Token w/ C1+C2 ($T{\times}P$) & \cmark & \cmark & \xmark & 6.19 & $52.62 \pm 1.31$ & $54.14 \pm 1.43$ & $33.90 \pm 1.44$ & $16.57 \pm 0.64$ & $8.49 \pm 1.00$ \\
 & Ref: CompSlot-Ord~\cite{qian2024rethinking} (w/o C1) & \xmark & Ord. & Comp. & 3.54 & $55.44 \pm 1.19$ & $57.09 \pm 0.84$ & $38.65 \pm 0.32$ & $2.88 \pm 0.07$ & $0.27 \pm 0.10$ \\
 & Ref: CompSlot+C1~\cite{qian2024rethinking} (Iter.\ + Ord.) & \cmark & Ord. & Comp. & 6.15 & $57.02 \pm 0.30$ & $57.99 \pm 0.46$ & $38.22 \pm 0.25$ & $\mathbf{17.35 \pm 0.35}$ & $9.18 \pm 0.19$ \\
 & Ref: Softmax-Id Slots + C1+C2 & \cmark & \cmark & Soft. & 6.17 & $57.74 \pm 0.89$ & $\mathbf{58.31 \pm 1.58}$ & $38.90 \pm 0.91$ & $16.61 \pm 0.28$ & $8.99 \pm 0.54$ \\
\midrule
\multirow{12}{*}{\textbf{ASM101}}
 & \texttt{000} Matched Global Base & \xmark & \xmark & \xmark & 2.27 & $41.35 \pm 0.85$ & $40.96 \pm 0.56$ & $26.95 \pm 0.28$ & $15.90 \pm 0.25$ & $0.69 \pm 0.13$ \\
 & \texttt{100} C1-Only (Static on Global) & \cmark & \xmark & \xmark & 4.25 & $42.96 \pm 0.39$ & $43.82 \pm 0.12$ & $30.13 \pm 0.22$ & $28.20 \pm 0.82$ & $6.63 \pm 0.41$ \\
 & \texttt{010} C2-Only (Odd/Ev.\ on Global) & \xmark & \cmark & \xmark & 2.27 & $41.68 \pm 0.45$ & $41.06 \pm 0.16$ & $27.14 \pm 0.53$ & $15.96 \pm 0.55$ & $0.75 \pm 0.19$ \\
 & \texttt{001} C3-Only (Spatial Slots, Fwd Pool) & \xmark & \xmark & \cmark & 2.30 & $42.82 \pm 0.72$ & $38.93 \pm 0.25$ & $28.70 \pm 0.08$ & $15.22 \pm 0.57$ & $0.21 \pm 0.05$ \\
 & \texttt{110} C1+C2 (SSR w/o Slots) & \cmark & \cmark & \xmark & 4.25 & $43.32 \pm 0.67$ & $44.18 \pm 0.47$ & $30.49 \pm 0.76$ & $28.64 \pm 0.44$ & $6.65 \pm 0.50$ \\
 & \texttt{101} C1+C3 (Slots + Static, Fwd Pool) & \cmark & \xmark & \cmark & 4.28 & $40.93 \pm 0.46$ & $40.19 \pm 0.53$ & $29.26 \pm 0.18$ & $28.97 \pm 0.05$ & $5.13 \pm 0.27$ \\
 & \texttt{011} C2+C3 (SSR-Lite, 512-D) & \xmark & \cmark & \cmark & 2.30 & $\mathbf{43.77 \pm 0.16}$ & $42.51 \pm 0.12$ & $29.08 \pm 0.05$ & $15.75 \pm 0.51$ & $0.38 \pm 0.03$ \\
 & \textbf{\texttt{111} Full SSR (C1+C2+C3)} & \cmark & \cmark & \cmark & \textbf{4.28} & $43.47 \pm 0.47$ & $\mathbf{44.74 \pm 0.23}$ & $31.24 \pm 0.38$ & $29.50 \pm 0.73$ & $7.19 \pm 0.45$ \\
\cmidrule(lr){2-11}
 & Ref: All-Token w/ C1+C2 ($T{\times}P$) & \cmark & \cmark & \xmark & 4.31 & $42.58 \pm 0.38$ & $44.19 \pm 0.59$ & $30.97 \pm 0.48$ & $28.94 \pm 0.52$ & $6.86 \pm 0.05$ \\
 & Ref: CompSlot-Ord~\cite{qian2024rethinking} (w/o C1) & \xmark & Ord. & Comp. & 2.28 & $43.19 \pm 0.30$ & $40.43 \pm 0.78$ & $28.99 \pm 0.33$ & $15.19 \pm 0.43$ & $0.42 \pm 0.05$ \\
 & Ref: CompSlot+C1~\cite{qian2024rethinking} (Iter.\ + Ord.) & \cmark & Ord. & Comp. & 4.26 & $43.28 \pm 0.75$ & $42.57 \pm 0.82$ & $30.24 \pm 0.60$ & $\mathbf{31.03 \pm 0.52}$ & $\mathbf{7.72 \pm 0.55}$ \\
 & Ref: Softmax-Id Slots + C1+C2 & \cmark & \cmark & Soft. & 4.28 & $43.62 \pm 0.89$ & $44.66 \pm 1.16$ & $\mathbf{31.45 \pm 0.31}$ & $29.59 \pm 1.24$ & $7.46 \pm 0.75$ \\
\bottomrule
\end{tabular*}}
\vspace{2pt}
{\fontsize{6.0pt}{6.9pt}\selectfont
\setlength{\tabcolsep}{0pt}
\renewcommand{\arraystretch}{0.80}
\begin{tabular*}{\textwidth}{@{\extracolsep{\fill}}ll rrrrr@{}}
\toprule
\textbf{Dataset} & \textbf{Holdout Test Paired Contrast ($3{,}000$ draws)} & \textbf{$\Delta$Verb@1} & \textbf{$\Delta$Verb LP} & \textbf{$\Delta$CN-mAP} & \textbf{$\Delta$Noun@1} & \textbf{$\Delta$Joint@1} \\
\midrule
\multirow{10}{*}{\textbf{SSv2}}
 & C3 on Global (\texttt{001 - 000}) & $\mathbf{+3.52\,[+1.33,+5.56]}$ & $\mathbf{+3.96\,[+1.87,+6.09]}$ & $\mathbf{+6.22\,[+5.30,+7.14]}$ & $-0.48\,[-0.97,+0.00]$ & $-0.04\,[-0.38,+0.32]$ \\
 & Balanced $2^3$ $\mathrm{ME}(\mathrm{C3})$ & $\mathbf{+6.01\,[+4.60,+7.38]}$ & $\mathbf{+5.10\,[+3.76,+6.44]}$ & $\mathbf{+6.86\,[+6.28,+7.48]}$ & $-0.34\,[-0.68,+0.02]$ & $+0.39\,[-0.02,+0.83]$ \\
 & Balanced $2^3$ $\mathrm{ME}(\mathrm{C1})$ & $+0.25\,[-0.66,+1.14]$ & $+0.59\,[-0.22,+1.42]$ & $+0.01\,[-0.35,+0.37]$ & $\mathbf{+13.47\,[+11.92,+14.96]}$ & $\mathbf{+8.01\,[+6.93,+9.08]}$ \\
 & \texttt{001 - CompSlot-Ord} & $+1.60\,[-0.63,+3.73]$ & $+0.88\,[-1.03,+2.84]$ & $\mathbf{+1.42\,[+0.38,+2.51]}$ & $+0.27\,[-0.13,+0.69]$ & $+0.34\,[-0.06,+0.76]$ \\
 & \texttt{101 - CompSlot+C1} & $+0.76\,[-1.20,+2.78]$ & $-0.13\,[-1.79,+1.60]$ & $\mathbf{+1.71\,[+0.63,+2.75]}$ & $-0.36\,[-1.07,+0.38]$ & $+0.02\,[-0.95,+1.07]$ \\
 & \texttt{111 - CompSlot+C1} & $+1.35\,[-0.53,+3.39]$ & $+0.27\,[-2.00,+2.40]$ & $+0.70\,[-0.41,+1.74]$ & $-0.72\,[-1.79,+0.34]$ & $-0.32\,[-1.41,+0.82]$ \\
 & C1 | C2+C3 (\texttt{111 - 011}) & $+0.27\,[-1.10,+1.68]$ & $+0.55\,[-0.88,+2.00]$ & $\mathbf{-0.85\,[-1.36,-0.31]}$ & $\mathbf{+13.43\,[+11.79,+15.03]}$ & $\mathbf{+8.36\,[+7.03,+9.73]}$ \\
 & C2 | C1+C3 (\texttt{111 - 101}) & $+0.59\,[-1.43,+2.55]$ & $+0.40\,[-1.75,+2.48]$ & $-1.02\,[-2.28,+0.21]$ & $-0.36\,[-1.52,+0.80]$ & $-0.34\,[-1.64,+1.03]$ \\
 & \texttt{111 - All-Token} & $\mathbf{+5.75\,[+3.43,+8.23]}$ & $\mathbf{+4.13\,[+1.73,+6.46]}$ & $\mathbf{+5.01\,[+3.28,+6.93]}$ & $+0.06\,[-0.93,+1.01]$ & $+0.38\,[-0.84,+1.62]$ \\
 & \texttt{111 - Softmax-Id} & $+0.63\,[-0.61,+1.90]$ & $-0.04\,[-1.39,+1.20]$ & $+0.01\,[-0.35,+0.39]$ & $+0.02\,[-0.44,+0.55]$ & $-0.13\,[-0.76,+0.51]$ \\
\midrule
\multirow{10}{*}{\textbf{ASM101}}
 & C3 on Global (\texttt{001 - 000}) & $+1.47\,[-0.35,+3.29]$ & $-2.03\,[-4.02,+0.06]$ & $\mathbf{+1.75\,[+1.15,+2.37]}$ & $-0.68\,[-2.18,+0.83]$ & $\mathbf{-0.48\,[-0.83,-0.17]}$ \\
 & Balanced $2^3$ $\mathrm{ME}(\mathrm{C3})$ & $+0.42\,[-0.83,+1.75]$ & $-0.91\,[-2.21,+0.44]$ & $\mathbf{+0.89\,[+0.34,+1.42]}$ & $+0.18\,[-0.78,+1.15]$ & $-0.46\,[-0.98,+0.11]$ \\
 & Balanced $2^3$ $\mathrm{ME}(\mathrm{C1})$ & $+0.26\,[-0.72,+1.23]$ & $\mathbf{+2.37\,[+1.54,+3.18]}$ & $\mathbf{+2.31\,[+2.02,+2.61]}$ & $\mathbf{+13.12\,[+10.50,+15.71]}$ & $\mathbf{+5.89\,[+4.90,+6.94]}$ \\
 & \texttt{001 - CompSlot-Ord} & $-0.36\,[-2.03,+1.29]$ & $-1.50\,[-3.08,+0.29]$ & $-0.29\,[-0.84,+0.22]$ & $+0.03\,[-1.23,+1.40]$ & $-0.21\,[-0.50,+0.06]$ \\
 & \texttt{101 - CompSlot+C1} & $\mathbf{-2.35\,[-4.15,-0.45]}$ & $\mathbf{-2.38\,[-4.24,-0.54]}$ & $\mathbf{-0.97\,[-1.76,-0.19]}$ & $\mathbf{-2.06\,[-3.26,-0.86]}$ & $\mathbf{-2.59\,[-3.52,-1.64]}$ \\
 & \texttt{111 - CompSlot+C1} & $+0.20\,[-1.58,+1.96]$ & $\mathbf{+2.17\,[+0.23,+4.03]}$ & $\mathbf{+1.01\,[+0.08,+2.10]}$ & $\mathbf{-1.53\,[-2.98,-0.12]}$ & $-0.53\,[-1.52,+0.45]$ \\
 & C1 | C2+C3 (\texttt{111 - 011}) & $-0.30\,[-1.59,+1.05]$ & $\mathbf{+2.23\,[+0.92,+3.58]}$ & $\mathbf{+2.16\,[+1.69,+2.66]}$ & $\mathbf{+13.75\,[+10.73,+16.82]}$ & $\mathbf{+6.81\,[+5.49,+8.21]}$ \\
 & C2 | C1+C3 (\texttt{111 - 101}) & $\mathbf{+2.54\,[+0.80,+4.29]}$ & $\mathbf{+4.54\,[+2.86,+6.23]}$ & $\mathbf{+1.98\,[+1.37,+2.61]}$ & $+0.53\,[-0.77,+1.88]$ & $\mathbf{+2.06\,[+1.19,+2.98]}$ \\
 & \texttt{111 - All-Token} & $+0.89\,[-0.99,+2.80]$ & $+0.54\,[-1.37,+2.47]$ & $+0.28\,[-0.64,+1.19]$ & $+0.56\,[-0.77,+1.85]$ & $+0.33\,[-0.77,+1.40]$ \\
 & \texttt{111 - Softmax-Id} & $-0.15\,[-1.85,+1.37]$ & $+0.08\,[-1.65,+1.71]$ & $-0.21\,[-0.54,+0.12]$ & $-0.09\,[-1.04,+0.89]$ & $-0.27\,[-0.99,+0.47]$ \\
\bottomrule
\end{tabular*}}
\end{table}

\begin{table}[!htbp]
\centering
\caption{\textbf{Higher-Frame ($T{=}8$) and Unpooled Spatial ($P{=}16{\times}16$, $2{,}048$ Tokens/Clip) Control Suite on Duplicate-Quarantined SSv2 ($3{,}570$ \texttt{fit} / $901$ \texttt{val} / $1{,}583$ sealed \texttt{test}; full-rank $1408$-D InternVideo2-1B tokens, 40 epochs, 3 seeds, sample SD; A100-40GB profiling, batch-$32$ eval latency).} Removing $2{\times}2$ spatial pooling and doubling temporal density ($256 \to 512 \to 2{,}048$ tokens/clip) widens the sealed-test CN-mAP advantage of spatial slots (\texttt{001 - 000}: $+6.22 \to +7.80 \to +9.52$ pt; \texttt{101 - All-Token}: $+6.03 \to +6.78 \to +8.83$ pt) while cutting peak training memory by $2.58{\times}$ ($9.82$ vs.\ $25.35$ GiB) and 40-epoch training time by $3.10{\times}$ ($307.9$s vs.\ $954.3$s; $345.6$s for \texttt{111}) at $2{,}048$ tokens/clip.}
\label{tab:t8_unpooled}
{\fontsize{5.7pt}{6.85pt}\selectfont
\setlength{\tabcolsep}{1.0pt}
\renewcommand{\arraystretch}{0.90}
\begin{tabular*}{\textwidth}{@{\extracolsep{\fill}}ll rrrr rrrr rrrr@{}}
\toprule
\textbf{Regime} & \textbf{Readout Arm ($K{=}6$)} & \textbf{Par.} & \textbf{GiB} & \textbf{Train} & \textbf{ms} & \multicolumn{4}{c}{\textbf{Validation (\texttt{val}, $N{=}901$)}} & \multicolumn{4}{c}{\textbf{Sealed Holdout Test (\texttt{test}, $N{=}1{,}583$)}} \\
\cmidrule(lr){7-10} \cmidrule(lr){11-14}
 &  & \textbf{(M)} & \textbf{Peak} & \textbf{(s)} & \textbf{/clip} & \textbf{Verb@1} & \textbf{Verb LP} & \textbf{CN-mAP} & \textbf{Joint@1} & \textbf{Verb@1} & \textbf{Verb LP} & \textbf{CN-mAP} & \textbf{Joint@1} \\
\midrule
\multirow{9}{*}{\shortstack[l]{\textbf{$T{=}8, 8{\times}8$}\\($512$ tok)}} & \texttt{000} Global Base (No Slots) & 3.54 & 1.40 & 68.9 & 0.03 & $56.94{\pm}1.68$ & $56.57{\pm}1.22$ & $37.84{\pm}0.83$ & $5.14{\pm}0.23$ & $55.00{\pm}0.83$ & $55.09{\pm}0.93$ & $35.14{\pm}0.31$ & $0.63{\pm}0.11$ \\
 & \texttt{001} C3-Only (Slots, Fwd) & 3.56 & 1.48 & 109.7 & 0.41 & $\mathbf{63.34{\pm}0.52}$ & $\mathbf{63.45{\pm}0.78}$ & $\mathbf{47.05{\pm}0.24}$ & $5.36{\pm}0.17$ & $59.95{\pm}1.72$ & $60.08{\pm}1.49$ & $\mathbf{42.94{\pm}1.12}$ & $1.01{\pm}0.22$ \\
 & \texttt{011} C2+C3 (SSR-Lite, 512-D) & 3.56 & 1.55 & 151.7 & 0.77 & $61.86{\pm}1.20$ & $61.60{\pm}1.07$ & $44.15{\pm}0.84$ & $5.29{\pm}0.32$ & $57.40{\pm}0.89$ & $58.22{\pm}1.09$ & $40.04{\pm}0.47$ & $0.63{\pm}0.17$ \\
 & \texttt{110} C1+C2 (SSR w/o Slots) & 6.14 & 2.36 & 82.2 & 0.12 & $53.83{\pm}1.72$ & $55.94{\pm}2.03$ & $35.57{\pm}0.56$ & $13.02{\pm}0.68$ & $52.01{\pm}0.59$ & $53.40{\pm}0.51$ & $33.17{\pm}0.58$ & $7.85{\pm}0.55$ \\
 & Ref: All-Token w/ C1+C2 & 6.17 & 6.44 & 160.7 & 0.25 & $57.45{\pm}2.24$ & $58.23{\pm}2.18$ & $38.57{\pm}2.04$ & $14.58{\pm}0.28$ & $55.42{\pm}0.86$ & $56.14{\pm}0.36$ & $36.05{\pm}1.02$ & $8.93{\pm}0.65$ \\
 & Ref: CompSlot+C1~\cite{qian2024rethinking} & 6.19 & 2.91 & 92.9 & 0.17 & $63.08{\pm}0.46$ & $62.78{\pm}0.67$ & $43.91{\pm}0.29$ & $\mathbf{16.35{\pm}0.34}$ & $58.01{\pm}0.89$ & $58.77{\pm}0.73$ & $39.41{\pm}0.86$ & $9.05{\pm}0.32$ \\
 & \texttt{101} C1+C3 (Slots+Stat, Fwd) & 6.17 & 2.66 & 120.0 & 0.49 & $63.12{\pm}0.76$ & $63.08{\pm}1.72$ & $46.41{\pm}0.82$ & $\mathbf{16.35{\pm}1.11}$ & $\mathbf{60.45{\pm}1.17}$ & $\mathbf{60.16{\pm}1.33}$ & $42.83{\pm}1.50$ & $\mathbf{9.12{\pm}0.48}$ \\
 & \texttt{111-Id} Full SSR (Identity) & 6.17 & 2.69 & 97.4 & 0.24 & $60.86{\pm}1.67$ & $60.78{\pm}0.61$ & $43.01{\pm}0.47$ & $16.09{\pm}0.19$ & $57.86{\pm}0.38$ & $58.69{\pm}0.48$ & $39.57{\pm}0.54$ & $8.42{\pm}0.31$ \\
 & \textbf{\texttt{111} Full SSR (Sinkhorn)} & 6.17 & 2.73 & 157.2 & 0.87 & $60.49{\pm}0.77$ & $61.08{\pm}0.46$ & $42.71{\pm}0.57$ & $16.09{\pm}0.11$ & $57.97{\pm}0.79$ & $58.41{\pm}0.59$ & $39.48{\pm}0.79$ & $8.53{\pm}0.06$ \\
\midrule
\multirow{9}{*}{\shortstack[l]{\textbf{$T{=}8, 16{\times}16$}\\($2{,}048$ tok)}} & \texttt{000} Global Base (No Slots) & 3.54 & 5.15 & 251.3 & 0.07 & $59.42{\pm}1.91$ & $58.93{\pm}1.96$ & $39.30{\pm}1.18$ & $4.81{\pm}0.57$ & $56.81{\pm}0.22$ & $57.02{\pm}0.20$ & $36.96{\pm}0.23$ & $0.69{\pm}0.19$ \\
 & \texttt{001} C3-Only (Slots, Fwd) & 3.56 & 5.58 & 289.2 & 0.42 & $\mathbf{66.44{\pm}1.45}$ & $\mathbf{66.19{\pm}1.40}$ & $\mathbf{50.95{\pm}1.15}$ & $4.88{\pm}0.38$ & $62.33{\pm}0.39$ & $\mathbf{63.47{\pm}0.63}$ & $\mathbf{46.48{\pm}0.31}$ & $0.76{\pm}0.17$ \\
 & \texttt{011} C2+C3 (SSR-Lite, 512-D) & 3.56 & 5.58 & 330.5 & 0.79 & $64.22{\pm}1.32$ & $63.23{\pm}1.30$ & $47.10{\pm}1.53$ & $5.59{\pm}0.42$ & $60.50{\pm}1.17$ & $61.38{\pm}0.51$ & $44.22{\pm}0.99$ & $0.53{\pm}0.19$ \\
 & \texttt{110} C1+C2 (SSR w/o Slots) & 6.14 & 9.06 & 289.8 & 0.18 & $55.72{\pm}1.54$ & $56.53{\pm}0.90$ & $37.24{\pm}1.43$ & $14.58{\pm}0.23$ & $53.63{\pm}0.71$ & $55.27{\pm}0.93$ & $35.21{\pm}0.76$ & $8.84{\pm}0.49$ \\
 & Ref: All-Token w/ C1+C2 & 6.17 & 25.35 & 954.3 & 1.44 & $58.42{\pm}1.22$ & $58.86{\pm}0.85$ & $39.05{\pm}0.62$ & $14.98{\pm}0.22$ & $56.33{\pm}1.65$ & $58.20{\pm}1.77$ & $37.34{\pm}1.24$ & $9.39{\pm}0.48$ \\
 & Ref: CompSlot+C1~\cite{qian2024rethinking} & 6.19 & 10.06 & 303.0 & 0.22 & $64.52{\pm}0.89$ & $64.74{\pm}0.97$ & $47.15{\pm}1.16$ & $17.39{\pm}0.82$ & $60.54{\pm}0.91$ & $61.72{\pm}0.77$ & $42.53{\pm}0.59$ & $9.98{\pm}0.17$ \\
 & \texttt{101} C1+C3 (Slots+Stat, Fwd) & 6.17 & 9.82 & 307.9 & 0.52 & $66.22{\pm}0.78$ & $66.11{\pm}0.68$ & $49.93{\pm}0.70$ & $\mathbf{17.94{\pm}0.45}$ & $\mathbf{62.94{\pm}0.55}$ & $63.13{\pm}0.10$ & $46.17{\pm}0.32$ & $\mathbf{10.04{\pm}0.38}$ \\
 & \texttt{111-Id} Full SSR (Identity) & 6.17 & 9.86 & 300.8 & 0.31 & $63.82{\pm}1.39$ & $63.48{\pm}0.91$ & $45.69{\pm}0.76$ & $17.06{\pm}0.57$ & $61.07{\pm}0.70$ & $61.87{\pm}0.95$ & $42.77{\pm}0.70$ & $9.37{\pm}0.36$ \\
 & \textbf{\texttt{111} Full SSR (Sinkhorn)} & 6.17 & 9.89 & 345.6 & 0.89 & $63.71{\pm}2.01$ & $64.04{\pm}1.57$ & $45.47{\pm}1.43$ & $17.28{\pm}0.51$ & $61.23{\pm}1.10$ & $61.53{\pm}1.37$ & $43.06{\pm}1.07$ & $9.39{\pm}0.35$ \\
\bottomrule
\end{tabular*}}
\vspace{3pt}
{\fontsize{5.85pt}{7.0pt}\selectfont
\setlength{\tabcolsep}{1.2pt}
\renewcommand{\arraystretch}{0.90}
\begin{tabular*}{\textwidth}{@{\extracolsep{\fill}}ll rrrr@{}}
\toprule
\textbf{Regime (Sealed Test, $N{=}1{,}583$)} & \textbf{Paired Contrast ($3{,}000$ video-clustered draws)} & \textbf{$\Delta$Verb@1} & \textbf{$\Delta$Verb LP} & \textbf{$\Delta$CN-mAP} & \textbf{$\Delta$Joint@1} \\
\midrule
\multirow{7}{*}{\textbf{$T{=}8, 8{\times}8$} ($512$ tok)} & C3 on Global (\texttt{001 - 000}) & $\mathbf{+4.95\,[+2.72,+7.37]}$ & $\mathbf{+4.99\,[+2.74,+7.45]}$ & $\mathbf{+7.80\,[+6.51,+9.13]}$ & $+0.38\,[-0.11,+0.91]$ \\
 & \texttt{101 - All-Token w/ C1+C2} & $\mathbf{+5.03\,[+2.21,+7.73]}$ & $\mathbf{+4.02\,[+1.60,+6.40]}$ & $\mathbf{+6.78\,[+4.04,+8.96]}$ & $+0.19\,[-0.80,+1.20]$ \\
 & \texttt{101 - CompSlot+C1} & $\mathbf{+2.44\,[+0.36,+4.44]}$ & $+1.39\,[-0.51,+3.35]$ & $\mathbf{+3.42\,[+1.86,+5.11]}$ & $+0.06\,[-0.95,+1.20]$ \\
 & \texttt{111 - All-Token w/ C1+C2} & $\mathbf{+2.55\,[+0.25,+4.80]}$ & $\mathbf{+2.27\,[+0.04,+4.38]}$ & $\mathbf{+3.43\,[+2.45,+4.46]}$ & $-0.40\,[-1.60,+0.82]$ \\
 & C1 | C2+C3 (\texttt{111 - 011}) & $+0.57\,[-0.97,+2.15]$ & $+0.19\,[-1.26,+1.62]$ & $-0.56\,[-1.09,+0.01]$ & $\mathbf{+7.90\,[+6.70,+9.14]}$ \\
 & C2 | C1+C3 (\texttt{111 - 101}) & $\mathbf{-2.48\,[-5.01,-0.06]}$ & $-1.75\,[-4.23,+0.70]$ & $\mathbf{-3.35\,[-5.21,-1.05]}$ & $-0.59\,[-1.62,+0.38]$ \\
 & Sinkhorn vs.\ Identity (\texttt{111 - 111-Id}) & $+0.11\,[-1.12,+1.26]$ & $-0.27\,[-1.45,+0.82]$ & $-0.10\,[-0.49,+0.32]$ & $+0.11\,[-0.51,+0.72]$ \\
\midrule
\multirow{7}{*}{\textbf{$T{=}8, 16{\times}16$} ($2{,}048$ tok)} & C3 on Global (\texttt{001 - 000}) & $\mathbf{+5.52\,[+3.58,+7.41]}$ & $\mathbf{+6.44\,[+4.55,+8.47]}$ & $\mathbf{+9.52\,[+8.66,+10.39]}$ & $+0.06\,[-0.38,+0.51]$ \\
 & \texttt{101 - All-Token w/ C1+C2} & $\mathbf{+6.61\,[+4.34,+8.84]}$ & $\mathbf{+4.93\,[+2.59,+7.29]}$ & $\mathbf{+8.83\,[+7.62,+10.06]}$ & $+0.65\,[-0.44,+1.77]$ \\
 & \texttt{101 - CompSlot+C1} & $\mathbf{+2.40\,[+0.74,+4.11]}$ & $+1.41\,[-0.32,+3.22]$ & $\mathbf{+3.64\,[+2.64,+4.73]}$ & $+0.06\,[-0.78,+0.99]$ \\
 & \texttt{111 - All-Token w/ C1+C2} & $\mathbf{+4.91\,[+1.85,+8.02]}$ & $\mathbf{+3.33\,[+0.17,+6.87]}$ & $\mathbf{+5.73\,[+3.77,+8.20]}$ & $+0.00\,[-1.20,+1.33]$ \\
 & C1 | C2+C3 (\texttt{111 - 011}) & $+0.74\,[-0.57,+2.15]$ & $+0.15\,[-1.39,+1.71]$ & $\mathbf{-1.15\,[-1.60,-0.68]}$ & $\mathbf{+8.87\,[+7.58,+10.23]}$ \\
 & C2 | C1+C3 (\texttt{111 - 101}) & $-1.71\,[-3.75,+0.46]$ & $-1.60\,[-3.73,+0.69]$ & $\mathbf{-3.10\,[-4.56,-1.46]}$ & $-0.65\,[-1.62,+0.32]$ \\
 & Sinkhorn vs.\ Identity (\texttt{111 - 111-Id}) & $+0.17\,[-1.20,+1.52]$ & $-0.34\,[-1.71,+0.93]$ & $+0.29\,[-0.27,+0.82]$ & $+0.02\,[-0.55,+0.63]$ \\
\bottomrule
\end{tabular*}}
\end{table}

\begin{table}[!htbp]
\centering
\caption{\textbf{Complete Branch $\times$ Label-Task Ridge Linear Probe Matrix ($\alpha{=}1.0$) and Causal Stop-Gradient Contrasts} (3 seeds, sample SD; $3{,}000$-draw paired group bootstrap $95\%$ CIs). Top: per-branch Verb LP and Noun LP across $(z_b, z_o, z_c)$ and within-model branch contrasts. Bottom: causal paired contrasts toggling only $\mathrm{sg}[\cdot]$ in \cref{eq:compat_heads} on Full SSR (\texttt{111}).}
\label{tab:probe_matrix}
{\fontsize{6.3pt}{7.4pt}\selectfont
\setlength{\tabcolsep}{0pt}
\renewcommand{\arraystretch}{0.88}
\begin{tabular*}{\textwidth}{@{\extracolsep{\fill}}ll cccccc cc@{}}
\toprule
\textbf{Split} & \textbf{Model / Arm} & \textbf{Verb($z_b$)} & \textbf{Verb($z_o$)} & \textbf{Verb($z_c$)} & \textbf{Noun($z_b$)} & \textbf{Noun($z_o$)} & \textbf{Noun($z_c$)} & \textbf{$\Delta$Verb($z_b{-}z_o$)} & \textbf{$\Delta$Noun($z_o{-}z_b$)} \\
\midrule
\multirow{6}{*}{\textbf{SSv2 Val}} & \texttt{100} Global+C1 & $57.79{\pm}0.79$ & $19.13{\pm}0.55$ & $22.23{\pm}1.22$ & $7.81{\pm}1.09$ & $23.49{\pm}0.36$ & $19.35{\pm}0.32$ & $\mathbf{+38.66\,[+35.44,+41.88]}$ & $\mathbf{+15.69\,[+12.99,+18.31]}$ \\
 & All-Token+C1+C2 & $58.08{\pm}1.78$ & $19.31{\pm}0.44$ & $22.38{\pm}1.19$ & $8.25{\pm}1.12$ & $23.20{\pm}0.19$ & $19.24{\pm}0.52$ & $\mathbf{+38.77\,[+35.44,+42.03]}$ & $\mathbf{+14.95\,[+12.43,+17.50]}$ \\
 & CompSlot+C1~\cite{qian2024rethinking} & $60.86{\pm}1.12$ & $19.39{\pm}0.17$ & $21.72{\pm}1.38$ & $6.66{\pm}0.87$ & $23.34{\pm}0.06$ & $18.94{\pm}0.13$ & $\mathbf{+41.47\,[+38.29,+44.80]}$ & $\mathbf{+16.69\,[+14.10,+19.39]}$ \\
 & \textbf{\texttt{111} Full SSR} & $60.38{\pm}0.29$ & $19.35{\pm}0.39$ & $22.31{\pm}1.68$ & $10.88{\pm}0.69$ & $23.09{\pm}0.11$ & $19.13{\pm}0.52$ & $\mathbf{+41.03\,[+37.88,+44.03]}$ & $\mathbf{+12.21\,[+9.99,+14.58]}$ \\
 & \texttt{sg\_off\_noun} & $60.30{\pm}0.74$ & $18.87{\pm}0.48$ & $22.01{\pm}1.11$ & $11.80{\pm}0.80$ & $23.31{\pm}0.40$ & $19.13{\pm}0.42$ & $\mathbf{+41.44\,[+38.29,+44.51]}$ & $\mathbf{+11.51\,[+9.25,+13.87]}$ \\
 & \texttt{sg\_off\_both} & $59.79{\pm}0.06$ & $30.30{\pm}1.36$ & $28.49{\pm}0.78$ & $11.43{\pm}0.59$ & $21.31{\pm}0.48$ & $19.16{\pm}0.72$ & $\mathbf{+29.49\,[+26.38,+32.70]}$ & $\mathbf{+9.88\,[+7.66,+12.02]}$ \\
\midrule
\multirow{6}{*}{\textbf{ASM Val}} & \texttt{100} Global+C1 & $46.86{\pm}0.42$ & $32.19{\pm}0.13$ & $33.23{\pm}0.76$ & $23.48{\pm}0.64$ & $44.94{\pm}0.94$ & $31.24{\pm}0.84$ & $\mathbf{+14.67\,[+11.75,+17.49]}$ & $\mathbf{+21.46\,[+16.89,+25.92]}$ \\
 & All-Token+C1+C2 & $47.23{\pm}0.78$ & $31.59{\pm}1.43$ & $33.23{\pm}0.65$ & $24.03{\pm}0.22$ & $44.36{\pm}1.15$ & $30.69{\pm}0.60$ & $\mathbf{+15.64\,[+12.57,+18.71]}$ & $\mathbf{+20.33\,[+15.69,+24.75]}$ \\
 & CompSlot+C1~\cite{qian2024rethinking} & $48.98{\pm}1.12$ & $30.61{\pm}1.12$ & $32.66{\pm}0.97$ & $22.58{\pm}0.48$ & $44.71{\pm}0.79$ & $30.36{\pm}0.69$ & $\mathbf{+18.36\,[+14.67,+22.13]}$ & $\mathbf{+22.13\,[+17.41,+26.95]}$ \\
 & \textbf{\texttt{111} Full SSR} & $49.75{\pm}0.88$ & $31.11{\pm}0.73$ & $32.81{\pm}1.43$ & $26.85{\pm}0.17$ & $45.03{\pm}0.44$ & $31.29{\pm}0.71$ & $\mathbf{+18.64\,[+15.32,+22.16]}$ & $\mathbf{+18.19\,[+13.77,+22.58]}$ \\
 & \texttt{sg\_off\_noun} & $49.55{\pm}0.91$ & $31.39{\pm}0.43$ & $32.83{\pm}1.43$ & $26.85{\pm}1.12$ & $44.19{\pm}1.01$ & $31.21{\pm}0.42$ & $\mathbf{+18.16\,[+14.75,+21.71]}$ & $\mathbf{+17.34\,[+12.90,+22.03]}$ \\
 & \texttt{sg\_off\_both} & $50.17{\pm}1.43$ & $36.58{\pm}0.57$ & $36.13{\pm}0.71$ & $25.92{\pm}0.62$ & $43.59{\pm}0.97$ & $35.48{\pm}0.13$ & $\mathbf{+13.60\,[+9.93,+17.24]}$ & $\mathbf{+17.66\,[+13.55,+21.91]}$ \\
\midrule
\multirow{3}{*}{\textbf{SSv2 Test}} & All-Token+C1+C2 & $54.14{\pm}1.43$ & $16.13{\pm}0.39$ & $19.10{\pm}0.35$ & $3.71{\pm}0.73$ & $17.81{\pm}0.33$ & $14.68{\pm}0.41$ & $\mathbf{+38.01\,[+35.12,+40.81]}$ & $\mathbf{+14.11\,[+12.38,+15.90]}$ \\
 & \texttt{101} Slots+C1 & $57.86{\pm}0.35$ & $15.43{\pm}1.25$ & $19.77{\pm}0.46$ & $4.38{\pm}0.24$ & $17.94{\pm}0.06$ & $14.57{\pm}0.32$ & $\mathbf{+42.43\,[+39.84,+45.10]}$ & $\mathbf{+13.56\,[+11.92,+15.16]}$ \\
 & \textbf{\texttt{111} Full SSR} & $58.26{\pm}1.04$ & $15.35{\pm}0.64$ & $19.81{\pm}0.73$ & $4.55{\pm}0.82$ & $18.07{\pm}0.48$ & $14.51{\pm}0.37$ & $\mathbf{+42.91\,[+40.30,+45.69]}$ & $\mathbf{+13.52\,[+11.67,+15.43]}$ \\
\cmidrule(lr){1-10}
\multirow{3}{*}{\textbf{ASM Test}} & All-Token+C1+C2 & $44.19{\pm}0.59$ & $19.77{\pm}0.86$ & $25.12{\pm}1.24$ & $15.31{\pm}0.46$ & $33.83{\pm}0.50$ & $23.00{\pm}0.50$ & $\mathbf{+24.43\,[+21.59,+27.24]}$ & $\mathbf{+18.52\,[+15.19,+21.57]}$ \\
 & \texttt{101} Slots+C1 & $40.19{\pm}0.53$ & $19.74{\pm}1.04$ & $25.21{\pm}1.79$ & $15.99{\pm}1.18$ & $33.17{\pm}0.31$ & $22.97{\pm}0.32$ & $\mathbf{+20.46\,[+17.72,+23.29]}$ & $\mathbf{+17.18\,[+13.76,+20.26]}$ \\
 & \textbf{\texttt{111} Full SSR} & $44.74{\pm}0.23$ & $19.60{\pm}0.99$ & $25.08{\pm}1.15$ & $16.38{\pm}0.43$ & $33.89{\pm}0.49$ & $22.85{\pm}0.41$ & $\mathbf{+25.14\,[+22.14,+28.07]}$ & $\mathbf{+17.51\,[+14.35,+20.50]}$ \\
\bottomrule
\end{tabular*}}
\vspace{3pt}
{\fontsize{6.3pt}{7.4pt}\selectfont
\setlength{\tabcolsep}{0pt}
\renewcommand{\arraystretch}{0.88}
\begin{tabular*}{\textwidth}{@{\extracolsep{\fill}}ll cccccc@{}}
\toprule
\textbf{Split} & \textbf{Stop-Grad Contrast} & \textbf{$\Delta$Verb($z_b$)} & \textbf{$\Delta$Verb($z_o$)} & \textbf{$\Delta$Noun($z_b$)} & \textbf{$\Delta$Noun($z_o$)} & \textbf{$\Delta$Gap V} & \textbf{$\Delta$Gap N} \\
\midrule
\multirow{2}{*}{\textbf{SSv2 Val}} & \texttt{on - off\_noun} & $+0.07\,[-1.41,+1.48]$ & $+0.48\,[-0.48,+1.52]$ & $-0.92\,[-1.89,+0.04]$ & $-0.22\,[-0.78,+0.37]$ & $-0.41\,[-2.22,+1.37]$ & $+0.70\,[-0.37,+1.85]$ \\
 & \texttt{on - off\_both} & $+0.59\,[-1.00,+2.22]$ & $\mathbf{-10.95\,[-13.50,-8.32]}$ & $-0.55\,[-1.78,+0.78]$ & $\mathbf{+1.78\,[+0.33,+3.22]}$ & $\mathbf{+11.54\,[+8.55,+14.50]}$ & $\mathbf{+2.33\,[+0.22,+4.26]}$ \\
\cmidrule(lr){1-8}
\multirow{2}{*}{\textbf{ASM Val}} & \texttt{on - off\_noun} & $+0.20\,[-1.37,+1.72]$ & $-0.27\,[-1.92,+1.37]$ & $+0.00\,[-2.10,+1.95]$ & $+0.85\,[-0.67,+2.45]$ & $+0.47\,[-2.00,+2.82]$ & $+0.85\,[-1.20,+3.07]$ \\
 & \texttt{on - off\_both} & $-0.42\,[-2.54,+1.42]$ & $\mathbf{-5.46\,[-7.88,-2.99]}$ & $+0.92\,[-0.80,+2.67]$ & $+1.45\,[-0.62,+3.57]$ & $\mathbf{+5.04\,[+1.42,+8.56]}$ & $+0.52\,[-2.12,+3.17]$ \\
\bottomrule
\end{tabular*}}
\end{table}

\begin{table}[!htbp]
\centering
\caption{\textbf{8-Arm $2^3$ $\mathrm{C1}{\times}\mathrm{C2}{\times}\mathrm{C3}$ Factorial (\texttt{000}--\texttt{111}) and Reference Readout Arms Across SSv2 and Assembly101.} Development splits (SSv2: $3{,}570$ fit / $901$ validation; ASM101: $5{,}312$ fit / $1{,}336$ validation; 3 seeds, 40 epochs, sample SD). Arms without C1 evaluate noun/joint readouts from $z_b$ to quantify the role-separation gain of C1 ($z_o,z_c$). Pure joint omits compatibility logits.}
\label{tab:val_behavior_arms}
{\fontsize{6.2pt}{7.3pt}\selectfont
\setlength{\tabcolsep}{0pt}
\setlength{\aboverulesep}{1.1pt}
\setlength{\belowrulesep}{1.1pt}
\renewcommand{\arraystretch}{0.84}
\begin{tabular*}{\textwidth}{@{\extracolsep{\fill}}ll ccc c cccc ccc@{}}
\toprule
\textbf{Dataset} & \textbf{Readout Arm} & \textbf{C1} & \textbf{C2} & \textbf{C3} & \textbf{Params} & \textbf{Verb@1} & \textbf{Noun@1} & \textbf{Joint@1} & \textbf{Pure Joint} & \textbf{CN-mAP} & \textbf{Verb LP} & \textbf{Noun LP} \\
\midrule
\multirow{10}{*}{\textbf{SSv2}}
 & \texttt{000} Matched Global Base & \xmark & \xmark & \xmark & 3.53M & $57.71{\pm}1.11$ & $6.96{\pm}0.28$ & $5.55{\pm}0.38$ & $5.55{\pm}0.38$ & $38.01{\pm}0.90$ & $57.34{\pm}1.22$ & $8.32{\pm}0.62$ \\
 & \texttt{100} C1-Only (Static on Global) & \cmark & \xmark & \xmark & 6.14M & $56.64{\pm}1.29$ & $23.31{\pm}0.29$ & $15.32{\pm}0.33$ & $15.13{\pm}0.39$ & $37.77{\pm}1.17$ & $57.79{\pm}0.79$ & $\mathbf{23.49{\pm}0.36}$ \\
 & \texttt{010} C2-Only (Odd/Ev.\ on Global) & \xmark & \cmark & \xmark & 3.53M & $55.53{\pm}1.52$ & $6.66{\pm}0.22$ & $4.96{\pm}0.23$ & $4.96{\pm}0.23$ & $35.45{\pm}0.88$ & $55.16{\pm}1.83$ & $8.73{\pm}0.17$ \\
 & \texttt{001} C3-Only (Slots, No Diff) & \xmark & \xmark & \cmark & 3.56M & $\mathbf{60.34{\pm}0.39}$ & $6.55{\pm}0.22$ & $5.36{\pm}0.23$ & $5.36{\pm}0.23$ & $\mathbf{43.88{\pm}0.83}$ & $\mathbf{60.38{\pm}0.51}$ & $9.84{\pm}0.61$ \\
 & \texttt{110} C1+C2 (SSR w/o Slots) & \cmark & \cmark & \xmark & 6.14M & $53.90{\pm}2.10$ & $23.20{\pm}0.59$ & $14.21{\pm}0.87$ & $14.54{\pm}0.00$ & $35.19{\pm}1.54$ & $54.68{\pm}2.72$ & $23.27{\pm}0.23$ \\
 & \texttt{101} C1+C3 (SSR w/o Odd/Ev.\ Diff) & \cmark & \xmark & \cmark & 6.17M & $\mathbf{60.34{\pm}0.86}$ & $\mathbf{23.75{\pm}0.33}$ & $\mathbf{16.46{\pm}0.85}$ & $\mathbf{16.35{\pm}0.76}$ & $43.65{\pm}0.78$ & $60.08{\pm}0.72$ & $23.09{\pm}0.00$ \\
 & \texttt{011} C2+C3 (SSR-Lite w/o Static) & \xmark & \cmark & \cmark & 3.56M & $59.34{\pm}1.58$ & $6.84{\pm}0.34$ & $5.14{\pm}0.26$ & $5.14{\pm}0.26$ & $41.47{\pm}0.51$ & $59.08{\pm}0.86$ & $10.40{\pm}0.42$ \\
 & \textbf{\texttt{111} Full SSR (Ours: C1+C2+C3)} & \cmark & \cmark & \cmark & \textbf{6.17M} & $59.56{\pm}0.79$ & $22.79{\pm}0.23$ & $16.20{\pm}0.55$ & $\mathbf{16.35{\pm}0.76}$ & $40.37{\pm}0.40$ & $60.34{\pm}0.28$ & $23.05{\pm}0.13$ \\
 & Ref: All-Token w/ C1+C2 & \cmark & \cmark & \xmark\ ($T{\times}P$) & 6.19M & $57.12{\pm}0.45$ & $23.42{\pm}1.06$ & $15.32{\pm}1.17$ & $15.65{\pm}0.62$ & $38.23{\pm}0.76$ & $58.08{\pm}1.78$ & $23.20{\pm}0.19$ \\
 & Ref: Full SSR + Slot Regularizer & \cmark & \cmark & \cmark\ (+Aux) & 6.17M & $59.08{\pm}0.64$ & $23.01{\pm}0.51$ & $16.13{\pm}0.45$ & $16.17{\pm}0.71$ & $39.52{\pm}0.75$ & $59.01{\pm}0.17$ & $23.12{\pm}0.06$ \\
\midrule
\multirow{10}{*}{\textbf{ASM101}}
 & \texttt{000} Matched Global Base & \xmark & \xmark & \xmark & 2.27M & $44.71{\pm}0.98$ & $24.63{\pm}0.22$ & $13.70{\pm}0.59$ & $13.70{\pm}0.59$ & $26.22{\pm}0.70$ & $43.71{\pm}1.01$ & $30.41{\pm}0.65$ \\
 & \texttt{100} C1-Only (Static on Global) & \cmark & \xmark & \xmark & 4.25M & $47.11{\pm}0.89$ & $47.90{\pm}1.17$ & $25.12{\pm}1.67$ & $18.66{\pm}0.31$ & $29.29{\pm}0.44$ & $46.86{\pm}0.42$ & $44.94{\pm}0.94$ \\
 & \texttt{010} C2-Only (Odd/Ev.\ on Global) & \xmark & \cmark & \xmark & 2.27M & $44.61{\pm}0.74$ & $24.28{\pm}0.82$ & $13.62{\pm}0.76$ & $13.62{\pm}0.76$ & $26.59{\pm}0.44$ & $43.79{\pm}1.35$ & $30.49{\pm}1.34$ \\
 & \texttt{001} C3-Only (Slots, No Diff) & \xmark & \xmark & \cmark & 2.30M & $\mathbf{50.47{\pm}1.05}$ & $23.18{\pm}0.50$ & $14.10{\pm}0.28$ & $14.10{\pm}0.28$ & $\mathbf{31.44{\pm}0.26}$ & $48.48{\pm}0.46$ & $28.02{\pm}0.67$ \\
 & \texttt{110} C1+C2 (SSR w/o Slots) & \cmark & \cmark & \xmark & 4.25M & $46.78{\pm}2.84$ & $47.85{\pm}1.05$ & $24.68{\pm}1.95$ & $19.31{\pm}1.58$ & $29.63{\pm}0.93$ & $47.50{\pm}3.07$ & $44.66{\pm}1.22$ \\
 & \texttt{101} C1+C3 (SSR w/o Odd/Ev.\ Diff) & \cmark & \xmark & \cmark & 4.28M & $47.78{\pm}0.16$ & $\mathbf{48.20{\pm}0.39}$ & $26.30{\pm}0.95$ & $21.43{\pm}0.23$ & $30.51{\pm}0.50$ & $46.66{\pm}0.16$ & $44.81{\pm}0.50$ \\
 & \texttt{011} C2+C3 (SSR-Lite w/o Static) & \xmark & \cmark & \cmark & 2.30M & $50.15{\pm}0.52$ & $23.20{\pm}0.86$ & $14.57{\pm}0.26$ & $14.57{\pm}0.26$ & $30.64{\pm}1.20$ & $49.03{\pm}1.24$ & $29.34{\pm}0.64$ \\
 & \textbf{\texttt{111} Full SSR (Ours: C1+C2+C3)} & \cmark & \cmark & \cmark & \textbf{4.28M} & $49.58{\pm}0.64$ & $47.48{\pm}0.93$ & $\mathbf{27.00{\pm}1.15}$ & $\mathbf{22.36{\pm}0.83}$ & $30.98{\pm}0.37$ & $49.90{\pm}1.32$ & $\mathbf{45.18{\pm}0.61}$ \\
 & Ref: All-Token w/ C1+C2 & \cmark & \cmark & \xmark\ ($T{\times}P$) & 4.31M & $47.43{\pm}0.28$ & $47.75{\pm}0.30$ & $24.50{\pm}0.69$ & $20.13{\pm}0.90$ & $30.08{\pm}0.75$ & $47.23{\pm}0.78$ & $44.36{\pm}1.15$ \\
 & Ref: Full SSR + Slot Regularizer & \cmark & \cmark & \cmark\ (+Aux) & 4.28M & $50.25{\pm}0.11$ & $47.93{\pm}0.67$ & $26.42{\pm}1.06$ & $21.96{\pm}0.68$ & $31.33{\pm}0.12$ & $\mathbf{50.50{\pm}0.23}$ & $44.79{\pm}0.78$ \\
\bottomrule
\end{tabular*}}
\end{table}

\begin{table}[!htbp]
\centering
\caption{\textbf{Paired Bootstrap Contrasts for the $2^3$ $\mathrm{C1}{\times}\mathrm{C2}{\times}\mathrm{C3}$ Factorial (SSv2 and Assembly101).} Paired seed/group bootstrap ($3{,}000$ draws, 3 seeds, fixed gallery), reporting mean difference and $95\%$ CI in percentage points.}
\label{tab:val_behavior_contrasts}
{\fontsize{6.3pt}{7.4pt}\selectfont
\setlength{\tabcolsep}{0pt}
\setlength{\aboverulesep}{1.1pt}
\setlength{\belowrulesep}{1.1pt}
\renewcommand{\arraystretch}{0.84}
\begin{tabular*}{\textwidth}{@{\extracolsep{\fill}}ll rrrrrr@{}}
\toprule
\textbf{Split} & \textbf{Paired Contrast} & \textbf{$\Delta$Verb@1} & \textbf{$\Delta$CN-mAP} & \textbf{$\Delta$Noun@1} & \textbf{$\Delta$Joint@1} & \textbf{$\Delta$Pure Joint} & \textbf{$\Delta$Verb LP} \\
\midrule
\multirow{11}{*}{\textbf{SSv2}}
 & \texttt{100 - 000} (C1 on Glob.) & $-1.07\,[-3.70,+1.59]$ & $-0.23\,[-1.70,+1.45]$ & $+16.35\,[+13.80,+18.98]$ & $+9.77\,[+7.77,+11.88]$ & $+9.58\,[+7.44,+11.77]$ & $+0.44\,[-2.00,+2.96]$ \\
 & \texttt{111 - 011} (C1 | C2+C3) & $+0.22\,[-1.66,+2.22]$ & $-1.10\,[-1.91,-0.27]$ & $+15.95\,[+13.54,+18.50]$ & $+11.06\,[+9.10,+13.13]$ & $+11.21\,[+9.03,+13.47]$ & $+1.26\,[-0.59,+3.14]$ \\
 & \texttt{010 - 000} (C2 on Glob.) & $-2.18\,[-4.51,+0.11]$ & $-2.56\,[-3.56,-1.54]$ & $-0.30\,[-1.18,+0.67]$ & $-0.59\,[-1.55,+0.33]$ & $-0.59\,[-1.55,+0.33]$ & $-2.18\,[-4.70,+0.22]$ \\
 & \texttt{011 - 001} (C2 | C3) & $-1.00\,[-3.81,+1.78]$ & $-2.41\,[-3.53,-1.31]$ & $+0.30\,[-0.67,+1.26]$ & $-0.22\,[-1.11,+0.67]$ & $-0.22\,[-1.11,+0.67]$ & $-1.29\,[-3.77,+1.18]$ \\
 & \texttt{111 - 101} (C2 | C1+C3) & $-0.78\,[-3.26,+1.52]$ & $-3.28\,[-4.69,-1.94]$ & $-0.96\,[-2.15,+0.18]$ & $-0.26\,[-1.63,+1.04]$ & $+0.00\,[-1.22,+1.15]$ & $+0.26\,[-2.22,+2.77]$ \\
 & \texttt{001 - 000} (C3 on Glob.) & $+2.63\,[-0.22,+5.55]$ & $+5.87\,[+4.50,+7.23]$ & $-0.41\,[-1.22,+0.44]$ & $-0.18\,[-1.04,+0.70]$ & $-0.18\,[-1.04,+0.70]$ & $+3.03\,[+0.30,+5.81]$ \\
 & \texttt{011 - 010} (C3 | C2) & $+3.81\,[+1.33,+6.33]$ & $+6.03\,[+4.77,+7.22]$ & $+0.18\,[-0.74,+1.11]$ & $+0.18\,[-0.78,+1.11]$ & $+0.18\,[-0.78,+1.11]$ & $+3.92\,[+1.26,+6.51]$ \\
 & \texttt{111 - 110} (C3 | C1+C2) & $+5.66\,[+2.74,+8.62]$ & $+5.18\,[+3.09,+7.05]$ & $-0.41\,[-1.66,+0.81]$ & $+2.00\,[+0.30,+3.66]$ & $+1.81\,[+0.33,+3.22]$ & $+5.66\,[+2.03,+9.17]$ \\
 & \texttt{(111-101)-(110-100)} & $+1.96\,[-1.81,+5.77]$ & $-0.70\,[-2.96,+1.62]$ & $-0.85\,[-2.40,+0.67]$ & $+0.85\,[-1.07,+2.77]$ & $+0.59\,[-0.96,+2.15]$ & $+3.37\,[-0.59,+7.36]$ \\
 & \texttt{111 - All-Token} & $+2.44\,[-0.33,+5.14]$ & $+2.14\,[+0.94,+3.34]$ & $-0.63\,[-2.11,+0.81]$ & $+0.89\,[-1.11,+2.96]$ & $+0.70\,[-0.78,+2.22]$ & $+2.26\,[-0.78,+5.44]$ \\
 & \texttt{Reg.\ - 111} (Slot reg.) & $-0.48\,[-2.33,+1.41]$ & $-0.85\,[-1.48,-0.20]$ & $+0.22\,[-0.70,+1.22]$ & $-0.07\,[-1.04,+0.89]$ & $-0.18\,[-0.92,+0.56]$ & $-1.33\,[-2.92,+0.22]$ \\
\midrule
\multirow{11}{*}{\textbf{ASM}}
 & \texttt{100 - 000} (C1 on Glob.) & $+2.40\,[-0.30,+5.09]$ & $+3.07\,[+1.99,+4.16]$ & $+23.28\,[+19.01,+27.69]$ & $+11.43\,[+7.93,+15.04]$ & $+4.97\,[+1.12,+8.83]$ & $+3.14\,[+0.15,+6.06]$ \\
 & \texttt{111 - 011} (C1 | C2+C3) & $-0.57\,[-2.32,+1.30]$ & $+0.35\,[-0.95,+1.77]$ & $+24.28\,[+19.54,+29.02]$ & $+12.43\,[+8.83,+16.02]$ & $+7.78\,[+3.67,+11.98]$ & $+0.87\,[-1.62,+3.29]$ \\
 & \texttt{010 - 000} (C2 on Glob.) & $-0.10\,[-2.25,+2.02]$ & $+0.36\,[-0.45,+1.18]$ & $-0.35\,[-1.65,+0.97]$ & $-0.07\,[-1.42,+1.35]$ & $-0.07\,[-1.42,+1.35]$ & $+0.07\,[-2.69,+2.84]$ \\
 & \texttt{011 - 001} (C2 | C3) & $-0.32\,[-2.67,+2.15]$ & $-0.80\,[-2.22,+0.45]$ & $+0.02\,[-1.40,+1.45]$ & $+0.47\,[-0.87,+1.87]$ & $+0.47\,[-0.87,+1.87]$ & $+0.55\,[-2.27,+3.04]$ \\
 & \texttt{111 - 101} (C2 | C1+C3) & $+1.80\,[-0.37,+3.97]$ & $+0.48\,[-0.36,+1.34]$ & $-0.72\,[-2.35,+0.87]$ & $+0.70\,[-1.05,+2.32]$ & $+0.92\,[-0.97,+2.62]$ & $+3.24\,[+0.97,+5.54]$ \\
 & \texttt{001 - 000} (C3 on Glob.) & $+5.76\,[+3.14,+8.38]$ & $+5.21\,[+4.03,+6.42]$ & $-1.45\,[-2.84,-0.07]$ & $+0.40\,[-1.05,+1.87]$ & $+0.40\,[-1.05,+1.87]$ & $+4.77\,[+1.95,+7.56]$ \\
 & \texttt{011 - 010} (C3 | C2) & $+5.54\,[+2.87,+8.13]$ & $+4.05\,[+2.89,+5.15]$ & $-1.07\,[-2.82,+0.60]$ & $+0.95\,[-0.57,+2.52]$ & $+0.95\,[-0.57,+2.52]$ & $+5.24\,[+1.80,+8.36]$ \\
 & \texttt{111 - 110} (C3 | C1+C2) & $+2.79\,[-1.05,+6.84]$ & $+1.35\,[+0.31,+2.37]$ & $-0.37\,[-2.40,+1.70]$ & $+2.32\,[+0.07,+4.49]$ & $+3.04\,[+1.30,+4.82]$ & $+2.40\,[-1.07,+5.91]$ \\
 & \texttt{(111-101)-(110-100)} & $+2.12\,[-1.45,+6.11]$ & $+0.13\,[-0.79,+1.14]$ & $-0.67\,[-2.94,+1.72]$ & $+1.15\,[-1.42,+3.57]$ & $+0.27\,[-1.85,+2.32]$ & $+2.59\,[-0.82,+6.14]$ \\
 & \texttt{111 - All-Token} & $+2.15\,[-0.25,+4.49]$ & $+0.91\,[-0.28,+2.16]$ & $-0.27\,[-2.05,+1.52]$ & $+2.50\,[+0.47,+4.49]$ & $+2.22\,[+0.52,+3.87]$ & $+2.67\,[+0.32,+4.99]$ \\
 & \texttt{Reg.\ - 111} (Slot reg.) & $+0.67\,[-1.05,+2.40]$ & $+0.34\,[-0.25,+0.95]$ & $+0.45\,[-0.82,+1.77]$ & $-0.57\,[-2.12,+0.90]$ & $-0.40\,[-1.72,+0.92]$ & $+0.60\,[-1.35,+2.54]$ \\
\bottomrule
\end{tabular*}}
\end{table}

\begin{table}[!htbp]
\centering
\caption{\textbf{Part 2: Static Slot-Mask Routing and Forward Dynamics Target Specificity Arms Across SSv2 and Assembly101.} Development splits (SSv2: $3{,}570$ fit / $901$ validation; ASM101: $5{,}312$ fit / $1{,}336$ validation; 3 seeds, mean $\pm$ SD). Parameters match within the three static-routing arms ($6.71$M / $4.83$M) and within the three dynamics-target arms ($8.47$M / $6.59$M).}
\label{tab:val_routing_arms}
{\fontsize{6.4pt}{7.5pt}\selectfont
\setlength{\tabcolsep}{0pt}
\setlength{\aboverulesep}{1.2pt}
\setlength{\belowrulesep}{1.2pt}
\renewcommand{\arraystretch}{0.76}
\begin{tabular*}{\textwidth}{@{\extracolsep{\fill}}ll r rrrr rrr@{}}
\toprule
\textbf{Dataset} & \textbf{Routing / Target Arm} & \textbf{Params (M)} & \textbf{Verb@1} & \textbf{Noun@1} & \textbf{Joint@1} & \textbf{Pure Joint} & \textbf{CN-mAP} & \textbf{Verb LP} & \textbf{Noun LP} \\
\midrule
\multirow{6}{*}{\textbf{SSv2}}
 & Slot mask & 6.71 & $58.53 \pm 2.30$ & $22.23 \pm 0.39$ & $15.32 \pm 0.58$ & $15.35 \pm 0.45$ & $38.82 \pm 1.37$ & $59.08 \pm 1.20$ & $22.53 \pm 0.11$ \\
 & Uniform mask & 6.71 & $58.05 \pm 2.33$ & $22.38 \pm 1.08$ & $\mathbf{15.76 \pm 0.40}$ & $14.91 \pm 0.34$ & $38.86 \pm 1.39$ & $59.08 \pm 1.22$ & $21.86 \pm 0.22$ \\
 & Global static & 6.71 & $58.12 \pm 2.39$ & $\mathbf{23.09 \pm 1.07}$ & $15.58 \pm 0.36$ & $15.09 \pm 0.68$ & $38.87 \pm 1.39$ & $59.08 \pm 1.41$ & $22.27 \pm 0.45$ \\
\cmidrule(lr){2-10}
 & True target & 8.47 & $59.67 \pm 0.83$ & $22.27 \pm 0.50$ & $15.61 \pm 0.72$ & $14.87 \pm 0.33$ & $40.20 \pm 1.41$ & $59.67 \pm 1.51$ & $\mathbf{22.64 \pm 0.29}$ \\
 & State target & 8.47 & $59.01 \pm 1.52$ & $22.72 \pm 0.82$ & $15.69 \pm 0.74$ & $15.02 \pm 0.32$ & $40.18 \pm 1.12$ & $59.38 \pm 2.06$ & $22.31 \pm 0.51$ \\
 & Shuffled target & 8.47 & $\mathbf{59.82 \pm 1.24}$ & $22.42 \pm 1.09$ & $15.58 \pm 0.74$ & $\mathbf{15.39 \pm 0.74}$ & $\mathbf{40.32 \pm 1.05}$ & $\mathbf{60.04 \pm 1.50}$ & $22.53 \pm 0.33$ \\
\midrule
\multirow{6}{*}{\textbf{ASM101}}
 & Slot mask & 4.83 & $49.25 \pm 1.28$ & $46.33 \pm 1.13$ & $26.05 \pm 0.69$ & $22.28 \pm 0.26$ & $31.20 \pm 1.26$ & $49.35 \pm 0.44$ & $44.54 \pm 1.12$ \\
 & Uniform mask & 4.83 & $49.68 \pm 0.71$ & $\mathbf{47.80 \pm 0.53}$ & $26.65 \pm 0.52$ & $22.78 \pm 0.65$ & $31.44 \pm 1.06$ & $49.83 \pm 1.25$ & $44.31 \pm 0.20$ \\
 & Global static & 4.83 & $\mathbf{50.00 \pm 0.40}$ & $47.65 \pm 1.38$ & $\mathbf{26.75 \pm 0.69}$ & $21.56 \pm 1.01$ & $31.24 \pm 1.35$ & $\mathbf{50.02 \pm 0.70}$ & $43.51 \pm 1.12$ \\
\cmidrule(lr){2-10}
 & True target & 6.59 & $49.23 \pm 0.57$ & $46.98 \pm 0.58$ & $25.82 \pm 1.18$ & $22.16 \pm 1.31$ & $31.05 \pm 0.45$ & $48.20 \pm 0.81$ & $44.91 \pm 0.98$ \\
 & State target & 6.59 & $49.60 \pm 0.54$ & $46.31 \pm 0.44$ & $26.12 \pm 1.18$ & $\mathbf{22.80 \pm 1.31}$ & $\mathbf{31.69 \pm 0.59}$ & $48.35 \pm 0.49$ & $44.74 \pm 0.97$ \\
 & Shuffled target & 6.59 & $49.03 \pm 0.64$ & $47.26 \pm 0.43$ & $26.07 \pm 0.51$ & $22.33 \pm 0.99$ & $31.09 \pm 0.46$ & $48.35 \pm 0.67$ & $\mathbf{45.41 \pm 0.53}$ \\
\bottomrule
\end{tabular*}}
\end{table}

\begin{table}[!htbp]
\centering
\caption{\textbf{Part 2 Paired Bootstrap Contrasts for Static Mask Routing and Forward Target Specificity (SSv2 and Assembly101).} Paired seed/group bootstrap ($3{,}000$ draws, 3 seeds, fixed gallery), reporting mean difference and $95\%$ CI in percentage points.}
\label{tab:val_routing_contrasts}
{\fontsize{6.3pt}{7.4pt}\selectfont
\setlength{\tabcolsep}{0pt}
\setlength{\aboverulesep}{1.2pt}
\setlength{\belowrulesep}{1.2pt}
\renewcommand{\arraystretch}{0.84}
\begin{tabular*}{\textwidth}{@{\extracolsep{\fill}}ll rrrrrr@{}}
\toprule
\textbf{Dataset} & \textbf{Paired Contrast} & \textbf{$\Delta$Verb@1} & \textbf{$\Delta$CN-mAP} & \textbf{$\Delta$Noun@1} & \textbf{$\Delta$Joint@1} & \textbf{$\Delta$Pure Joint} & \textbf{$\Delta$Verb LP} \\
\midrule
\multirow{4}{*}{\textbf{SSv2}}
 & Slot mask $-$ global & $+0.41\ [-0.41,+1.18]$ & $-0.05\ [-0.11,+0.01]$ & $-0.85\ [-2.52,+0.85]$ & $-0.26\ [-1.66,+1.11]$ & $+0.26\ [-1.00,+1.52]$ & $+0.00\ [-0.44,+0.44]$ \\
 & Slot mask $-$ uniform & $+0.48\ [-0.11,+1.07]$ & $-0.04\ [-0.08,+0.00]$ & $-0.15\ [-1.59,+1.41]$ & $-0.44\ [-1.66,+0.85]$ & $+0.44\ [-0.70,+1.52]$ & $+0.00\ [-0.33,+0.33]$ \\
 & True $-$ state target & $+0.67\ [-0.70,+2.11]$ & $+0.02\ [-0.45,+0.49]$ & $-0.44\ [-1.11,+0.33]$ & $-0.07\ [-1.00,+0.78]$ & $-0.15\ [-1.07,+0.67]$ & $+0.30\ [-1.15,+1.74]$ \\
 & True $-$ shuffled target & $-0.15\ [-1.41,+1.15]$ & $-0.13\ [-0.70,+0.43]$ & $-0.15\ [-1.00,+0.63]$ & $+0.04\ [-0.67,+0.78]$ & $-0.52\ [-1.59,+0.52]$ & $-0.37\ [-1.66,+0.92]$ \\
\midrule
\multirow{4}{*}{\textbf{ASM101}}
 & Slot mask $-$ global & $-0.75\ [-2.10,+0.75]$ & $-0.04\ [-0.45,+0.36]$ & $-1.32\ [-3.77,+0.92]$ & $-0.70\ [-2.59,+1.02]$ & $+0.72\ [-1.40,+2.55]$ & $-0.67\ [-1.97,+0.52]$ \\
 & Slot mask $-$ uniform & $-0.42\ [-1.57,+0.85]$ & $-0.24\ [-0.55,+0.13]$ & $-1.47\ [-3.49,+0.37]$ & $-0.60\ [-2.25,+1.05]$ & $-0.50\ [-2.35,+1.15]$ & $-0.47\ [-1.90,+0.82]$ \\
 & True $-$ state target & $-0.37\ [-1.85,+1.15]$ & $-0.64\ [-1.23,-0.04]$ & $+0.67\ [-0.77,+2.02]$ & $-0.30\ [-1.72,+1.20]$ & $-0.65\ [-2.15,+0.92]$ & $-0.15\ [-1.67,+1.35]$ \\
 & True $-$ shuffled target & $+0.20\ [-1.32,+1.82]$ & $-0.04\ [-0.42,+0.33]$ & $-0.27\ [-1.80,+1.05]$ & $-0.25\ [-1.85,+1.37]$ & $-0.17\ [-1.35,+1.02]$ & $-0.15\ [-1.97,+1.67]$ \\
\bottomrule
\end{tabular*}}
\end{table}

\begin{table}[!htbp]
\centering
\caption{\textbf{Part 3: $3\times 2$ Spatial Allocation $\times$ Cross-Frame Binding Factorial Arms Across SSv2 and Assembly101.} Development splits (SSv2: $3{,}570$ fit / $901$ validation; ASM101: $5{,}312$ fit / $1{,}336$ validation; 3 seeds, mean $\pm$ SD) with a shared temporal suffix and identical training schedule.}
\label{tab:val_spatial_arms}
{\fontsize{6.4pt}{7.5pt}\selectfont
\setlength{\tabcolsep}{0pt}
\setlength{\aboverulesep}{1.2pt}
\setlength{\belowrulesep}{1.2pt}
\renewcommand{\arraystretch}{0.76}
\begin{tabular*}{\textwidth}{@{\extracolsep{\fill}}ll r rrrr rrr@{}}
\toprule
\textbf{Dataset} & \textbf{Spatial / Binding Arm} & \textbf{Params (M)} & \textbf{Verb@1} & \textbf{Noun@1} & \textbf{Joint@1} & \textbf{Pure Joint} & \textbf{CN-mAP} & \textbf{Verb LP} & \textbf{Noun LP} \\
\midrule
\multirow{6}{*}{\textbf{SSv2}}
 & Overlap / Identity & 6.17 & $59.16 \pm 0.91$ & $22.86 \pm 0.40$ & $\mathbf{16.32 \pm 0.59}$ & $15.95 \pm 0.85$ & $40.01 \pm 0.61$ & $60.16 \pm 0.44$ & $22.86 \pm 0.29$ \\
 & Overlap / Sinkhorn (SSR) & 6.17 & $59.56 \pm 0.79$ & $22.79 \pm 0.23$ & $16.20 \pm 0.55$ & $\mathbf{16.35 \pm 0.76}$ & $\mathbf{40.37 \pm 0.40}$ & $\mathbf{60.34 \pm 0.28}$ & $23.05 \pm 0.13$ \\
 & Softmax / Identity & 6.17 & $58.86 \pm 0.90$ & $23.12 \pm 0.34$ & $15.87 \pm 0.69$ & $16.09 \pm 0.99$ & $39.92 \pm 0.84$ & $59.12 \pm 0.93$ & $22.64 \pm 0.11$ \\
 & Softmax / Sinkhorn & 6.17 & $59.34 \pm 0.82$ & $22.97 \pm 0.40$ & $15.87 \pm 0.40$ & $16.17 \pm 1.01$ & $40.28 \pm 0.40$ & $59.38 \pm 1.42$ & $23.09 \pm 0.29$ \\
 & Query / Identity & 6.13 & $60.08 \pm 1.51$ & $\mathbf{23.16 \pm 0.61}$ & $16.20 \pm 1.02$ & $15.95 \pm 0.32$ & $39.61 \pm 1.21$ & $59.08 \pm 2.16$ & $\mathbf{23.46 \pm 0.57}$ \\
 & Query / Sinkhorn & 6.13 & $\mathbf{60.49 \pm 1.79}$ & $\mathbf{23.16 \pm 0.28}$ & $16.09 \pm 0.78$ & $16.09 \pm 0.29$ & $39.65 \pm 1.19$ & $59.38 \pm 2.23$ & $23.23 \pm 0.23$ \\
\midrule
\multirow{6}{*}{\textbf{ASM101}}
 & Overlap / Identity & 4.28 & $\mathbf{50.40 \pm 0.53}$ & $47.80 \pm 1.21$ & $26.82 \pm 0.97$ & $\mathbf{23.00 \pm 0.34}$ & $\mathbf{31.41 \pm 0.56}$ & $\mathbf{50.92 \pm 1.16}$ & $44.36 \pm 0.80$ \\
 & Overlap / Sinkhorn (SSR) & 4.28 & $49.58 \pm 0.64$ & $47.48 \pm 0.93$ & $\mathbf{27.00 \pm 1.15}$ & $22.36 \pm 0.83$ & $30.98 \pm 0.37$ & $49.90 \pm 1.32$ & $45.18 \pm 0.61$ \\
 & Softmax / Identity & 4.28 & $49.85 \pm 0.79$ & $47.75 \pm 0.42$ & $26.70 \pm 1.21$ & $22.03 \pm 0.85$ & $30.82 \pm 0.91$ & $49.88 \pm 1.01$ & $44.54 \pm 0.52$ \\
 & Softmax / Sinkhorn & 4.28 & $49.48 \pm 0.15$ & $47.70 \pm 0.62$ & $26.57 \pm 1.30$ & $22.16 \pm 0.52$ & $30.63 \pm 0.44$ & $49.55 \pm 1.19$ & $44.11 \pm 0.50$ \\
 & Query / Identity & 4.24 & $49.08 \pm 0.16$ & $48.05 \pm 0.37$ & $26.20 \pm 0.91$ & $21.96 \pm 0.57$ & $30.85 \pm 0.17$ & $49.88 \pm 0.28$ & $44.96 \pm 0.65$ \\
 & Query / Sinkhorn & 4.24 & $49.18 \pm 0.26$ & $\mathbf{48.18 \pm 0.62}$ & $26.25 \pm 0.78$ & $22.03 \pm 0.95$ & $31.08 \pm 0.59$ & $50.02 \pm 0.57$ & $\mathbf{45.33 \pm 0.38}$ \\
\bottomrule
\end{tabular*}}
\end{table}

\begin{table}[!htbp]
\centering
\caption{\textbf{Part 3 Paired Bootstrap Contrasts and Difference-in-Differences for Spatial Allocation $\times$ Binding (SSv2 and Assembly101).} Paired seed/group bootstrap ($3{,}000$ draws, 3 seeds, fixed gallery), reporting mean difference and $95\%$ CI in percentage points.}
\label{tab:val_spatial_contrasts}
{\fontsize{6.3pt}{7.4pt}\selectfont
\setlength{\tabcolsep}{0pt}
\setlength{\aboverulesep}{1.2pt}
\setlength{\belowrulesep}{1.2pt}
\renewcommand{\arraystretch}{0.84}
\begin{tabular*}{\textwidth}{@{\extracolsep{\fill}}ll rrrrrr@{}}
\toprule
\textbf{Dataset} & \textbf{Paired Contrast} & \textbf{$\Delta$Verb@1} & \textbf{$\Delta$CN-mAP} & \textbf{$\Delta$Noun@1} & \textbf{$\Delta$Joint@1} & \textbf{$\Delta$Pure Joint} & \textbf{$\Delta$Verb LP} \\
\midrule
\multirow{9}{*}{\textbf{SSv2}}
 & Overlap: binding & $+0.41\ [-0.81,+1.63]$ & $+0.36\ [-0.18,+0.96]$ & $-0.07\ [-0.70,+0.55]$ & $-0.11\ [-0.89,+0.67]$ & $+0.41\ [-0.30,+1.11]$ & $+0.18\ [-1.18,+1.55]$ \\
 & Softmax: binding & $+0.48\ [-0.78,+1.66]$ & $+0.36\ [-0.13,+0.83]$ & $-0.15\ [-0.70,+0.41]$ & $+0.00\ [-0.78,+0.74]$ & $+0.07\ [-0.44,+0.55]$ & $+0.26\ [-0.89,+1.52]$ \\
 & Query: binding & $+0.41\ [-0.55,+1.22]$ & $+0.04\ [-0.13,+0.20]$ & $+0.00\ [-0.48,+0.52]$ & $-0.11\ [-0.67,+0.44]$ & $+0.15\ [-0.22,+0.55]$ & $+0.30\ [-0.55,+1.11]$ \\
 & Identity: overlap $-$ softmax & $+0.30\ [-1.15,+1.81]$ & $+0.08\ [-0.49,+0.63]$ & $-0.26\ [-1.00,+0.48]$ & $+0.44\ [-0.55,+1.41]$ & $-0.15\ [-0.85,+0.59]$ & $+1.04\ [-0.67,+2.66]$ \\
 & Sinkhorn: overlap $-$ softmax & $+0.22\ [-1.26,+1.78]$ & $+0.09\ [-0.66,+0.73]$ & $-0.18\ [-0.89,+0.44]$ & $+0.33\ [-0.44,+1.15]$ & $+0.18\ [-0.67,+0.96]$ & $+0.96\ [-1.04,+3.11]$ \\
 & Identity: overlap $-$ query & $-0.92\ [-3.44,+1.44]$ & $+0.39\ [-1.32,+2.08]$ & $-0.30\ [-1.41,+0.85]$ & $+0.11\ [-1.30,+1.44]$ & $+0.00\ [-1.26,+1.29]$ & $+1.07\ [-1.89,+3.88]$ \\
 & Sinkhorn: overlap $-$ query & $-0.92\ [-3.66,+1.70]$ & $+0.72\ [-1.17,+2.31]$ & $-0.37\ [-1.55,+0.70]$ & $+0.11\ [-1.44,+1.52]$ & $+0.26\ [-1.00,+1.52]$ & $+0.96\ [-2.15,+3.77]$ \\
 & Interaction: overlap $-$ softmax & $-0.07\ [-1.63,+1.55]$ & $+0.01\ [-0.44,+0.45]$ & --- & --- & --- & --- \\
 & Interaction: overlap $-$ query & $+0.00\ [-1.44,+1.55]$ & $+0.33\ [-0.19,+0.85]$ & --- & --- & --- & --- \\
\midrule
\multirow{9}{*}{\textbf{ASM101}}
 & Overlap: binding & $-0.82\ [-2.10,+0.45]$ & $-0.43\ [-0.80,-0.07]$ & $-0.32\ [-1.27,+0.65]$ & $+0.17\ [-1.05,+1.52]$ & $-0.65\ [-1.80,+0.45]$ & $-1.02\ [-2.69,+0.47]$ \\
 & Softmax: binding & $-0.37\ [-1.52,+0.90]$ & $-0.19\ [-0.70,+0.35]$ & $-0.05\ [-1.17,+1.10]$ & $-0.12\ [-1.02,+0.82]$ & $+0.12\ [-0.85,+1.05]$ & $-0.32\ [-1.70,+1.02]$ \\
 & Query: binding & $+0.10\ [-1.27,+1.47]$ & $+0.23\ [-0.26,+0.72]$ & $+0.12\ [-0.92,+1.20]$ & $+0.05\ [-1.20,+1.35]$ & $+0.07\ [-0.97,+1.20]$ & $+0.15\ [-1.32,+1.65]$ \\
 & Identity: overlap $-$ softmax & $+0.55\ [-1.15,+2.37]$ & $+0.59\ [+0.06,+1.13]$ & $+0.05\ [-1.57,+1.80]$ & $+0.12\ [-1.27,+1.42]$ & $+0.97\ [-0.30,+2.17]$ & $+1.05\ [-0.40,+2.54]$ \\
 & Sinkhorn: overlap $-$ softmax & $+0.10\ [-1.35,+1.62]$ & $+0.35\ [-0.05,+0.77]$ & $-0.22\ [-1.30,+0.85]$ & $+0.42\ [-0.82,+1.62]$ & $+0.20\ [-1.05,+1.52]$ & $+0.35\ [-1.05,+1.80]$ \\
 & Identity: overlap $-$ query & $+1.32\ [-0.60,+3.39]$ & $+0.56\ [-0.41,+1.45]$ & $-0.25\ [-2.32,+1.70]$ & $+0.62\ [-0.92,+2.27]$ & $+1.05\ [-0.37,+2.52]$ & $+1.05\ [-1.02,+3.22]$ \\
 & Sinkhorn: overlap $-$ query & $+0.40\ [-1.70,+2.62]$ & $-0.10\ [-1.08,+0.95]$ & $-0.70\ [-2.75,+1.27]$ & $+0.75\ [-0.97,+2.47]$ & $+0.32\ [-1.22,+1.92]$ & $-0.12\ [-2.62,+2.40]$ \\
 & Interaction: overlap $-$ softmax & $-0.45\ [-2.22,+1.20]$ & $-0.23\ [-0.73,+0.27]$ & --- & --- & --- & --- \\
 & Interaction: overlap $-$ query & $-0.92\ [-2.77,+0.90]$ & $-0.66\ [-1.32,-0.05]$ & --- & --- & --- & --- \\
\bottomrule
\end{tabular*}}
\end{table}

\begin{table}[!htbp]
\centering
\caption{\textbf{Part 4: Slot-Count $K$ Sensitivity ($K \in \{2, 4, 6, 8, 12\}$) vs.\ No-Slot ($K{=}1$) and All-Token ($P{=}64$) Readouts Across SSv2 and Assembly101.} Development splits (SSv2: $N{=}901$; ASM101: $N{=}1{,}336$; 3 seeds, sample SD) under the locked Full SSR (\texttt{111}: C1+C2+C3) protocol. Default $K{=}6$ matches the 6-query capacity of \texttt{MultiQuery-AttnPool} and \texttt{CompSlot}. Every $K \ge 2$ improves over $K{=}1$ (\texttt{110}), while $K{=}4$ / $K{=}2$ reach slightly higher point estimates on several metrics, $K{=}6 - \text{All-Token}$ CIs span zero on SSv2 Verb@1 and ASM101 CN-mAP, and internal adjacent contrasts ($K{=}6 - K{=}4$, $K{=}6 - K{=}8$) have $95\%$ CIs spanning zero.}
\label{tab:val_slot_count}
{\fontsize{6.4pt}{7.5pt}\selectfont
\setlength{\tabcolsep}{0pt}
\setlength{\aboverulesep}{1.1pt}
\setlength{\belowrulesep}{1.1pt}
\renewcommand{\arraystretch}{0.76}
\begin{tabular*}{\textwidth}{@{\extracolsep{\fill}}ll r rrrr rrr@{}}
\toprule
\textbf{Dataset} & \textbf{Slot Bottleneck Capacity ($K$)} & \textbf{Params (M)} & \textbf{Verb@1} & \textbf{Joint@1} & \textbf{Pure Joint} & \textbf{CN-R@1} & \textbf{CN-mAP} & \textbf{Verb LP} & \textbf{Noun LP} \\
\midrule
\multirow{7}{*}{\textbf{SSv2}}
 & $K{=}1$: \texttt{110} No-Slot Global Pool (w/ C1+C2) & 6.14 & $53.90{\pm}2.10$ & $14.21{\pm}0.87$ & $14.54{\pm}0.00$ & $45.99{\pm}1.52$ & $35.19{\pm}1.54$ & $54.68{\pm}2.72$ & $\mathbf{23.27{\pm}0.23}$ \\
 & $K{=}2$: Full SSR ($2$ Overlapping Slots) & 6.02 & $59.01{\pm}0.94$ & $16.13{\pm}0.45$ & $16.17{\pm}0.36$ & $52.13{\pm}0.06$ & $40.22{\pm}0.84$ & $60.01{\pm}1.11$ & $23.16{\pm}0.06$ \\
 & $K{=}4$: Full SSR ($4$ Overlapping Slots) & 6.09 & $\mathbf{60.41{\pm}0.83}$ & $\mathbf{16.46{\pm}0.17}$ & $16.24{\pm}0.68$ & $51.61{\pm}1.45$ & $\mathbf{40.53{\pm}0.56}$ & $60.30{\pm}0.36$ & $23.01{\pm}0.17$ \\
 & \textbf{$K{=}6$: \texttt{111} Full SSR (Default)} & \textbf{6.17} & $59.56{\pm}0.79$ & $16.20{\pm}0.55$ & $16.35{\pm}0.76$ & $\mathbf{52.76{\pm}0.13}$ & $40.37{\pm}0.40$ & $60.34{\pm}0.28$ & $23.05{\pm}0.13$ \\
 & $K{=}8$: Full SSR ($8$ Overlapping Slots) & 6.24 & $59.97{\pm}0.94$ & $16.06{\pm}0.28$ & $\mathbf{16.46{\pm}0.34}$ & $51.24{\pm}1.78$ & $40.43{\pm}0.80$ & $\mathbf{61.19{\pm}1.30}$ & $22.86{\pm}0.33$ \\
 & $K{=}12$: Full SSR ($12$ Overlapping Slots) & 6.39 & $59.01{\pm}0.74$ & $16.17{\pm}0.13$ & $16.43{\pm}0.58$ & $52.02{\pm}0.46$ & $40.22{\pm}0.22$ & $60.38{\pm}0.77$ & $22.83{\pm}0.23$ \\
 & $P{=}64$: All-Token w/ C1+C2 (No Slot Bottleneck) & 6.19 & $57.12{\pm}0.45$ & $15.32{\pm}1.17$ & $15.65{\pm}0.62$ & $49.20{\pm}1.34$ & $38.23{\pm}0.76$ & $58.08{\pm}1.78$ & $23.20{\pm}0.19$ \\
\midrule
\multirow{7}{*}{\textbf{ASM101}}
 & $K{=}1$: \texttt{110} No-Slot Global Pool (w/ C1+C2) & 4.25 & $46.78{\pm}2.84$ & $24.68{\pm}1.95$ & $19.31{\pm}1.58$ & $36.33{\pm}0.66$ & $29.63{\pm}0.93$ & $47.50{\pm}3.07$ & $44.66{\pm}1.22$ \\
 & $K{=}2$: Full SSR ($2$ Overlapping Slots) & 4.13 & $49.73{\pm}1.63$ & $26.60{\pm}1.07$ & $\mathbf{22.58{\pm}0.55}$ & $39.42{\pm}0.92$ & $\mathbf{31.51{\pm}0.03}$ & $50.10{\pm}1.53$ & $45.08{\pm}0.98$ \\
 & $K{=}4$: Full SSR ($4$ Overlapping Slots) & 4.21 & $\mathbf{49.80{\pm}0.51}$ & $\mathbf{27.10{\pm}0.60}$ & $22.48{\pm}0.57$ & $\mathbf{40.14{\pm}0.88}$ & $31.42{\pm}0.12$ & $\mathbf{50.35{\pm}0.65}$ & $44.59{\pm}0.95$ \\
 & \textbf{$K{=}6$: \texttt{111} Full SSR (Default)} & \textbf{4.28} & $49.58{\pm}0.64$ & $27.00{\pm}1.15$ & $22.36{\pm}0.83$ & $39.14{\pm}0.50$ & $30.98{\pm}0.37$ & $49.90{\pm}1.32$ & $\mathbf{45.18{\pm}0.61}$ \\
 & $K{=}8$: Full SSR ($8$ Overlapping Slots) & 4.35 & $49.60{\pm}0.41$ & $26.52{\pm}1.58$ & $21.93{\pm}0.82$ & $40.04{\pm}0.32$ & $31.12{\pm}0.28$ & $50.05{\pm}0.64$ & $44.44{\pm}0.75$ \\
 & $K{=}12$: Full SSR ($12$ Overlapping Slots) & 4.50 & $49.55{\pm}0.59$ & $26.65{\pm}1.30$ & $21.88{\pm}1.06$ & $39.91{\pm}0.55$ & $31.36{\pm}0.40$ & $50.30{\pm}0.86$ & $44.64{\pm}0.48$ \\
 & $P{=}64$: All-Token w/ C1+C2 (No Slot Bottleneck) & 4.31 & $47.43{\pm}0.28$ & $24.50{\pm}0.69$ & $20.13{\pm}0.90$ & $37.64{\pm}0.50$ & $30.08{\pm}0.75$ & $47.23{\pm}0.78$ & $44.36{\pm}1.15$ \\
\bottomrule
\end{tabular*}}
\vspace{2pt}

{\fontsize{6.3pt}{7.4pt}\selectfont
\setlength{\tabcolsep}{0pt}
\setlength{\aboverulesep}{1.1pt}
\setlength{\belowrulesep}{1.1pt}
\renewcommand{\arraystretch}{0.84}
\begin{tabular*}{\textwidth}{@{\extracolsep{\fill}}ll rrrrrr@{}}
\toprule
\textbf{Split} & \textbf{Paired Contrast ($3{,}000$)} & \textbf{$\Delta$Verb@1} & \textbf{$\Delta$CN-R@1} & \textbf{$\Delta$CN-mAP} & \textbf{$\Delta$Joint@1} & \textbf{$\Delta$Pure Joint} & \textbf{$\Delta$Verb LP} \\
\midrule
\multirow{4}{*}{\textbf{SSv2}}
 & $K{=}6 - K{=}1$ (\texttt{110}) & $\mathbf{+5.66\,[+2.74,+8.62]}$ & $\mathbf{+6.77\,[+3.51,+9.88]}$ & $\mathbf{+5.18\,[+3.09,+7.05]}$ & $\mathbf{+2.00\,[+0.30,+3.66]}$ & $\mathbf{+1.81\,[+0.33,+3.22]}$ & $\mathbf{+5.66\,[+2.03,+9.17]}$ \\
 & $K{=}6 - P{=}64$ All-Tok. & $+2.44\,[-0.33,+5.14]$ & $\mathbf{+3.55\,[+0.67,+6.44]}$ & $\mathbf{+2.14\,[+0.94,+3.34]}$ & $+0.89\,[-1.11,+2.96]$ & $+0.70\,[-0.78,+2.22]$ & $+2.26\,[-0.78,+5.44]$ \\
 & $K{=}6 - K{=}4$ Slots & $-0.85\,[-2.37,+0.67]$ & $+1.15\,[-1.18,+3.55]$ & $-0.16\,[-0.93,+0.58]$ & $-0.26\,[-1.29,+0.70]$ & $+0.11\,[-0.74,+0.96]$ & $+0.04\,[-1.59,+1.63]$ \\
 & $K{=}6 - K{=}8$ Slots & $-0.41\,[-2.11,+1.29]$ & $+1.52\,[-1.22,+4.07]$ & $-0.06\,[-0.73,+0.53]$ & $+0.15\,[-0.74,+1.11]$ & $-0.11\,[-0.92,+0.74]$ & $-0.85\,[-2.89,+1.18]$ \\
\midrule
\multirow{4}{*}{\textbf{ASM}}
 & $K{=}6 - K{=}1$ (\texttt{110}) & $+2.79\,[-1.05,+6.84]$ & $\mathbf{+2.81\,[+0.39,+5.44]}$ & $\mathbf{+1.35\,[+0.31,+2.37]}$ & $\mathbf{+2.32\,[+0.07,+4.49]}$ & $\mathbf{+3.04\,[+1.30,+4.82]}$ & $+2.40\,[-1.07,+5.91]$ \\
 & $K{=}6 - P{=}64$ All-Tok. & $+2.15\,[-0.25,+4.49]$ & $+1.50\,[-0.85,+3.90]$ & $+0.91\,[-0.28,+2.16]$ & $\mathbf{+2.50\,[+0.47,+4.49]}$ & $\mathbf{+2.22\,[+0.52,+3.87]}$ & $\mathbf{+2.67\,[+0.32,+4.99]}$ \\
 & $K{=}6 - K{=}4$ Slots & $-0.22\,[-1.80,+1.30]$ & $-1.01\,[-3.41,+1.47]$ & $-0.44\,[-1.06,+0.15]$ & $-0.10\,[-1.55,+1.35]$ & $-0.12\,[-1.27,+1.05]$ & $-0.45\,[-2.12,+1.15]$ \\
 & $K{=}6 - K{=}8$ Slots & $-0.02\,[-1.80,+1.80]$ & $-0.90\,[-3.23,+1.32]$ & $-0.14\,[-0.83,+0.50]$ & $+0.47\,[-0.85,+1.82]$ & $+0.42\,[-0.67,+1.55]$ & $-0.15\,[-2.07,+1.72]$ \\
\bottomrule
\end{tabular*}}
\end{table}

\begin{table}[!htbp]
\centering
\caption{\textbf{C3 fixed spatial pooling controls ($K{=}6$, fresh 3-seed control suite, sample SD, \texttt{fit} $\to$ \texttt{val}).} Fixed random partitions (\texttt{rand6\_identity}) and fixed $3{\times}2$ spatial grid pooling (\texttt{grid6\_identity}) underperform learned slot assignments (\texttt{query\_mha\_sinkhorn}, \texttt{overlap\_gru\_sinkhorn}) across both datasets.}
\label{tab:c3_pooling_controls}
{\fontsize{6.8pt}{8.2pt}\selectfont
\renewcommand{\arraystretch}{0.96}
\setlength{\tabcolsep}{0pt}
\begin{tabular*}{\textwidth}{@{\extracolsep{\fill}}ll ccccc@{}}
\toprule
\textbf{Dataset} & \textbf{C3 Spatial Assignment ($K{=}6$)} & \textbf{Verb@1} & \textbf{Verb LP} & \textbf{CN-mAP} & \textbf{Noun@1} & \textbf{Joint@1} \\
\midrule
\multirow{4}{*}{\textbf{SSv2}} & \texttt{rand6\_identity} (Fixed Random Subsets) & $53.24\pm0.56$ & $53.46\pm1.16$ & $32.02\pm1.20$ & $23.05\pm0.26$ & $14.10\pm0.33$ \\
 & \texttt{grid6\_identity} (Fixed $3{\times}2$ Grid) & $56.05\pm2.07$ & $56.90\pm0.96$ & $34.77\pm1.69$ & $\mathbf{23.31\pm0.40}$ & $15.35\pm0.36$ \\
 & \texttt{query\_mha\_sinkhorn} (Shared-Query Slots) & $\mathbf{60.49\pm1.79}$ & $59.45\pm2.33$ & $39.63\pm1.19$ & $23.05\pm0.56$ & $16.09\pm1.11$ \\
 & \textbf{\texttt{overlap\_gru\_sinkhorn} (Full SSR)} & $59.60\pm0.99$ & $\mathbf{60.38\pm0.29}$ & $\mathbf{40.37\pm0.41}$ & $22.75\pm0.29$ & $\mathbf{16.17\pm0.72}$ \\
\midrule
\multirow{4}{*}{\textbf{ASM101}} & \texttt{rand6\_identity} (Fixed Random Subsets) & $46.41\pm0.15$ & $47.46\pm0.27$ & $27.37\pm0.65$ & $46.91\pm0.56$ & $24.70\pm0.39$ \\
 & \texttt{grid6\_identity} (Fixed $3{\times}2$ Grid) & $46.38\pm1.26$ & $47.58\pm1.33$ & $27.98\pm0.51$ & $46.86\pm0.61$ & $23.75\pm0.38$ \\
 & \texttt{query\_mha\_sinkhorn} (Shared-Query Slots) & $49.68\pm0.98$ & $\mathbf{50.22\pm0.86}$ & $\mathbf{31.22\pm0.75}$ & $\mathbf{48.03\pm0.75}$ & $\mathbf{26.65\pm1.31}$ \\
 & \textbf{\texttt{overlap\_gru\_sinkhorn} (Full SSR)} & $\mathbf{49.80\pm1.07}$ & $49.75\pm0.88$ & $30.97\pm0.54$ & $47.28\pm0.62$ & $26.60\pm0.89$ \\
\bottomrule
\end{tabular*}}
\end{table}

\begin{table}[!htbp]
\centering
\caption{\textbf{Standalone stop-gradient ablation in C1 compatibility gates (fresh 3-seed control suite, sample SD, \texttt{fit} $\to$ \texttt{val}; full cross-branch probe matrix in \cref{tab:probe_matrix}).} Removing only $\mathrm{sg}[z_b]$ in $C_n$ (\texttt{sg\_off\_noun}) is near-neutral, whereas removing all $\mathrm{sg}$ gates (\texttt{sg\_off\_both}) degrades SSv2 Noun@1, Joint@1, Noun LP, and CN-mAP.}
\label{tab:sg_ablation}
{\fontsize{6.8pt}{8.2pt}\selectfont
\renewcommand{\arraystretch}{0.96}
\setlength{\tabcolsep}{0pt}
\begin{tabular*}{\textwidth}{@{\extracolsep{\fill}}ll cccccc@{}}
\toprule
\textbf{Dataset} & \textbf{Stop-Gradient Setting} & \textbf{Verb@1} & \textbf{Verb LP} & \textbf{CN-mAP} & \textbf{Noun@1} & \textbf{Noun LP} & \textbf{Joint@1} \\
\midrule
\multirow{3}{*}{\textbf{SSv2}} & \textbf{\texttt{sg\_on} (Full SSR)} & $59.60\pm0.99$ & $\mathbf{60.38\pm0.29}$ & $40.37\pm0.41$ & $22.75\pm0.29$ & $23.09\pm0.11$ & $16.17\pm0.72$ \\
 & \texttt{sg\_off\_noun} (no $\mathrm{sg}[z_b]$) & $59.82\pm0.67$ & $60.30\pm0.74$ & $\mathbf{40.62\pm0.29}$ & $\mathbf{22.83\pm0.17}$ & $\mathbf{23.31\pm0.40}$ & $\mathbf{16.24\pm0.32}$ \\
 & \texttt{sg\_off\_both} (no $\mathrm{sg}$) & $\mathbf{60.23\pm0.83}$ & $59.79\pm0.06$ & $39.40\pm0.54$ & $20.05\pm0.83$ & $21.31\pm0.48$ & $14.02\pm0.61$ \\
\midrule
\multirow{3}{*}{\textbf{ASM101}} & \textbf{\texttt{sg\_on} (Full SSR)} & $49.80\pm1.07$ & $49.75\pm0.88$ & $30.97\pm0.54$ & $47.28\pm0.62$ & $\mathbf{45.03\pm0.44}$ & $26.60\pm0.89$ \\
 & \texttt{sg\_off\_noun} (no $\mathrm{sg}[z_b]$) & $49.80\pm1.16$ & $49.55\pm0.91$ & $31.09\pm0.22$ & $\mathbf{48.38\pm1.35}$ & $44.19\pm1.01$ & $\mathbf{27.35\pm0.96}$ \\
 & \texttt{sg\_off\_both} (no $\mathrm{sg}$) & $\mathbf{50.57\pm0.83}$ & $\mathbf{50.17\pm1.43}$ & $\mathbf{31.26\pm0.55}$ & $47.93\pm0.58$ & $43.59\pm0.97$ & $26.80\pm0.42$ \\
\bottomrule
\end{tabular*}}
\end{table}

\begin{table}[!htbp]
\centering
\caption{\textbf{Raw-RGB vs.\ cached-token temporal reversal on 200 SSv2 validation clips (InternVideo2-1B, 3 seeds, sample SD).} Token cosine between RGB-reversed and forward clips is $0.4117$ (vs.\ $0.6376$ between RGB-reversed and cached-token-reversed clips). \textbf{FlipCos} measures $\cos(z_{\mathrm{dir}}(X_{\mathrm{rev}}), -z_{\mathrm{dir}}(X_{\mathrm{fwd}}))$ ($z_b$ itself for \texttt{000} and \texttt{101}); \textbf{PredSame} is the fraction of unchanged top-1 verb predictions.}
\label{tab:rgb_reversal}
{\fontsize{7pt}{8.4pt}\selectfont
\renewcommand{\arraystretch}{1.04}
\setlength{\tabcolsep}{0pt}
\begin{tabular*}{\textwidth}{@{\extracolsep{\fill}}lcccc@{}}
\toprule
\textbf{Model} & \textbf{FlipCos (Cached Tok)} & \textbf{FlipCos (Raw RGB)} & \textbf{PredSame (Cached Tok)} & \textbf{PredSame (Raw RGB)} \\
\midrule
\texttt{000} (Global) & $-0.503\pm0.003$ & $-0.558\pm0.005$ & $19.83\pm1.61\%$ & $23.67\pm3.18\%$ \\
\texttt{101} (C1+C3) & $-0.486\pm0.008$ & $-0.520\pm0.005$ & $27.00\pm2.00\%$ & $26.83\pm3.21\%$ \\
\textbf{\texttt{111} (Full SSR)} & $\mathbf{+1.000\pm0.000}$ & $\mathbf{+0.206\pm0.025}$ & $\mathbf{0.83\pm0.29\%}$ & $\mathbf{16.33\pm1.04\%}$ \\
\bottomrule
\end{tabular*}}
\end{table}

\FloatBarrier

\section{Single-vector slot baselines and cross-backbone details}
\label{app:single_vec}
Alongside our multi-branch SSR validation and holdout suites, we benchmarked single-vector slot readouts (SlotDiff-1Vec, $5.148\text{M}$ trainable / $7.588\text{M}$ stored parameters on SSv2 and $3.892\text{M}$ / $4.989\text{M}$ on Assembly101) across single-vector shared-$z$ protocols and Sth-com:
\begin{itemize}[leftmargin=12pt,itemsep=1pt,topsep=2pt]
    \item \textbf{Single-vector shared-$z$ baseline before and after quarantine (\cref{tab:shared,tab:paired,tab:cost}):} When restricting the readout to $z \in \mathbb{R}^{256}$, SlotDiff-1Vec, CompSlot-Ord, and Overlap-Ord improve over Global Pooling and All-Token on verb classification and cross-noun retrieval across both initial ($N{=}6{,}175$) and quarantined ($N{=}6{,}054$) SSv2 and Assembly101 with fewer trainable parameters ($3.94$M--$5.15$M vs.\ $7.00$M for All-Token on SSv2) and $0.253$--$0.264$ ms/clip cached-token latency.
    \item \textbf{$3{\times}3$ spatial $\times$ temporal operator factorial with three reference readouts (12 rows) and cached-token reversal (\cref{tab:reversal,tab:factorial}):} Crossing No-Slot, SlotDiff-Id-1Vec, and SlotDiff-1Vec with symmetric averaging ($\frac{1}{2}(\tilde{s}_{t+1}+s_t)$), ordered concatenation ($[s_t;\tilde{s}_{t+1}]$), and odd-symmetric differencing ($\tilde{s}_{t+1}-s_t$) shows that on SSv2 65-way zero-shot cached-token reversal ($N{=}329$ reversible clips, \cref{tab:reversal}), No-Slot/Odd reaches $17.53\%$, Global-MultiDiff reaches $11.55\%$, and symmetric slots reach $14.79\%$--$14.99\%$ ($9.32\%$ Pure No-Slot), whereas learned slots with odd differencing reach $32.83\%$ Top-1 ($59.47\%$ Top-5) for SlotDiff-Id-1Vec and $29.99\%$ Top-1 ($56.53\%$ Top-5) for SlotDiff-1Vec.
    \item \textbf{Quarantined 77.5K and full 79.5K Sth-com system comparison with per-clip CIs (\cref{tab:legacy}):} \Cref{tab:legacy} reports both the duplicate-quarantined $77{,}492$-clip Sth-com split ($0$ cross-partition duplicates: \texttt{SSR-Static} $43.11\pm 1.11\%$ CW-Val HM, $24.96\pm 1.06$ CW AUC, $33.26\pm 0.92\%$ OW-Val HM vs.\ $40.99\%$ No-Slot+Stat, $38.25\%$ C2C+Stat, $38.21\%$ Token-JEPA+Stat; paired $\Delta\text{CW-Val HM}{=}{+}2.12$ $[+1.70, +2.53]$ vs.\ No-Slot+Stat) and the full $79{,}465$-clip reproduction with saved per-clip logits (\texttt{SSR-Static} $45.56\pm 0.58\%$ vs.\ $43.14\%$ Token-JEPA+Stat and $42.90\%$ No-Slot+Stat). Closed-World restricts candidate pairs to $\mathcal{Y}_{\mathrm{seen}} \cup \mathcal{Y}_{\mathrm{unseen}}$ (Open-World scores all $V{\times}O$ pairs) with $\log p(v) + 0.85\log p(o) + b\cdot\mathbb{I}[(v,o)\in\mathcal{Y}_{\mathrm{unseen}}]$.
\end{itemize}
\begin{table}[!htbp]
\centering
\caption{\textbf{Single-Vector Shared-$z$ Baseline Comparison Before and After Duplicate Quarantine} (3 seeds, 40 epochs, sample SD; identical frozen $T{=}4, 8{\times}8$ inputs and linear heads). For SSv2 we report both the initial archive ($N{=}6{,}175$: $3{,}642$ \texttt{fit} / $917$ \texttt{val} / $1{,}616$ \texttt{test}) and the post-quarantine clean archive ($N{=}6{,}054$: $3{,}570$ / $901$ / $1{,}583$ after removing $121$ duplicate clips across $56$ RGB-hash components, including $14$ cross-partition components; \cref{tab:provenance_audit}).}
\label{tab:shared}
{\fontsize{6.6pt}{7.8pt}\selectfont
\setlength{\tabcolsep}{0pt}
\renewcommand{\arraystretch}{0.92}
\begin{tabular*}{\textwidth}{@{\extracolsep{\fill}}ll rrrrr@{}}
\toprule
\textbf{Dataset \& Split Archive} & \textbf{Single-Vector Readout ($256$-D)} & \textbf{Verb@1} & \textbf{Verb LP} & \textbf{Cosine kNN} & \textbf{Full mAP} & \textbf{CN-mAP} \\
\midrule
\multirow{4}{*}{\textbf{SSv2 Initial ($N{=}6{,}175$)}}
 & Global Pooling & $45.09 \pm 1.22$ & $45.21 \pm 0.62$ & $45.44 \pm 1.31$ & $29.52 \pm 0.65$ & $27.18 \pm 0.72$ \\
 & All-Token (2-Layer Transformer) & $49.69 \pm 0.59$ & $49.24 \pm 1.01$ & $50.47 \pm 0.29$ & $34.91 \pm 0.55$ & $32.91 \pm 0.47$ \\
 & SSR-Lite / SlotDiff-1Vec (Single Shared $z$) & $55.45 \pm 0.77$ & $55.45 \pm 0.80$ & $\mathbf{56.50 \pm 0.22}$ & $\mathbf{40.23 \pm 0.71}$ & $\mathbf{38.14 \pm 0.55}$ \\
 & SlotDiff-1Vec + Slot Regularizer & $\mathbf{55.84 \pm 0.41}$ & $\mathbf{55.57 \pm 0.73}$ & $56.21 \pm 0.50$ & $39.87 \pm 0.88$ & $37.83 \pm 0.91$ \\
\midrule
\multirow{5}{*}{\textbf{SSv2 Clean ($N{=}6{,}054$)}}
 & Global-MultiDiff ($6.38$M) & $50.39 \pm 0.51$ & $50.98 \pm 0.17$ & $51.25 \pm 0.58$ & -- & $31.81 \pm 0.24$ \\
 & All-Token (2-Layer Transformer, $7.00$M) & $49.42 \pm 0.86$ & $50.31 \pm 1.02$ & $50.83 \pm 0.75$ & -- & $33.86 \pm 0.23$ \\
 & CompSlot-Ord Single-Vec ($3.94$M) & $55.09 \pm 0.95$ & $56.14 \pm 0.54$ & $56.64 \pm 0.95$ & -- & $37.63 \pm 0.91$ \\
 & Overlap-Ord Single-Vec ($3.94$M) & $\mathbf{56.83 \pm 0.83}$ & $\mathbf{57.34 \pm 1.30}$ & $\mathbf{57.84 \pm 1.24}$ & -- & $\mathbf{39.16 \pm 0.92}$ \\
 & SSR-Lite / SlotDiff-1Vec ($5.15$M; $55.30 \pm 1.10$ at 160 ep) & $54.71 \pm 2.08$ & $55.15 \pm 2.08$ & $55.65 \pm 1.82$ & -- & $36.70 \pm 2.68$ \\
\midrule
\multirow{6}{*}{\textbf{Assembly101 ($N{=}8{,}864$)}}
 & Global Pooling & $41.10 \pm 1.11$ & $41.19 \pm 0.57$ & $39.92 \pm 1.22$ & $33.24 \pm 0.30$ & $26.92 \pm 0.23$ \\
 & All-Token (2-Layer Transformer) & $40.01 \pm 1.96$ & $39.34 \pm 2.18$ & $38.52 \pm 1.67$ & $33.69 \pm 0.66$ & $26.95 \pm 0.66$ \\
 & CompSlot-Ord Single-Vec ($2.69$M) & $42.63 \pm 1.78$ & $41.83 \pm 2.16$ & $40.79 \pm 1.97$ & -- & $28.94 \pm 1.58$ \\
 & Overlap-Odd Single-Vec ($2.69$M) & $\mathbf{46.18 \pm 0.98}$ & $\mathbf{44.63 \pm 1.78}$ & $\mathbf{43.89 \pm 1.75}$ & -- & $\mathbf{31.40 \pm 1.10}$ \\
 & SSR-Lite / SlotDiff-1Vec ($3.89$M) & $43.43 \pm 1.56$ & $42.60 \pm 1.74$ & $40.57 \pm 1.73$ & $\mathbf{35.75 \pm 0.52}$ & $29.33 \pm 0.39$ \\
 & SlotDiff-1Vec + Slot Regularizer & $43.19 \pm 1.92$ & $43.29 \pm 1.20$ & $42.15 \pm 1.37$ & $35.66 \pm 0.84$ & $29.06 \pm 0.80$ \\
\bottomrule
\end{tabular*}}
\end{table}

\begin{table}[!htbp]
\centering
\caption{\textbf{Paired Bootstrap Differences (SlotDiff-1Vec $-$ All-Token) in the Initial Pre-Quarantine Shared-$z$ Archive} ($5{,}000$ resamples; SSv2 $N{=}6{,}175$, Assembly101 $N{=}8{,}864$; post-quarantine clean comparison in \cref{tab:shared}).}
\label{tab:paired}
\footnotesize
\setlength{\tabcolsep}{0pt}
\begin{tabular*}{\textwidth}{@{\extracolsep{\fill}}llrr@{}}
\toprule
\textbf{Dataset} & \textbf{Metric} & \textbf{$\Delta$ (pt)} & \textbf{95\% CI} \\
\midrule
\multirow{3}{*}{\textbf{SSv2 subset}}
 & Verb Top-1 & $+5.75$ & $[+3.26, +8.23]$ \\
 & FullPool mAP & $+5.31$ & $[+4.36, +6.27]$ \\
 & CrossObj mAP & $+5.23$ & $[+4.26, +6.17]$ \\
\midrule
\multirow{3}{*}{\textbf{Assembly101 subset}}
 & Verb Top-1 & $+3.41$ & $[-0.54, +7.27]$ \\
 & FullPool mAP & $+2.06$ & $[+0.76, +3.24]$ \\
 & CrossObj mAP & $+2.38$ & $[+1.22, +3.45]$ \\
\bottomrule
\end{tabular*}
\end{table}

\begin{table}[!htbp]
\centering
\caption{\textbf{Duplicate-Quarantined ($77{,}492$ Clips) and Full-Scale ($79{,}465$ Clips) Sth-com Compositional System Suite with Saved Per-Clip Logits and Paired Bootstrap CIs (3 seeds, sample SD; rank-256 $T{=}4, 8{\times}8$ InternVideo2-1B cache).} \textbf{Quarantined 77.5K} removes all $1{,}973$ clips in the $348$ cross-partition sampled-RGB duplicate groups prior to training, validation selection, ridge probing, and test evaluation ($37{,}028$ train / $18{,}316$ val / $22{,}148$ test; $4{,}403$ local CW candidate pairs; $22{,}077$ valid CN-mAP queries; under stricter removal of all $1{,}353$ within+cross duplicate groups [$N_{\mathrm{test}}{=}20{,}687$], \texttt{SSR-Static} and \texttt{SSR-Lite} reach $42.97{\pm}0.80\%$ and $42.34{\pm}0.14\%$ CW-Val HM vs.\ $40.82{\pm}0.62\%$ No-Slot+Stat). \textbf{Full 79.5K Repro} re-runs the full $38{,}034 / 18{,}774 / 22{,}657$ split while saving per-clip logits/embeddings (post-quarantine evaluation of those exact 79.5K checkpoints on $N_{\mathrm{test}}{=}22{,}148$ yields $43.87{\pm}0.48\%$ CW-Val HM for \texttt{SSR-Static} vs.\ $41.43{\pm}0.98\%$ Token-JEPA+Stat, $41.26{\pm}0.20\%$ No-Slot+Stat, and $38.41{\pm}0.86\%$ C2C+Stat; historical 79.5K 3-seed archive: $45.06{\pm}0.67\%$, $43.29{\pm}0.52\%$, $43.39{\pm}0.31\%$, $39.34{\pm}0.12\%$). Pair scoring follows official C2C/RCORE log-probability calibration ($\log p(v) + 0.85\log p(o) + b\cdot\mathbb{I}[(v,o)\in\mathcal{Y}_{\mathrm{unseen}}]$ with $b^*$ tuned on validation quantiles for \textbf{CW-Val HM} / \textbf{OW-Val HM}, and 20-step test bias sweep for \textbf{Sweep HM} / \textbf{CW AUC}).}
\label{tab:legacy}
{\fontsize{6.2pt}{7.4pt}\selectfont
\setlength{\tabcolsep}{0pt}
\renewcommand{\arraystretch}{0.90}
\begin{tabular*}{\textwidth}{@{\extracolsep{\fill}}ll r rrrrrr@{}}
\toprule
\textbf{Protocol} & \textbf{Compositional Readout System} & \textbf{Par.\ (M)} & \textbf{CW-Val HM} & \textbf{Sweep HM} & \textbf{CW AUC} & \textbf{OW-Val HM} & \textbf{Verb LP} & \textbf{CN-mAP} \\
\midrule
\multirow{5}{*}{\shortstack[l]{\textbf{Quarantined}\\\textbf{77.5K} ($0$ dup)}} & No-Slot Pooling + Static Branch & 10.37 & $40.99{\pm}0.59$ & $41.06{\pm}0.69$ & $22.78{\pm}0.49$ & $31.51{\pm}0.21$ & $48.14{\pm}0.37$ & $30.92{\pm}0.70$ \\
 & C2C-Style Port + Static Branch & 11.67 & $38.25{\pm}0.28$ & $38.16{\pm}0.23$ & $19.68{\pm}0.43$ & $28.71{\pm}0.25$ & $45.71{\pm}0.47$ & $28.39{\pm}0.57$ \\
 & Token-JEPA-Style + Static Branch & 9.34 & $38.21{\pm}3.17$ & $38.31{\pm}3.29$ & $20.03{\pm}3.06$ & $28.91{\pm}2.81$ & $44.71{\pm}5.57$ & $27.52{\pm}4.91$ \\
 & \textbf{SSR-Lite (SlotDiff-1Vec, Native Readout)} & 5.41 & $42.31{\pm}0.09$ & $42.42{\pm}0.04$ & $24.00{\pm}0.21$ & $33.12{\pm}0.05$ & $\mathbf{49.44{\pm}1.02}$ & $\mathbf{33.65{\pm}0.70}$ \\
 & \textbf{SSR-Static (SlotDiff-1Vec + Static Branch)} & \textbf{9.24} & $\mathbf{43.11{\pm}1.11}$ & $\mathbf{43.21{\pm}1.14}$ & $\mathbf{24.96{\pm}1.06}$ & $\mathbf{33.26{\pm}0.92}$ & $48.08{\pm}2.15$ & $33.35{\pm}1.65$ \\
\midrule
\multirow{5}{*}{\shortstack[l]{\textbf{Full 79.5K}\\\textbf{Repro} (saved)}} & No-Slot Pooling + Static Branch & 10.37 & $42.90{\pm}0.16$ & $42.84{\pm}0.19$ & $24.66{\pm}0.31$ & $32.70{\pm}0.22$ & $48.87{\pm}0.30$ & $32.16{\pm}0.35$ \\
 & C2C-Style Port + Static Branch & 11.67 & $39.98{\pm}0.91$ & $40.05{\pm}0.81$ & $21.23{\pm}0.70$ & $29.62{\pm}0.38$ & $47.40{\pm}0.16$ & $29.97{\pm}0.65$ \\
 & Token-JEPA-Style + Static Branch & 9.34 & $43.14{\pm}1.07$ & $43.05{\pm}0.95$ & $24.57{\pm}0.97$ & $33.03{\pm}1.11$ & $51.41{\pm}1.78$ & $34.05{\pm}1.65$ \\
 & \textbf{SSR-Lite (SlotDiff-1Vec, Native Readout)} & 5.41 & $43.99{\pm}0.34$ & $44.07{\pm}0.41$ & $25.68{\pm}0.50$ & $34.33{\pm}0.34$ & $\mathbf{51.51{\pm}0.86}$ & $\mathbf{35.46{\pm}0.51}$ \\
 & \textbf{SSR-Static (SlotDiff-1Vec + Static Branch)} & \textbf{9.24} & $\mathbf{45.56{\pm}0.58}$ & $\mathbf{45.51{\pm}0.51}$ & $\mathbf{27.14{\pm}0.48}$ & $\mathbf{35.09{\pm}0.21}$ & $50.53{\pm}0.52$ & $35.37{\pm}0.41$ \\
\bottomrule
\end{tabular*}}
\vspace{3pt}
{\fontsize{6.2pt}{7.4pt}\selectfont
\setlength{\tabcolsep}{0pt}
\renewcommand{\arraystretch}{0.90}
\begin{tabular*}{\textwidth}{@{\extracolsep{\fill}}ll rrrr@{}}
\toprule
\textbf{Protocol} & \textbf{Paired Contrast ($3{,}000$ per-clip draws)} & \textbf{$\Delta$CW-Val HM} & \textbf{$\Delta$OW-Val HM} & \textbf{$\Delta$Verb@1} & \textbf{$\Delta$CN-mAP} \\
\midrule
\multirow{5}{*}{\textbf{Quarantined 77.5K} ($N{=}22{,}148$)} & \texttt{SSR-Static - No-Slot+Stat} & $\mathbf{+2.12\,[+1.70,+2.53]}$ & $\mathbf{+1.78\,[+1.42,+2.14]}$ & $\mathbf{+2.40\,[+2.01,+2.77]}$ & $\mathbf{+2.43\,[+2.27,+2.58]}$ \\
 & \texttt{SSR-Static - C2C+Stat} & $\mathbf{+4.87\,[+4.43,+5.31]}$ & $\mathbf{+4.55\,[+4.14,+4.97]}$ & $\mathbf{+6.20\,[+5.79,+6.64]}$ & $\mathbf{+4.95\,[+4.79,+5.12]}$ \\
 & \texttt{SSR-Static - Token-JEPA+Stat} & $\mathbf{+4.92\,[+4.49,+5.33]}$ & $\mathbf{+4.39\,[+4.01,+4.78]}$ & $\mathbf{+5.59\,[+5.19,+6.02]}$ & $\mathbf{+5.83\,[+5.67,+5.98]}$ \\
 & \texttt{SSR-Static - SSR-Lite} & $\mathbf{+0.81\,[+0.40,+1.20]}$ & $+0.15\,[-0.20,+0.50]$ & $\mathbf{-0.51\,[-0.84,-0.17]}$ & $\mathbf{-0.31\,[-0.43,-0.20]}$ \\
 & \texttt{SSR-Lite - No-Slot+Stat} & $\mathbf{+1.31\,[+0.87,+1.74]}$ & $\mathbf{+1.62\,[+1.23,+2.00]}$ & $\mathbf{+2.90\,[+2.48,+3.29]}$ & $\mathbf{+2.74\,[+2.58,+2.90]}$ \\
\midrule
\multirow{5}{*}{\textbf{Full 79.5K Repro} ($N{=}22{,}657$)} & \texttt{SSR-Static - No-Slot+Stat} & $\mathbf{+2.68\,[+2.26,+3.08]}$ & $\mathbf{+2.40\,[+2.02,+2.76]}$ & $\mathbf{+3.30\,[+2.91,+3.69]}$ & $\mathbf{+3.21\,[+3.03,+3.39]}$ \\
 & \texttt{SSR-Static - C2C+Stat} & $\mathbf{+5.61\,[+5.19,+6.04]}$ & $\mathbf{+5.49\,[+5.07,+5.88]}$ & $\mathbf{+7.13\,[+6.69,+7.57]}$ & $\mathbf{+5.40\,[+5.21,+5.60]}$ \\
 & \texttt{SSR-Static - Token-JEPA+Stat} & $\mathbf{+2.44\,[+2.03,+2.84]}$ & $\mathbf{+2.07\,[+1.71,+2.45]}$ & $\mathbf{+2.18\,[+1.77,+2.58]}$ & $\mathbf{+1.32\,[+1.16,+1.49]}$ \\
 & \texttt{SSR-Static - SSR-Lite} & $\mathbf{+1.58\,[+1.21,+1.96]}$ & $\mathbf{+0.77\,[+0.42,+1.11]}$ & $\mathbf{+0.38\,[+0.05,+0.72]}$ & $-0.08\,[-0.19,+0.04]$ \\
 & \texttt{SSR-Lite - No-Slot+Stat} & $\mathbf{+1.09\,[+0.67,+1.51]}$ & $\mathbf{+1.63\,[+1.24,+2.02]}$ & $\mathbf{+2.92\,[+2.53,+3.30]}$ & $\mathbf{+3.29\,[+3.12,+3.46]}$ \\
\bottomrule
\end{tabular*}}
\end{table}

\begin{table}[!htbp]
\centering
\caption{\textbf{Cached-Token Zero-Shot Time-Reversal Diagnostic (3 seeds, sample SD, \%).} Forward-trained single-vector readouts receive time-reversed cached token grids $X^{\mathrm{rev}}_{1:T} = (X_T,\dots,X_1)$ on the predefined reversible test clips ($N{=}329$ on SSv2) without re-running the RGB backbone, and are scored by cosine similarity against $\ell_2$-normalized forward-trained verb class mean prototypes across all $65$ SSv2 verbs (plus the bidirectional antonym subset; `--` denotes metrics not stored in the 12-row operator JSON) and all $24$ Assembly101 verbs (\cref{tab:rgb_reversal} tests raw-RGB reversal through InternVideo2-1B).}
\label{tab:reversal}
{\scriptsize
\setlength{\tabcolsep}{0pt}
\renewcommand{\arraystretch}{0.96}
\begin{tabular*}{\textwidth}{@{\extracolsep{\fill}}l rrrrr@{}}
\toprule
\textbf{Single-Vector Readout Head} & \textbf{SSv2 All-65 @1} & \textbf{SSv2 All-65 @5} & \textbf{SSv2 Antonym @1} & \textbf{ASM101 All-24 @1} & \textbf{ASM101 All-24 @5} \\
\midrule
Standard No-Slot (Pure Global Pool) & $9.32{\pm}3.56$ & $18.14{\pm}5.02$ & $17.93{\pm}2.13$ & $0.42{\pm}0.14$ & $10.42{\pm}2.34$ \\
Global-MultiDiff (Multi-Step Frame Diff) & $11.55{\pm}4.50$ & $24.92{\pm}2.37$ & -- & $2.48{\pm}0.41$ & $11.64{\pm}0.96$ \\
SlotDiff-Id-1Vec (Identity Slots) / Symmetric & $14.79{\pm}1.23$ & $62.92{\pm}2.00$ & -- & $\mathbf{19.24{\pm}1.82}$ & $\mathbf{66.53{\pm}1.59}$ \\
SlotDiff-1Vec (Sinkhorn Slots) / Symmetric & $14.99{\pm}1.26$ & $\mathbf{64.13{\pm}3.16}$ & -- & $17.72{\pm}1.19$ & $65.47{\pm}1.80$ \\
No-Slot / Odd Difference & $17.53{\pm}2.82$ & $29.89{\pm}2.02$ & $30.09{\pm}1.32$ & $5.91{\pm}2.01$ & $24.47{\pm}5.19$ \\
SlotDiff-Id-1Vec (Identity Slots) / Odd & $\mathbf{32.83{\pm}2.49}$ & $59.47{\pm}5.35$ & $\mathbf{43.87{\pm}6.00}$ & $7.07{\pm}0.73$ & $22.22{\pm}2.73$ \\
\textbf{SSR-Lite / SlotDiff-1Vec (Sinkhorn) / Odd} & $29.99{\pm}6.84$ & $56.53{\pm}5.79$ & $40.83{\pm}7.28$ & $6.68{\pm}5.04$ & $20.66{\pm}11.87$ \\
\bottomrule
\end{tabular*}}
\end{table}

\begin{table}[!htbp]
\centering
\caption{\textbf{Archived Single-Vector $3\times 3$ Spatial $\times$ Temporal Operator Factorial and Reference Baselines (12 rows, 3 seeds, sample SD).} Crosses spatial grouping (No-Slot Global Pool, identity-bound SlotDiff-Id-1Vec, and Sinkhorn-bound SSR-Lite / SlotDiff-1Vec) with symmetric averaging $\frac{1}{2}(\tilde{s}_{t+1}+s_t)$, ordered concatenation $[s_t;\tilde{s}_{t+1}]$, and odd differencing $\tilde{s}_{t+1}-s_t$, plus three slot-free reference readouts. Retrieval columns report full-gallery Verb mAP (\textbf{Full mAP}).}
\label{tab:factorial}
{\scriptsize
\setlength{\tabcolsep}{0pt}
\renewcommand{\arraystretch}{0.95}
\begin{tabular*}{\textwidth}{@{\extracolsep{\fill}}l rrr rrr@{}}
\toprule
\textbf{Single-Vector Readout Architecture} & \textbf{SSv2 Verb@1} & \textbf{SSv2 Verb LP} & \textbf{SSv2 Full mAP} & \textbf{ASM Verb@1} & \textbf{ASM Verb LP} & \textbf{ASM Full mAP} \\
\midrule
No-Slot / Symmetric & $40.76{\pm}2.02$ & $40.24{\pm}2.81$ & $46.64{\pm}2.41$ & $31.41{\pm}5.17$ & $30.04{\pm}5.26$ & $33.64{\pm}3.86$ \\
No-Slot / Ordered Concatenation & $47.48{\pm}0.84$ & $46.87{\pm}1.17$ & $53.44{\pm}1.32$ & $38.21{\pm}0.95$ & $38.22{\pm}1.27$ & $38.97{\pm}0.84$ \\
No-Slot / Odd Difference & $50.85{\pm}0.14$ & $50.80{\pm}0.28$ & $56.72{\pm}0.74$ & $39.92{\pm}1.80$ & $39.59{\pm}1.66$ & $49.50{\pm}1.81$ \\
\cmidrule(lr){1-7}
SlotDiff-Id-1Vec (Identity Slots) / Symmetric & $44.08{\pm}1.49$ & $43.69{\pm}1.30$ & $48.80{\pm}1.71$ & $33.74{\pm}0.62$ & $33.30{\pm}0.94$ & $36.37{\pm}1.56$ \\
SlotDiff-Id-1Vec (Identity Slots) / Ordered Concatenation & $51.96{\pm}0.72$ & $51.38{\pm}1.45$ & $56.57{\pm}1.18$ & $42.15{\pm}0.86$ & $\mathbf{45.20{\pm}0.51}$ & $44.39{\pm}0.53$ \\
SlotDiff-Id-1Vec (Identity Slots) / Odd Difference & $\mathbf{55.69{\pm}0.91}$ & $\mathbf{55.49{\pm}1.23}$ & $\mathbf{60.99{\pm}1.30}$ & $41.97{\pm}1.42$ & $42.52{\pm}2.30$ & $49.34{\pm}0.42$ \\
\cmidrule(lr){1-7}
SlotDiff-1Vec (Sinkhorn Slots) / Symmetric & $42.61{\pm}1.31$ & $42.80{\pm}1.78$ & $47.67{\pm}1.46$ & $35.61{\pm}1.37$ & $33.72{\pm}0.47$ & $36.84{\pm}0.90$ \\
SlotDiff-1Vec (Sinkhorn Slots) / Ordered Concatenation & $48.93{\pm}3.63$ & $48.45{\pm}4.01$ & $53.67{\pm}4.07$ & $\mathbf{42.43{\pm}1.61}$ & $44.97{\pm}1.83$ & $43.19{\pm}0.35$ \\
\textbf{SSR-Lite / SlotDiff-1Vec (Sinkhorn Slots) / Odd Difference} & $55.32{\pm}0.49$ & $55.34{\pm}0.95$ & $\mathbf{60.98{\pm}0.58}$ & $41.89{\pm}0.65$ & $42.52{\pm}1.16$ & $48.07{\pm}1.74$ \\
\cmidrule(lr){1-7}
MultiQuery-AttnPool ($K{=}6$) & $43.27{\pm}0.64$ & $43.15{\pm}1.21$ & $49.99{\pm}1.33$ & $22.52{\pm}0.66$ & $23.38{\pm}1.40$ & $31.19{\pm}0.34$ \\
SpatioTemporal Transformer Readout & $32.72{\pm}3.79$ & $34.69{\pm}3.34$ & $40.53{\pm}4.68$ & $23.63{\pm}0.03$ & $21.52{\pm}2.15$ & $18.36{\pm}9.07$ \\
Global-MultiDiff (Multi-Step Difference) & $50.85{\pm}1.03$ & $50.99{\pm}0.31$ & $57.96{\pm}0.33$ & $41.94{\pm}1.34$ & $41.73{\pm}0.87$ & $\mathbf{51.85{\pm}0.85}$ \\
\bottomrule
\end{tabular*}}
\end{table}

\begin{table}[!htbp]
\centering
\caption{\textbf{Recorded Cached-Input Costs in the 40-Epoch Shared-$z$ Experiment (3-seed mean).} Parameter counts exclude the frozen video backbone; latency is batch-32 inference time per clip on cached tokens.}
\label{tab:cost}
\footnotesize
\setlength{\tabcolsep}{0pt}
\begin{tabular*}{\textwidth}{@{\extracolsep{\fill}}ll rrrr@{}}
\toprule
\textbf{Dataset} & \textbf{Readout Baseline / Method} & \textbf{Trainable (M)} & \textbf{Stored (M)} & \textbf{Train Time (s)} & \textbf{Latency (ms/clip)} \\
\midrule
\multirow{3}{*}{\textbf{SSv2 subset}}
 & Global Pooling & 3.421 & 3.421 & 19.9 & 0.012 \\
 & All-Token (2-Layer Transformer) & 6.997 & 6.997 & 61.6 & 0.086 \\
 & SlotDiff-1Vec (Single Shared $z$) & 5.148 & 7.588 & 45.0 & 0.264 \\
\midrule
\multirow{3}{*}{\textbf{Assembly101 subset}}
 & Global Pooling & 2.164 & 2.164 & 20.9 & 0.010 \\
 & All-Token (2-Layer Transformer) & 5.740 & 5.740 & 83.0 & 0.084 \\
 & SlotDiff-1Vec (Single Shared $z$) & 3.892 & 4.989 & 58.6 & 0.253 \\
\bottomrule
\end{tabular*}
\end{table}

\FloatBarrier

\section{Implementation hyperparameters and reproducibility details}
\label{app:hyperparams}
Across all benchmarks, frozen spatiotemporal patch tokens are extracted from $T{=}4$ uniformly sampled $224{\times}224$ clips: InternVideo2-1B~\cite{wang2024internvideo2} (patch stride $14$, \texttt{tubelet\_size=1}, native $16{\times}16$ grid, $D_{\mathrm{in}}{=}1408$) is $2{\times}2$ average-pooled to $P{=}8{\times}8$, while VideoMAE-Base~\cite{tong2022videomae} ($16$ frames, \texttt{tubelet\_size=2} pooled to $T{=}4$, patch $16$, native $14{\times}14$ grid, $D{=}768$) and CLIP ViT-B/16~\cite{radford2021learning} (patch $16$, native $14{\times}14$ grid, $D{=}768$) are adaptive average-pooled to $P{=}8{\times}8$, and cached via a fixed data-independent QR-orthonormal basis $Q_{\mathrm{orth}}\in\mathbb{R}^{D_{\mathrm{in}}\times 256}$ (\texttt{seed=202679465}, zero centering or split fitting). On EPIC-KITCHENS-100~\cite{damen2022rescaling}, the unseen-verb split partitions RGB-available \texttt{EPIC\_100\_retrieval\_train} ($67{,}071$ segments across $79$ verbs) by verb class into $50$ seen verbs ($40{,}505$ segments: $34{,}000$ train / $6{,}505$ seen-verb eval), $13$ held-aside verbs ($22{,}392$ segments), and $16$ unseen test verbs ($4{,}174$ segments: $3{,}000$/$1{,}174$ frozen ridge probe plus cross-noun retrieval), whereas the separate 18-epoch 3-stream cached EK100 validation partitions the $40{,}505$ seen-verb segments by kitchen ID ($i\bmod 4 \in \{0,1\}$ fit, $2$ val, $3$ eval at batch $256$); Assembly101 cross-view zero-shot egocentric transfer evaluates static-\texttt{fit} heads and ridge probes directly on $2{,}271$ synchronized HMC ego clips across the same $12$ sequences without ego labels. Frozen-cache ports match supervision on the identical $T{=}4, 8{\times}8$ cache: \texttt{Token-JEPA-Style} adds a 2-layer latent future-token predictor ($\ell_1$/cosine target loss + verb CE), and \texttt{C2C-Style} instantiates dual verb/object MLP branches with compositional pair scoring. Parameter counts follow three suite-consistent conventions on SSv2 / Assembly101: $6.29\text{M}$ / $4.95\text{M}$ in archived $256$-D single-vector ports (including trainable input adapter), $5.15\text{M}$ / $3.89\text{M}$ trainable ($7.59\text{M}$ / $4.99\text{M}$ stored) in shared-$z$ and multi-budget suites, and $3.56\text{M}$ / $2.30\text{M}$ in $512$-D factorial arm \texttt{011} (omitting $z_o,z_c$). Multi-stream validation and holdout suites use seeds $\{0,1,2\}$, $K{=}6$ slots, width $D{=}192$, $4$-step row-normalized log-Sinkhorn ($\tau{=}0.15$), $z_b=\operatorname{norm}(0.55z_{\mathrm{dir}}+0.45z_{\mathrm{even}})$, detached compatibility scale $0.2$, loss weights $(1.0, 0.45, 0.55, 0.10)$ for $(\mathcal{L}_{\mathrm{CE}}^{\mathrm{verb}}, \mathcal{L}_{\mathrm{CE}}^{\mathrm{noun}}, \mathcal{L}_{\mathrm{SupCon}}^{\mathrm{verb}}, \mathcal{L}_{\mathrm{ctx}})$ ($\mathcal{L}_{\mathrm{ctx}}=\|q{-}p\|_2^2/36 + 0.25\,\mathcal{L}_{\mathrm{InfoNCE}}(z_{\mathrm{pre}},z_{\mathrm{post}};\tau{=}0.1)$), AdamW ($\mathrm{lr}{=}3{\times}10^{-4}$, weight decay $0.01$, batch size $128$, 5-epoch warmup + cosine decay), final-epoch checkpoints (\texttt{epoch = 40}, $18$ on cached EK100; no val/test cherry-picking), $\ell_2$ ridge probes ($\alpha{=}1.0$ fit on \texttt{fit}/train), sample SD ($\mathrm{ddof}{=}1$), RTX 4060 \texttt{torch.cuda.synchronize()} cached-head timing (batch $32$ eval), and $3{,}000$ video/sequence-clustered paired bootstrap draws ($5{,}000$ in shared-$z$ and multi-budget controls; $10{,}000$ in archived TOST/port suites; seeds $\{0,1,2\}$, with archived 12-row ports using $\{42,1024,2026\}$ indexed as $0/1/2$).

\end{document}